\documentclass[11pt]{article}
\newif\ifcombined
\combinedtrue

\usepackage[utf8]{inputenc}
\usepackage[T1]{fontenc}
\usepackage{lmodern}
\usepackage[a4paper,margin=2.5cm]{geometry}
\usepackage[numbers,sort&compress]{natbib}
\usepackage{url,hyperref,microtype,subcaption}
\hypersetup{hidelinks,pdftitle={Emergence of a minimal world model in model-free agents – shaped by the body it helps regulate},pdfauthor={Mathis Immertreu, Achim Schilling, Thomas Kinfe, Patrick Krauss}}
\ifcombined
  \usepackage{longtable,tabularx}   %
  
  \newcommand{\xref}[2]{\hyperref[#1]{#2}}   %
\fi
\providecommand{\xref}[2]{#2}
\newcommand{\smActThree}{\xref{supp:act3}{S1.7}}  %
\newcommand{\smActTwo}{\xref{supp:act2}{S1.6}}  %
\newcommand{\smAnalysisMethods}{\xref{supp:analysis_methods}{S2.4}}  %
\newcommand{\smBound}{\xref{supp:bound}{S1.2}}  %
\newcommand{\smDesign}{\xref{supp:design}{S2.1}}  %
\newcommand{\smFigActThree}{\xref{fig:supp_act3}{S5}}  %
\newcommand{\smFigActThreeTraining}{\xref{fig:supp_act3_training}{S6}}  %
\newcommand{\smFigActTwo}{\xref{fig:supp_act2}{S4}}  %
\newcommand{\smFigBound}{\xref{fig:supp_bound}{S1}}  %
\newcommand{\smFigMaps}{\xref{fig:supp_maps}{S7}}  %
\newcommand{\smFigNetwork}{\xref{fig:supp_network}{S8}}  %
\newcommand{\smFigTraining}{\xref{fig:supp_training}{S3}}  %
\newcommand{\smProbeTrust}{\xref{supp:probe_trust}{S1.1}}  %
\newcommand{\smProbes}{\xref{supp:probes}{S2.3}}  %
\newcommand{\smReturns}{\xref{supp:returns}{S1.3}}  %
\newcommand{\smTabBodyReadouts}{\xref{tab:supp_body_readouts}{S10}}  %
\newcommand{\smTabCollections}{\xref{tab:supp_collections}{S15}}  %
\newcommand{\smTabCrosstalk}{\xref{tab:supp_crosstalk}{S9}}  %
\newcommand{\smTabDesign}{\xref{tab:supp_design}{S14}}  %
\newcommand{\smTabEnv}{\xref{tab:supp_env}{S17}}  %
\newcommand{\smTabHp}{\xref{tab:supp_hp}{S18}}  %
\newcommand{\smTabMapChoice}{\xref{tab:supp_map_choice}{S13}}  %
\newcommand{\smTabNeedSamples}{\xref{tab:supp_need_samples}{S12}}  %
\newcommand{\smTabObs}{\xref{tab:supp_obs}{S16}}  %
\newcommand{\smTabProbeGainBufferThirtytwo}{\xref{tab:supp_probe_gain_buffer32}{S6}}  %
\newcommand{\smTabProbeGainFrame}{\xref{tab:supp_probe_gain_frame}{S2}}  %
\newcommand{\smTabRuns}{\xref{tab:supp_runs}{S19}}  %
\newcommand{\smTabSamples}{\xref{tab:supp_samples}{S11}}  %
\newcommand{\smTraining}{\xref{supp:training}{S1.4}}  %
\newcommand{\smWidth}{\xref{supp:width}{S1.5}}  %
\newcommand{\mainFigActOne}{\xref{fig:act1}{2}}  %
\newcommand{\mainFigActThree}{\xref{fig:act3}{4}}  %
\newcommand{\mainFigActTwo}{\xref{fig:act2}{3}}  %
\newcommand{\mainFigMethods}{\xref{fig:methods}{5}}  %
\usepackage{amsmath,amssymb,amsfonts}
\usepackage{graphicx}
\usepackage{booktabs}
\usepackage{xcolor}

\newcommand{\methods}[1][sec:methods]{\hyperref[#1]{Methods}}  %

\usepackage{setspace}
\usepackage[abbreviations,shortcuts=true]{glossaries-extra}
\setabbreviationstyle{long-short}
\glsdisablehyper
\newabbreviation[longplural=artificial intelligences,plural=AIs]{ai}{AI}{artificial intelligence}
\newabbreviation[longplural=large language models,plural=LLMs]{llm}{LLM}{large language model}
\newabbreviation{gwt}{GWT}{global workspace theory}
\newabbreviation{iit}{IIT}{integrated information theory}
\newabbreviation[plural=HOTs,longplural=higher order theories]{hot}{HOT}{higher order theory}
\newabbreviation{rl}{RL}{reinforcement learning}
\newabbreviation[plural=HP,longplural=hit points]{hp}{HP}{hit point}
\newabbreviation{lstm}{LSTM}{long short-term memory}
\newabbreviation{ppo}{PPO}{proximal policy optimization}
\newabbreviation[plural=ANNs,longplural=artificial neural networks]{ann}{ANN}{artificial neural network}
\newabbreviation{pomdp}{POMDP}{partially observable Markov decision process}
\newabbreviation{sr}{SR}{successor representation}
\newabbreviation{ml}{ML}{machine learning}
\newabbreviation{mi}{MI}{mechanistic interpretability}
\newabbreviation{nmmo}{NMMO}{Neural MMO}
\newabbreviation[plural=NPCs,longplural=non-playable characters]{npc}{NPC}{non-playable character}
\newabbreviation{lr}{LR}{learning rate}
\newabbreviation[plural=ReLUs,longplural=rectified linear units]{relu}{ReLU}{rectified linear unit}
\newabbreviation{hpc}{HPC}{high performance computing}
\newabbreviation[plural=IQRs,longplural=interquartile ranges]{iqr}{IQR}{interquartile range}
\newabbreviation{gpu}{GPU}{graphics processing unit}
\newabbreviation{td}{TD}{temporal difference}
\newabbreviation{adam}{Adam}{adaptive moment estimation}
\newabbreviation[plural=RNNs,longplural=recurrent neural networks]{rnn}{RNN}{recurrent neural network}
\newabbreviation{std}{SD}{standard deviation}
\newabbreviation{rec}{REC}{recursive embodied closure}

\begin{document}

\title{Emergence of a minimal world model in model-free agents – shaped by the body it helps regulate}
\author{Mathis Immertreu\,$^{1,2,*}$, Achim Schilling\,$^{2,3}$,
Thomas Kinfe\,$^{2}$ and Patrick Krauss\,$^{1,2,3,*}$}
\date{}
\maketitle

\begin{center}
\small
$^{1}$Cognitive Computational Neuroscience Group, Pattern Recognition Lab, Friedrich-Alexander-Universit\"at Erlangen-N\"urnberg, Erlangen, Germany\\
$^{2}$Neural Interface Lab, Heidelberg University, Mannheim, Germany\\
$^{3}$Neuroscience Lab, University Hospital Erlangen, Erlangen, Germany\\[0.5em]
$^{*}$Corresponding authors: Mathis Immertreu (\href{mailto:mathis.immertreu@fau.de}{mathis.immertreu@fau.de}) and Patrick Krauss (\href{mailto:patrick.krauss@fau.de}{patrick.krauss@fau.de}), Cognitive Computational Neuroscience Group, Pattern Recognition Lab, Friedrich-Alexander-Universit\"at Erlangen-N\"urnberg, Martensstra\ss e 3, 91058 Erlangen, Germany
\end{center}

\begin{abstract}
Animals remember where they found water and return when thirsty. Such behaviour requires integrating information about the external world and the body's internal state. Whether model-free reinforcement learning agents spontaneously develop such interacting representations remains largely unexplored. We probed and edited the recurrent state of agents trained to survive in a partially observable multi-agent environment under a homeostatic reward. The state encoded the agent's bodily condition, position, recent path and out-of-view resources. Removing the encoded path disrupted forward movement, while rotating it redirected movement. Weakening the representation of a familiar water source reduced the likelihood of drinking there next. Conversely, perceived thirst accelerated returns to remembered water, and perceived need increased the persistence of spatial memories even under identical external observations. Model-free reinforcement learning can thus give rise to a minimal world model that supports bodily regulation and is itself shaped by the needs it helps satisfy.
\end{abstract}

 \bigskip

\section*{Main}
In the featureless salt pans of the Sahara, a desert ant searches for food along a winding route and then returns to its nest in a straight line \citep{wehner2003desert}. It keeps track of its own position relative to home, a minimal model of where it is in its world. In artificial agents, models of the world are usually built explicitly: model-based reinforcement learning trains world models, networks that predict observations or dynamics and that the agent uses to plan or learn \citep{ha2018world, hafner2023mastering, schrittwieser2020mastering}. Model-free agents have been found to encode their position \citep{immertreu2025probing}, to form maps of their surroundings \citep{wijmans2023emergence}, to plan \citep{bush2025interpreting, taufeeque2024planning} and, given an auxiliary position loss, to track their position while foraging \citep{simmons2026deep}. These findings come from separate studies. Less is known about whether such a model also forms and is used in a small recurrent agent in a partially observable environment. How the same agent's needs regulate the model, and how its world and training shape it, remain largely open.

\begin{figure}[tbp]
    \centering
    \includegraphics[width=\linewidth]{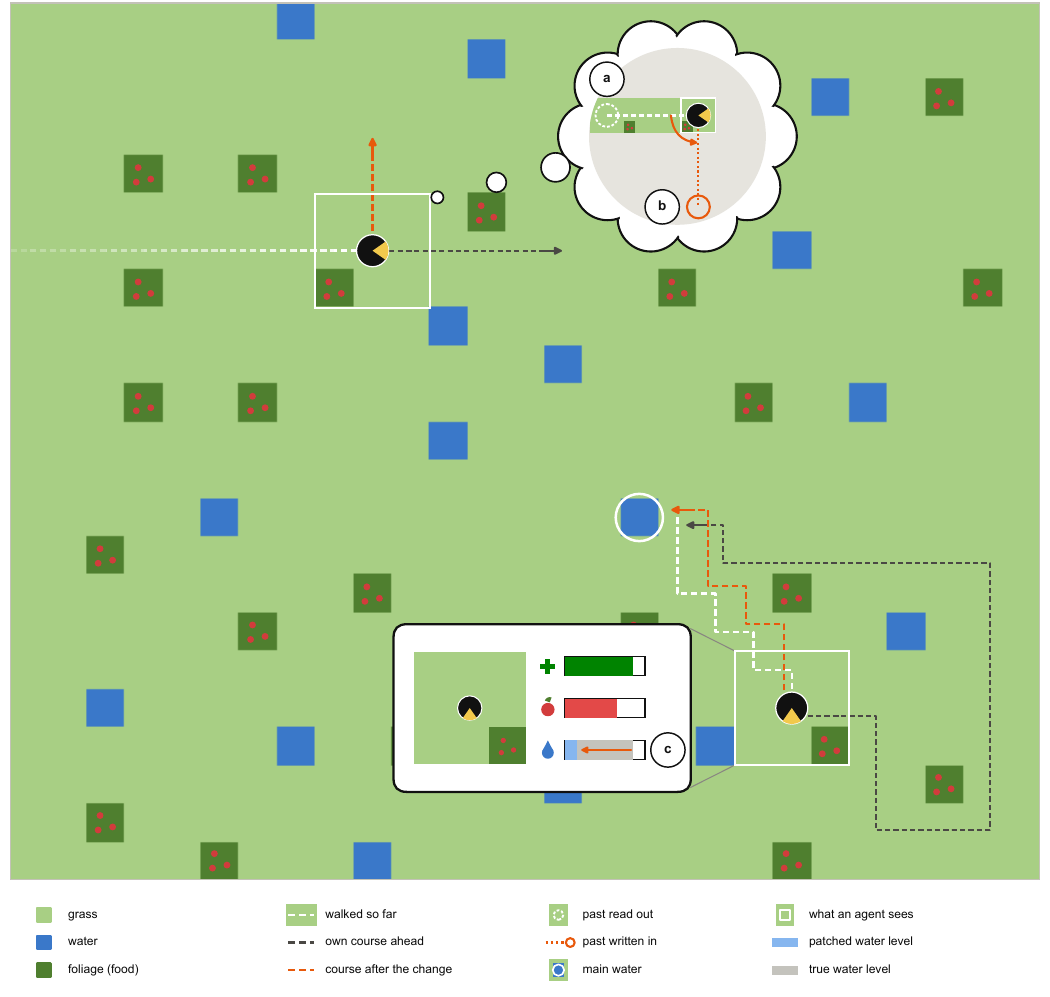}
    \caption{\textbf{Reading and changing what an agent remembers.} Agents move in the four cardinal directions on tiled maps (grass, water, foliage). At each step an agent observes its $3\times3$ surroundings and its body state (health, food, water); a memory carries over from step to step. The map shows what agents do; the insets show what is inside them and what the study reads and changes there, one example each. The cloud shows the upper agent's memory of its path as a small map of what its views took in (white square: in view now; grey: never seen); the card shows the lower agent's observation. \textbf{a},~A probe decodes from the memory where the agent was 8 steps ago (white dotted ring). \textbf{b},~An edit rotates this remembered position by $90^\circ$ (orange dotted), and the agent's course turns by the same angle. \textbf{c},~A patch shows the agent a low water level (blue; true level grey) shortly before it turns back toward its main water, and it returns home earlier. \textbf{a} and \textbf{b} act on the memory, \textbf{c} on the observed body state. White dashed: path walked so far; dark dashed: own course ahead; orange dashed: course after the change. Paths are schematic (measured effects in the Results); the map is a section of the map of a recorded episode, with two of its ten agents.}
    \label{fig:setup}
\end{figure}

Decoding alone cannot establish a world model. Information that can be read from an agent's state may already be in its input, or may be present without being used \citep{alain2016understanding, belinkov2022probing}. An implicit world model must therefore pass two tests. The state must hold information beyond what the agent observes \citep{bush2025interpreting, wijmans2023emergence}, and behaviour must change when that information is changed \citep{li2023emergent, mini2023understanding}.

Embodied agents also carry a body state that must be regulated. In homeostatic reinforcement learning, reward follows the restoration of internal variables such as nutrient or water levels \citep{keramati2014homeostatic}. In a survival environment, foraging agents that observe such levels learn to return to remembered food patches \citep{simmons2026deep}.

Consider an animal returning to a familiar water source. It remembers where the water is, senses that it is thirsty and, after drinking, senses that its thirst has eased. In Damasio's account, the ongoing representation of the body's internal state forms the protoself. The core self arises when the organism also represents how an encounter with something in the world changes its own state \citep{damasio2009consciousness}. Homeostatic feelings such as thirst play a central role in this account \citep{damasio2022homeostatic}. A related perspective is provided by the recently proposed framework of \gls{rec}, which conceptualises cognition, bodily regulation and environmental interaction as a continuously coupled dynamical system \citep{schilling2026recursive}. A specific prediction of this framework is that, if homeostatic signals contribute to an agent's self-model, experimentally perturbing these signals should produce coordinated changes across multiple cognitive and behavioural domains.

Does an agent's perceived need for water affect when it returns to a remembered water source? Does it also affect how firmly the agent retains spatial information, even when its external observations remain unchanged?

We trained agents with a 64-unit \gls{lstm} by \gls{ppo} \citep{schulman2017proximal} in Neural MMO \citep{suarez2023neural}, a multi-agent survival environment (Fig.~\ref{fig:setup}). Each agent observes a $3\times3$ neighbourhood and its own health, food and water, and is rewarded by the change in its health. From the recurrent state we decoded the agent's position, its displacement from where it stood 8 to 32 steps earlier or was born, and water and food out of view, each against probes of its recent observations and of the same network without memory (Fig.~\ref{fig:setup}a). We removed, rotated or displaced these contents during behaviour, against an edit of equal size that the read-out cannot see (Fig.~\ref{fig:setup}b), and altered the water or food level the agent perceives (Fig.~\ref{fig:setup}c), measuring the effects on behaviour and on how firmly the state retains its contents. We analysed five independently trained agents on each of four map types after 2{,}000 training updates, and followed the central analyses through training, from update 25 on, in three of them.

The recurrent state carried a bounded memory of position, path and out-of-view resources beyond what the agent's current view shows and, for its path, beyond its recent views. The policy used this memory to maintain its course and return to its main water to drink. Perceived thirst accelerated these returns, and both perceived thirst and hunger increased spatial memory retention. Together, these results identify a minimal world model in a model-free agent, bounded in time, used for control, regulated by the agent's body state and changing with training and environment.

\section*{Results}

Nothing in the agent's observation tells it where it is. Its water and food levels fall with every step and refill at water and foliage; water never runs out, whereas eaten foliage regrows only after a while. When either level reaches zero, health falls. We call an agent thirsty, hungry or sated by its water and food levels; its age is the number of steps since it spawned, and the water it has drunk from most so far is its main water. The reference map type, structured 64, is named by its number of resource tiles, half water and half foliage, and places at most one of them in any view; three neighbouring types change the density, the generator or both: structured 45, with fewer tiles, and unstructured 64 and 45, on which the same numbers of tiles are placed at random and can cluster. Unless stated otherwise, a range gives the lowest and the highest value among the five networks (\methods).

\subsection*{The agent keeps a bounded memory}

\begin{figure}[tbp]
    \centering
    \includegraphics[width=\linewidth]{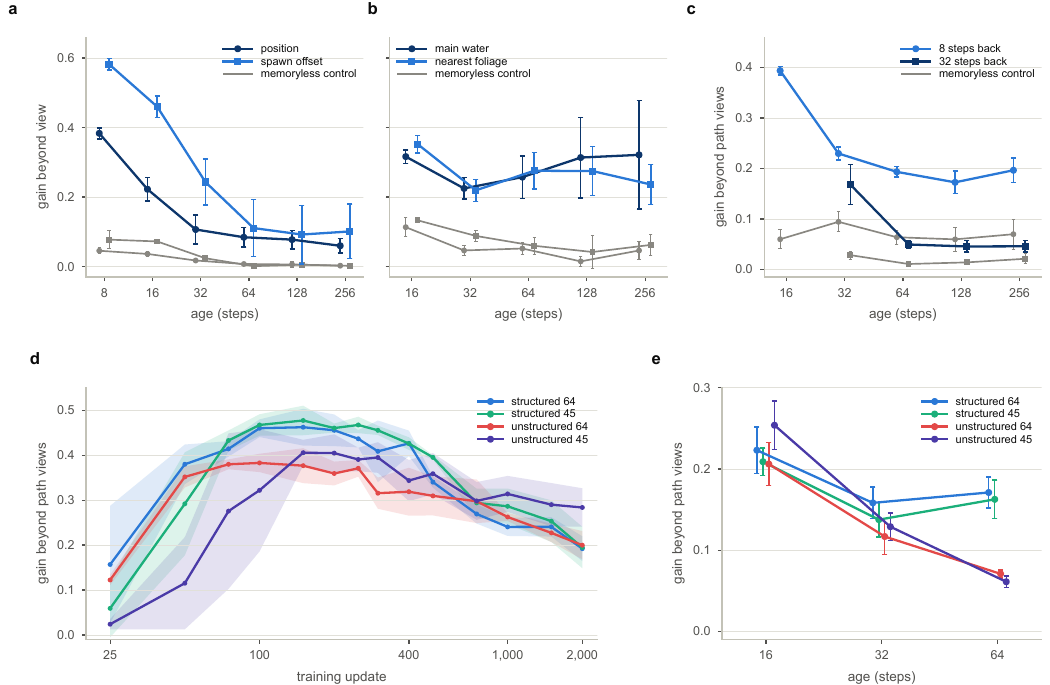}
    \caption{\textbf{The agent keeps a bounded memory.} The gain is the share of a probe's error that the agent's memory removes beyond a baseline (\methods[sec:m-probes]): the current view (\textbf{a}, \textbf{b}) or, for an offset $k$ steps back, the views of those $k$ steps (path views; \textbf{c}--\textbf{e}). Grey (\textbf{a}--\textbf{c}): a memoryless control for each line (same marker), the same network with its state reset at every step. \textbf{a},~Where the agent is: its position and its displacement from where it spawned (spawn offset), by age. \textbf{b},~What it has seen: the offsets to its main water (the water it has drunk from most so far) and to the nearest foliage seen, out of view. \textbf{c},~Where it has been: the offsets to where it stood 8 and 32 steps earlier. \textbf{d},~The offset 8 steps back at age 16 over training, on the four map types. \textbf{e},~The same offset at ages 16, 32 and 64 on the four map types at update 2{,}000. In \textbf{d} and \textbf{e} the gain is compared within the 2--5-tile range of the true offset. Structured 64 at update 2{,}000 unless stated; mean $\pm$ s.d.\ over five seeds, except \textbf{d} (seeds 1--3 per map type and checkpoint, as bands). Supplementary Figs~\smFigBound--\smFigTraining{} and Sections~\smBound--\smTraining: further baselines and targets, returns, and the behaviour over training.}
    \label{fig:act1}
\end{figure}

To ask what the state holds beyond the agent's inputs (Fig.~\ref{fig:setup}a), we fit two linear probes for each target: one on the cell state $c$ together with an input $X$, and a baseline on $X$ together with $c$ shuffled across records, which keeps the size of the input but breaks the pairing of state and record. The gain is the share of the baseline's error, in tiles on held-out maps, that the real state removes (\methods[sec:m-probes]). $X$ is the current view, or the last $k$ views for the offset $k$ steps back. In all five networks on structured 64, the state holds where the agent is, what it has seen and where it has been, and this memory is bounded, though not uniformly. In a memoryless control, the same network with its state reset at every step, the mean gain stays near zero for every target (0.00--0.13; grey in Fig.~\ref{fig:act1}a--c), so the gain is memory, not what the network computes from its current input.

Where the agent is fades with age. Its spawn offset, the displacement from the cell where it spawned, falls from 0.56--0.60 at age 8 to 0.02--0.21 at age 64; its position falls alike, and both then level off (Fig.~\ref{fig:act1}a). The places of resources out of view, which only earlier views can have shown, do not fade beyond the current view: the mean gains for the main water and the nearest foliage seen both stay at 0.22--0.35 from age 16 to 256 (Fig.~\ref{fig:act1}b). The recent path is kept: after falling between ages 16 and 32, the offset to where the agent stood 8 steps earlier stays level up to age 256, while the offset 32 steps back drops steeply by age 64 but stays consistently above its memoryless control (Fig.~\ref{fig:act1}c).

On all four map types the state's \emph{code} for the recent path, what $c$ holds about the 8-step offset beyond the observations, rises within the first few dozen updates, peaks after 100--300 updates and loses 24--68\,\% of its peak by update 2{,}000 (Fig.~\ref{fig:act1}d). It peaks higher on the two structured map types; on unstructured 45 it rises slightly more slowly and loses the least. At update 2{,}000 the four map types overlap at ages 16 and 32, but at age 64 agents on the unstructured types hold their recent path less (gain 0.05--0.08 against 0.13--0.20 on the structured types; Fig.~\ref{fig:act1}e).

Over training, lives keep lengthening, and on the structured map types much of the decline in the path code comes as agents settle into a home routine of returns to their main water, which never forms on the unstructured maps (Supplementary Fig.~\smFigTraining{}b,~c). Agents with memory also return to their main water more often and more directly than the memoryless control, and live longer (Supplementary Section~\smReturns). Wider networks keep more of the long lags (Supplementary Section~\smWidth). The probes' controls and seed ranges are in Supplementary Section~\smProbeTrust{} and Tables~\smTabProbeGainFrame--\smTabProbeGainBufferThirtytwo.

\subsection*{The agent acts on its memory}

\begin{figure}[tbp]
    \centering
    \includegraphics[width=\linewidth]{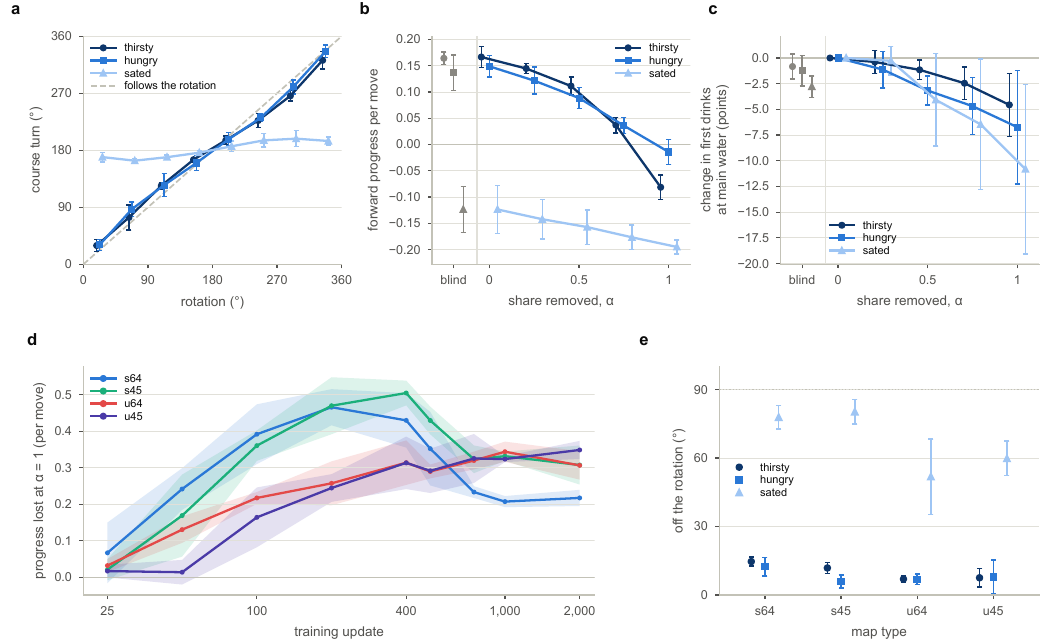}
    \caption{\textbf{The agent acts on its memory.} Edits are held for 16 steps and compared with an unedited copy of the state: the memory is rotated (\textbf{a}, \textbf{e}) or faded (\textbf{b}--\textbf{d}). Needs: thirsty (dark, circles), hungry (light, squares) and sated agents (lightest, triangles). Grey (\textbf{b}, \textbf{c}): the control, a blind write of the same size that the read-out cannot see. \textbf{a},~Rotating the remembered 8-step path of walking agents: how far the course over the next 8 steps turns, against the rotation (dashed: follows it; points: mean turn per 45$^\circ$ bin of the rotation). \textbf{b},~On the same events, forward progress (in the direction of its last 8 steps, per move) against the share $\alpha$ of the path removed. Sated agents are mostly walking back already, so their progress starts below zero. \textbf{c},~On a trip, approaching the main water from 4--8 tiles away with no water in view: change in how often the first drink within 16 steps is taken at the main water, relative to the intact agent, against the share $\alpha$ of its remembered offset removed. \textbf{d},~Over training, from update 25 to 2{,}000, on the four map types (s: structured, u: unstructured; 64 or 45 resource tiles): forward progress lost when the path is removed (intact minus $\alpha = 1$, per move), as the mean of thirsty and hungry agents within each seed (sated agents, already walking back, are left out). \textbf{e},~Across map types at update 2{,}000: how far the course deviates from the rotation, averaged over the bins of \textbf{a} (0$^\circ$: follows it; 90$^\circ$, dotted: no relation). Structured 64 at update 2{,}000 unless stated; mean $\pm$ s.d.\ over five seeds, except \textbf{d} (seeds 1--3 per map type and checkpoint, as bands). Supplementary Section~\smActTwo: the position edit, further main-water outcomes and forward progress per arm.}
    \label{fig:act2}
\end{figure}

To ask whether the policy uses what the state holds, we change the state while the agent acts and compare it with an unedited copy stepped on the same observations (Fig.~\ref{fig:setup}b; \methods[sec:m-edits]). Two edits run on the same events for 16 steps: a rotation holds a decoded memory turned by a random angle, and a fade holds it at a share $\alpha$ of the way from what the unedited copy decodes to the population mean. A write of the same size that the read-out cannot see (blind) is the control for both. In all five networks on structured 64, the agent acts on its memory: the recent path carries walking agents forward, and the remembered offset to the main water draws first drinks there.

Thirsty and hungry agents follow a rotated path: their course turns by about the angle it is rotated, to within 7--17$^\circ$ on average (Fig.~\ref{fig:act2}a). Their forward progress, how far they keep going in the direction of their last 8 steps, falls with the share of the path removed, from 0.12--0.19 tiles per move with the path intact to $-$0.11 to 0.00 when it is fully removed (Fig.~\ref{fig:act2}b). Sated agents are mostly walking back already: they keep heading back whatever the rotation, and move back faster still without the path. The remembered main water, which the state holds at every age from 16 on, is used too. We fade its offset while agents are on a trip and approach their main water out of view. For every need, the share of first drinks taken at the main water within 16 steps then falls with the fade, by 0.3--20.1 points from intact to fully removed (Fig.~\ref{fig:act2}c). The blind write leaves forward progress unchanged and changes the first drinks far less than removing the memory does (grey in Fig.~\ref{fig:act2}b,~c).

The forward progress lost without the path rises over the first few hundred updates on all four map types (Fig.~\ref{fig:act2}d). On the structured types it then peaks, at updates 200--400, and falls between updates 400 and 750, like the path code and as the home routine forms; on the unstructured types it rises more slowly and holds, although the code weakens. The rotation is followed on every map type as well, except by sated agents, who ignore it on the structured types (71--85$^\circ$ off) and partly follow it on the unstructured types (33--71$^\circ$ off; Fig.~\ref{fig:act2}e).

Removing the remembered main water also makes agents drink from any water less often within 16 steps (Supplementary Fig.~\smFigActTwo{}a). A false position written into the state makes agents walk partly back against it (Supplementary Fig.~\smFigActTwo{}c). The read-outs of the main water and the recent path point largely the same way (Supplementary Table~\smTabCrosstalk{}). These and further outcomes are detailed in Supplementary Section~\smActTwo.

\subsection*{Perceived need steers behaviour and the memory behind it}

\begin{figure}[tbp]
    \centering
    \includegraphics[width=\linewidth]{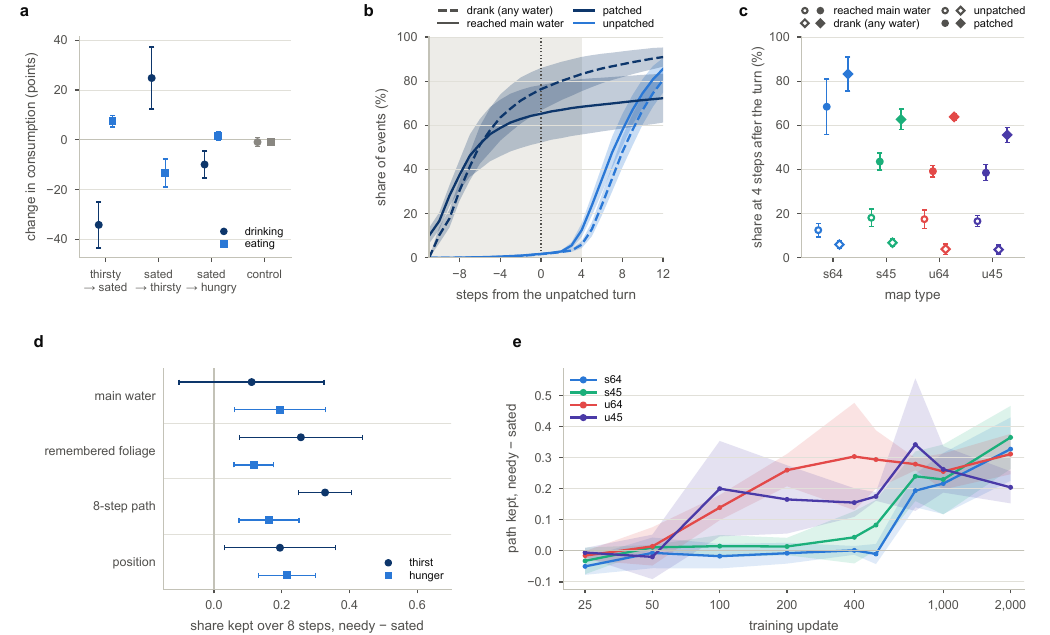}
    \caption{\textbf{Perceived need steers behaviour and the memory behind it.} Patches set the agent's own water or food value in its observation; the state is untouched. \textbf{a},~Patched for 8 steps while water the agent has seen is out of view: change in drinking (circles) and eating (squares) within those steps, relative to the unpatched run, labelled true need $\rightarrow$ need shown; grey: the control, thirsty agents shown a high food value. \textbf{b},~Thirst patched 12 steps before the agent's own turn back toward the main water (dotted) and held for 16 steps (shaded): the share of events that have reached the main water (solid) or drunk from any water (dashed), patched (dark) and unpatched (light), counted at first passage. \textbf{c},~The same at 4 steps after the turn, on the four map types (s: structured, u: unstructured; 64 or 45 resource tiles): reached the main water (circles) and drunk from any water (diamonds), unpatched (open) and patched (filled). \textbf{d},~Retention: the share of a perturbation of each memory kept over the next 8 observations with the body level set low (needy) minus set high (sated), for thirst (circles) and hunger (squares), paired within seed. \textbf{e},~The same for the 8-step path and the water level, over training on the four map types (updates 25--2{,}000). Structured 64 at update 2{,}000 unless stated; mean $\pm$ s.d.\ over five seeds (as bands in \textbf{b}), except \textbf{e} (seeds 1--3 per map type and checkpoint, as bands). Supplementary Section~\smActThree: further patches, thirst written into the state, how the body enters the network, and retention of each memory over training (Supplementary Fig.~\smFigActThreeTraining) and per seed.}
    \label{fig:act3}
\end{figure}

The agent perceives its own body levels in every observation, so we set its water or food value in the observation itself, without touching its state (Fig.~\ref{fig:setup}c; \methods[sec:m-body]). In all five networks on structured 64, perceived need steers behaviour and the memory behind it: a perceived need changes how much the agent drinks, and perceived thirst brings returns to the main water forward. A low perceived food or water level also makes the state keep more of its memories.

Patched for 8 steps while water the agent has seen is out of view, thirsty agents shown satiety drink less, by 19--43 points. Sated agents shown thirst drink more, by 12--44 points, and eat less. Shown hunger, they do not eat more but drink less. The control, a high food value shown to thirsty agents, barely changes either (Fig.~\ref{fig:act3}a). To time the patch to the agent's own returns, which rely on the remembered main water, we replay each life with thirst patched 12 steps before the turn home of one of its returned trips. Patched agents reach their main water sooner and drink sooner: 4 steps after the unpatched turn, 52--85\,\% have reached it, against 9--17\,\% unpatched, and more of them have drunk (Fig.~\ref{fig:act3}b). Later, unpatched agents, whose drawn trips returned to the main water, overtake them in reaching it, while some patched agents have already drunk at another water (Supplementary Fig.~\smFigActThree{}e). Thirst brings agents to their main water sooner and brings drinking forward on every seed of all four map types (Fig.~\ref{fig:act3}c).

For retention, we replay each life exactly, perturb the state along a read-out's axes and follow how much of the perturbation survives the next 8 observations with the agent's own food or water value set low or high. A hungry or thirsty body keeps more of each memory tested, the main water, the remembered foliage, the 8-step path and position, not only the one tied to the need (Fig.~\ref{fig:act3}d; per seed, Supplementary Fig.~\smFigActThree{}i). For the 8-step path under thirst, this appears from update 100 on the unstructured types and by 750 on the structured ones, and reaches 0.20--0.37 on all four map types by 2{,}000, while the path code itself weakens over the same updates (Fig.~\ref{fig:act3}e).

Further patches and how they change over training are detailed in Supplementary Section~\smActThree. The body acts through perception rather than as a stored level: its levels are only partly readable from the state, and writing a water level into the state does not act like thirst (Supplementary Table~\smTabBodyReadouts{} and Section~\smActThree).

\section*{Discussion}

The recurrent state of a small model-free agent keeps a bounded memory of where the agent is, where it has been and where its water and food lie. The policy uses this memory to hold its course and to return to its main water for its next drink. Perceived need regulates both its use and its retention: thirst brings returns to remembered water forward on every map type, and need makes the state hold its contents more firmly, for the path increasingly over training. Taken together, the state passes both tests set out above: it holds information beyond what the agent observes, and the policy acts on it. In this sense it is a world model, a minimal one like the desert ant's.

Three features characterise this world model. First, it is built from the agent's own displacement. The observation holds no position and no record of the agent's moves, yet the state holds displacements its views cannot supply, among them the spawn offset, much as the ant keeps a vector to its point of departure. Unlike the ant, which senses its heading with a skylight compass and its distance with an odometer \citep{wehner2003desert}, our agents sense neither: a move shows in the view only where neighbouring tiles differ. The state must therefore infer each move, from the shift of the view where there is one and possibly from the move its policy favoured, whereas networks trained to path-integrate are usually given their velocity as input \citep{banino2018vector, cueva2018emergence}. Second, everything we found can be held in a few self-centred pointers, each a vector from the agent to a place: the recent path, the spawn cell, the main water and the nearest foliage. None of it requires a map, just as the ant's homing rests on an egocentric guideline rather than a map of its surroundings \citep{wehner2003desert}. Third, it is selective: the state holds the recent path, the main water and the nearest foliage seen at every age, whereas the agent's position and spawn offset largely fade within a few dozen steps. It is minimal compared with explicit world models, which are trained to predict observations \citep{ha2018world, hafner2023mastering}, and with the maps and plans found in other agents \citep{wijmans2023emergence, bush2025interpreting}.

How much an agent keeps differs widely between studies: blind navigation agents remember about 1,000 steps of an episode \citep{wijmans2023emergence}, and foraging agents encode their position relative to their start up to 50 to 100 steps back and ahead, but only when trained with an auxiliary path-integration loss, and more so as training proceeds \citep{simmons2026deep}. Our agents form their memory under the survival reward alone. What it holds differs with the network, the world and training. A smaller comparison suggests that wider networks keep more of the long lags. With the width fixed, the path code forms early in training on every map type, as many chess concepts do in AlphaZero \citep{mcgrath2022acquisition}, and then weakens, but the map types differ in what follows. On the structured types, the code and its use fall together as agents settle into a home routine of returns to their main water, reminiscent of trapline foraging, in which animals revisit known sites along a regular route \citep{ohashi2009trapline}. On the unstructured types no routine forms: the path is still used although its code weakens, and agents keep less of it late in life. Whether the routine causes the fall, and what in a world makes a memory worth keeping, remain open.

Homeostatic accounts of consciousness have also been extended to machines \citep{man2019homeostasis, krauss2020will}. In earlier work, we proposed that studying how self-models and world models emerge and interact in artificial agents could help identify the computational prerequisites of core consciousness \citep{immertreu2025probing}. Here, alongside its world model, the recurrent state partially encoded the agent's bodily condition. This representation may be a rudimentary functional analogue of Damasio's protoself.

Within the \gls{rec} framework introduced above \citep{schilling2026recursive}, the self-model and the world model are functionally interdependent. The internal state of the body shapes which aspects of the environment are behaviourally relevant, while interactions with the environment alter the bodily state that subsequently shapes cognitive processing. Our experiments identify several components of this recursive interaction. Perceived thirst accelerated returns to remembered water sources, while hunger and thirst generally increased the persistence of spatial memories, even when the sequence of external observations remained unchanged. For the recent path, this effect grew over training even as the path itself became harder to decode. Conversely, weakening the spatial representation of its main water reduced the agent's success in restoring its water level. These findings are consistent with the prediction that perturbations of homeostatic signals should produce coordinated changes across multiple cognitive and behavioural domains \citep{schilling2026recursive}.

Whether these effects are mediated by an internal self-model remains an open question. Although bodily variables were partially represented in the recurrent state, directly manipulating the decoded water level did not consistently reproduce the effects of perceived thirst. A further question, central to Damasio's account of the core self, is whether the agent represents how its own interaction with a particular object in the environment changes its bodily condition. Establishing such a representation would constitute a further step toward understanding the emergence of integrated self-models and world models in artificial systems.

The agent's simulated body consists of just three numerical variables and lacks the vulnerability of a living organism \citep{man2019homeostasis}. A richer body whose low levels impair sensing and moving would show what vulnerability adds. None of this speaks to experience \citep{immertreu2025probing}.

Our probes find only the contents we look for, and only some of these were edited to test their use. Each edit acts along one linear read-out per target, fitted across all ages and situations. Read-outs of different contents can overlap, so an edit may move more than its target, and one without effect shows only that the edited directions are unused, not that the content is. Read-outs specific to an age or a phase of a trip and a mechanistic analysis of how the network forms and combines its contents would show more precisely what the state holds and what is used.

The world and the agents are deliberately simple, a 64-unit \gls{lstm} in a grid world, so that many runs can be trained and probed, and the experiments are easier to control and to interpret, at the cost of realism and scale. A natural progression leads from this world to simulations with richer social and ecological dynamics and detail, and finally to robots in the real world. Along it, varying the network as well, in width, depth and architecture, such as transformers or state-space models, and the training, in its algorithm and length, would show how world, network and training each shape what the agents keep and how they interact. Instead of being set by hand, all three could co-evolve with the agents, as environments \citep{parker2022evolving}, architectures \citep{stanley2019designing} and training settings \citep{jaderberg2017population} do in other work, steered toward worlds that demand a world model.

A world model need neither be built in nor explicitly rewarded. A small model-free agent, rewarded only for keeping its body viable, forms a minimal one: a bounded memory of its own path and of the places it needs, which its policy uses and its perceived body regulates. This memory is not fixed by the network. It grows and recedes over training, shaped by the world the agent lives in and the way of life it learns.

\phantomsection
\section*{Methods}
\label{sec:methods}

\begin{figure}[tbp]
    \centering
    \includegraphics[width=\linewidth]{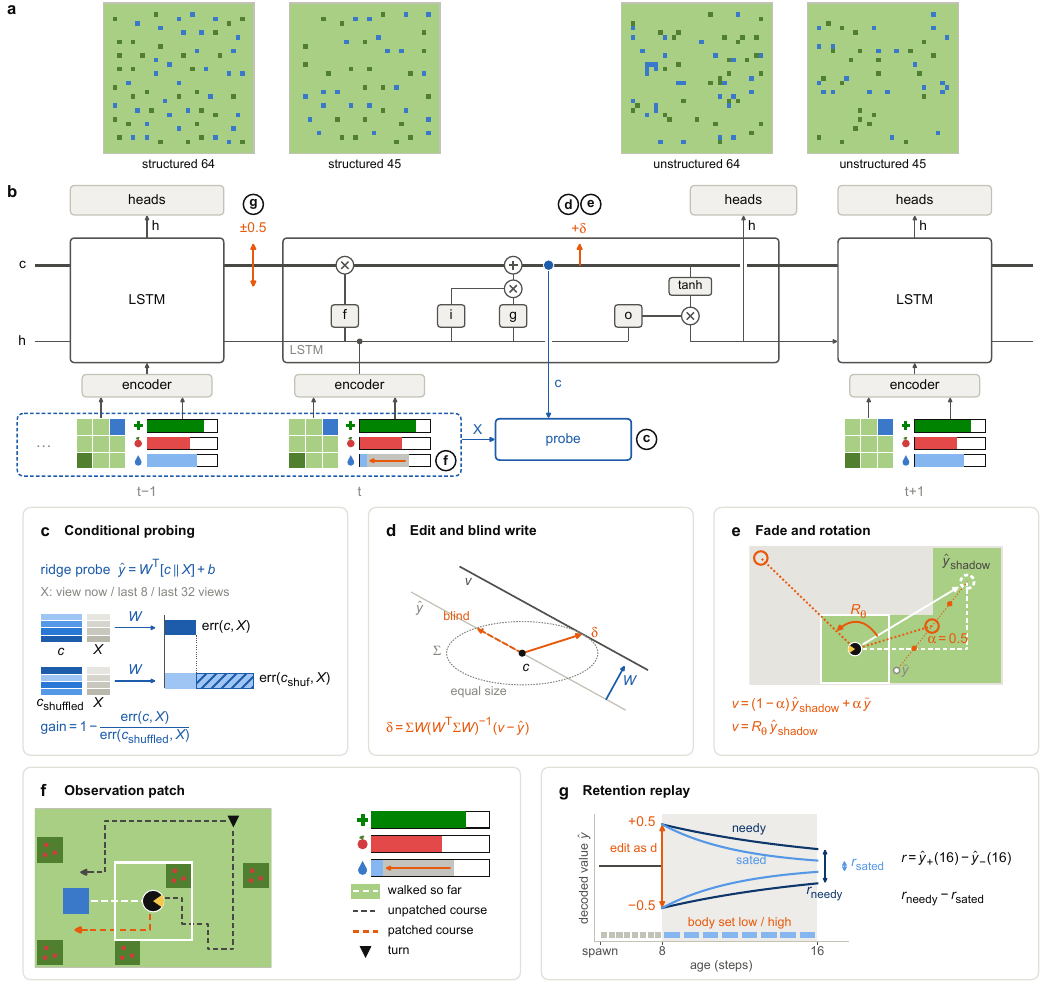}
    \caption{\textbf{Where the methods act.} \textbf{a},~One recorded map per type at update 2{,}000 (colours as in Fig.~\ref{fig:setup}); on structured maps no $3\times3$ view holds more than one resource tile. \textbf{b},~The network over three steps, step $t$ drawn as the \gls{lstm} cell; its output $h$ and cell state $c$ carry over. Circled letters mark where the methods of \textbf{c}--\textbf{g} act. \textbf{c},~Conditional probing: one ridge probe on $c$ and the views $X$, one on a shuffled $c$ and $X$; the gain is the share of the shuffled probe's error that $c$ removes (hatched). \textbf{d},~The edit $\delta$ is the smallest change of $c$, measured on the states' covariance $\Sigma$ (dotted ellipse), that moves the read-out $\hat y$ to a target $v$; the blind write, of the same size, moves $c$ along the level line of $\hat y$, unseen by the read-out. \textbf{e},~Targets for the offset to the position 8 steps back (map as in Fig.~\ref{fig:setup}a, b; white dashed line: the last 8 steps). From the shadow's value, an unedited copy (white arrow), the fade moves a share $\alpha$ toward the mean $\bar y$ and the rotation turns it by $\theta$; the edit of \textbf{d} writes the targets (orange rings) into $c$. \textbf{f},~The observation patch sets the perceived water or food level low (need) or high (satiety); here thirst on a trip from the main water (blue tile), scored by whether the agent returns earlier than unpatched. \textbf{g},~Retention replay: at age 8 the edit of \textbf{d} shifts the decoded value by $+0.5$ in one copy of the replayed life and by $-0.5$ in another; $r$ is how far apart they still decode at age 16, with water or food set low (needy) or high (sated) in between. Schematic except \textbf{a}.}
    \label{fig:methods}
\end{figure}

\subsection*{Study Design}
\label{sec:study_design}

Agents must find water and food to stay alive in a multi-agent grid world, seeing only a $3\times3$ crop around themselves and rewarded only for changes in their health. The study asks three questions of their recurrent state: what it holds beyond what the agent's recent views show, whether the policy uses it, and how the perceived body steers its use and what it keeps. They are answered by probing the state, editing it and patching the body levels the agent perceives (Fig.~\ref{fig:methods}), each against a control matched in everything but what it tests. Four map types cross two resource placements, spread out (\emph{structured}) or at random (\emph{unstructured}), with two tile counts, 64 and 45 (Fig.~\ref{fig:methods}a). Each map type is named by both, as in structured 64. Map types were chosen so that each analysis had enough events (e.g.\ thirsty agents with water they had seen out of view), which become rare once resources are too plentiful or scarce. Each map type was trained five times, from different seeds, to 2{,}000 updates, where the agents were evaluated. Three of the five runs of each map type (seeds 1--3) were also followed through training, from update 25 on. All experiments were run on structured 64, and the main ones were repeated on the other three map types. A memoryless control, five further runs on structured 64 with the state reset before every step, shows what the probes and behaviour owe to memory. The sweep to which structured 64 belongs and the counts behind the choice of map types (Supplementary Table~\smTabMapChoice) are given in Supplementary Section~\smDesign, every training run in Supplementary Table~\smTabRuns, which analysis was run on which map type in Supplementary Table~\smTabDesign, and the methods behind results reported only in the supplement in Supplementary Section~\smAnalysisMethods.

\subsection*{Environment and Maps}

Agents were trained in \gls{nmmo} 2.1.2 \citep{suarez2023neural}, chosen for its survival mechanics, which allow a homeostatic reward. We enabled only the terrain, resource, combat and progression systems. All agents spawn at the start of an episode and none respawns, so the episode ends when every agent has died, or after 2{,}048 steps. Each agent's body has three levels that all start at 100: food, water and \gls{hp}. Food and water decrease each step by a depletion rate. Agents drink by standing next to a water tile and eat by stepping onto foliage, each time restoring a fixed fraction of the maximum. An eaten foliage tile regrows with a fixed probability per step, whereas water can be drunk again on the next step. \gls{hp} falls each step that food or water is at zero, by a starvation or dehydration rate, and when the agent is attacked, by damage scaled with the attacker's skill level. It recovers by a fixed fraction of its maximum per step while food and water both exceed 50. The only reward is homeostatic, the change in the agent's health,
\begin{equation}
    r_t = 0.01\,(\text{HP}_t - \text{HP}_{t-1}),
\end{equation}
with $-1$ on death. Supplementary Table~\smTabEnv{} lists the parameters.

Each map is a $33\times33$ playing area enclosed by a void border, shared by ten agents (Fig.~\ref{fig:methods}a). Its two outer rings are grass, and agents spawn at random on the outermost one. Inside them lie the resource tiles, half water and half foliage in random assignment. In structured maps, each tile is placed at a random cell that keeps every $3\times3$ view to at most one tile. Once no such cell is left, a repair step moves single tiles to nearby cells that keep the rule, freeing cells for further tiles, so the tile count is reached without the tiles forming a regular grid: the rule keeps tiles apart but does not fix where unseen ones lie. In unstructured maps, the same number of tiles is placed at random. Each run was trained on a pool of 4{,}000 maps, and the episodes recorded for analysis used 4{,}000 further maps from a disjoint seed range. As a check, agents were also trained on maps of \gls{nmmo}'s original generator, with naturalistic terrain (Supplementary Fig.~\smFigMaps; results in Supplementary Section~\smWidth).

Each agent observes a $3\times3$ tile crop centred on itself, up to ten entity rows of 15 features (ID, food, water, \gls{hp}, combat statistics, skill progress and time alive) for itself and the agents in view, the episode step and an action mask (Supplementary Table~\smTabObs). Actions are multi-discrete: movement (four directions or stay), attack style (melee, range or magic) and attack target (none or a visible agent). We reduced \gls{nmmo}'s default vision radius from 7 to 1, so that agents see only their immediate surroundings and must remember the rest of the map, and its combat reach from 3 to 1, so that they attack only what they see. We also removed the absolute row and column coordinates, so the observation does not tell an agent where it is.

\subsection*{Agents and Training}

The network is the \gls{nmmo} baseline \citep{neuralmmo_baselines, bloomin2023neurips} without its inventory, market and task encoders (Supplementary Fig.~\smFigNetwork). A tile encoder embeds the material of each tile in the crop in 32 dimensions and applies two convolutions, with 32 and 8 kernels of size 3, and a linear layer, each followed by a ReLU. An entity encoder passes the agent's own row, found by its ID, through one linear layer with a ReLU, and all ten entity rows, its own and empty ones included, through another without one, giving one entity embedding per row. The tile output, the own-row output and the mean of the entity embeddings, each 64-dimensional, are concatenated, projected to 64 dimensions and fed to a single-layer \gls{lstm} with 64 units. Linear heads map its output $h$ to logits for movement and attack style and to the value estimate. For the attack target, each other agent in view is scored by the dot product between a linear projection of $h$ and that agent's entity embedding, and not attacking scores zero. The action mask removes invalid choices, and each action is sampled from the softmax over the remaining logits. The recurrent state is reset at the start of every life.

All agents share one policy, trained with \gls{ppo} \citep{schulman2017proximal} using generalized advantage estimation \citep{schulman2015high}, entropy regularization and the Adam optimizer \citep{kingma2014adam}, implemented in PufferLib \citep{suarez2024pufferlib, suarez2025pufferlib} and CleanRL \citep{huang2022cleanrl}. Training ran for 2{,}000 updates, each on 65{,}536 newly collected agent steps, $1.3\times10^{8}$ in total, with backpropagation through time over 8 steps. Checkpoints were saved every 25 updates. The learning rate was annealed linearly toward zero over $3\times10^{9}$ agent steps, so by update 2{,}000 it had fallen by 4\,\%. Most hyperparameters were kept from the \gls{nmmo} baseline (Supplementary Table~\smTabHp).

\subsection*{Recorded Episodes}

We recorded 2{,}400 episodes per run at update 2{,}000 and, for the runs followed through training, 800 episodes per checkpoint from update 25 to 2{,}000. All episodes ran on the maps reserved for recording, with actions sampled from the policy, as in training, rather than chosen greedily. Per life we stored the agent's position, body levels and actions at every step, and per episode the map with every depletion and regrowth of a resource tile. Together they let us reconstruct, at any step, what the agent saw and which resources were available where. At selected steps we also stored a record of the agent's state: the \gls{lstm} output $h$ and cell state $c$ after the current observation has been processed (Fig.~\ref{fig:methods}b), and the last 32 observations including the current one. Records were taken at eight ages drawn uniformly over each life (\emph{sampled}) and at fixed ages since spawn for every agent that reached them (\emph{fixed}; analyses report the ages that are powers of two from 8 to 256). Supplementary Table~\smTabCollections{} lists all collections with their fixed ages.

Probes and read-outs were fitted separately for every run and checkpoint, with episodes split by map into training, validation and test sets (70/15/15). Each probe and read-out selected its hyperparameters on the validation set and was scored on the test set, so no reported number comes from a map seen during fitting.

\subsection*{Needs, Main Water and Trips}\phantomsection\label{sec:m-needs}

Agents were classed by need at each step as thirsty (water $\le 40$, food $\ge 70$), hungry (the reverse) or sated (both $\ge 70$). Several analyses follow the agent away from water it has drunk from and back, the clearest situation in which it acts on something out of view. Three definitions describe this cycle. The \emph{main water} is the water cell the agent has drunk from on the most separate visits so far. Because \gls{nmmo} refills water when an agent starts a step beside a water tile, each drink is credited to the water cells next to the agent's previous position. A drink up to two steps after the previous one continues the same visit. A \emph{trip} begins when the agent leaves the main water, at the last step at which the main water is in view before the agent gets at least 4 tiles (Chebyshev, i.e.\ well out of view) away from it, and ends when the agent stands beside the main water again, when it drinks at another water, or when its life ends. The \emph{turn home} is the last step of a trip at which the agent is farthest in walking distance (Manhattan) from its main water.

\subsection*{Probes}\phantomsection\label{sec:m-probes}

A probe is a simple model trained to predict a target from a network's activations \citep{alain2016understanding, belinkov2022probing}. Our probes ask whether the \gls{lstm} cell state $c$, which carries the network's memory, holds information about a target beyond what the agent's observations show. A probe's score alone cannot answer this, because a probe may learn part of the task itself rather than read it out \citep{hewitt2019designing}. Nor can a comparison with a separate probe on the observations, since $c$ may score below them yet hold information they lack, and the two probes would differ in input size and thus capacity. Following conditional probing \citep{hewitt2021conditional}, we therefore compared a probe on $c$ and a set of observations $X$ together with a control probe on $X$ and a shuffled $c$, fitted in the same way (Fig.~\ref{fig:methods}c). Shuffling $c$ across records within each split gives $c_{\text{shuffled}}$, which matches $c$ in size and distribution but no longer belongs to its record.

We probed three kinds of target, all given as row and column. Each is either a cell or an offset, the displacement from the agent's current cell to another cell. For position, these were the agent's current cell in the playing area and its spawn offset to the cell where it spawned. For remembered resources, they were the offsets to the main water and to the nearest foliage tile seen earlier in the life, each on records with no tile of that resource in view. For the path, they were the offsets to the cell the agent stood on $k$ steps earlier, for $k = 8$ and 32. $X$ was the current observation for position and remembered resources, and, for the offset $k$ steps back, the observations of those $k$ steps, stacked.

The probes were linear models, $\hat y = W^\top x + b$ with weights $W$ and intercept $b$ on an input $x$, fitted as ridge regressions on inputs scaled to zero mean and unit variance with the statistics of the training records, solved in closed form. A linear probe is less able than an expressive one to learn the task itself, and it measures what the policy's own linear heads can use. Regressing coordinates rather than classifying cells keeps the geometry of the map. Probes were fitted separately at each fixed age, since both what an agent has experienced and what it may still remember of it change with age. Each probe's two outputs, row and column, were scored together by their mean Euclidean error in tiles over $N$ records,
\begin{equation}
    \mathrm{err} = \frac{1}{N}\sum_{i=1}^{N} \lVert \hat y_i - y_i \rVert_2,
\end{equation}
where $y_i$ is the target of record $i$, a pair of row and column, and $\hat y_i$ its prediction. The ridge penalty was the one of eight powers of ten, from $10^{-6}$ to 10, with the lowest error on the validation maps. Position targets, whose true values are whole cells, were predicted as whole cells, rounded and clipped to the map before scoring; the offsets of the path and of remembered resources were scored as predicted. A two-layer perceptron served as a non-linear comparison (Supplementary Sections~\smProbes{} and~\smProbeTrust).

The gain is the share of the control probe's error that the real $c$ removes, which keeps it comparable between targets and ages whose errors differ in size,
\begin{equation}
    g = 1 - \frac{\mathrm{err}(c, X)}{\mathrm{err}(c_{\text{shuffled}}, X)},
\end{equation}
with $\mathrm{err}$ computed on the test maps for each of the two probes. Along training and between map types, where agents' trips change in length and straightness, the gain was compared at equal length of the true offset. The probes were refitted on the records whose true offset was 2 to 5 tiles long, a range that held at least 100 test records in every network compared (Fig.~\ref{fig:act1}d,~e), so that a change in the gain does not reflect a change in how far agents walk. Supplementary Tables~\smTabProbeGainFrame--\smTabProbeGainBufferThirtytwo{} list the gains with their seed ranges; the errors behind them are in the source data. Each gain rests on at least 100 test records per network; for the memoryless control at age 256, whose agents rarely live that long, a larger collection was recorded.

\subsection*{State Edits}\phantomsection\label{sec:m-edits}

To test whether the policy uses what the probes decode, we edited that content in $c$ and analysed the change in the agent's behaviour \citep{elazar2021amnesic, taufeeque2024planning, bush2025interpreting}. Two offsets were edited, to the recent path and to the main water: a fade removed a share of the offset, a graded form of concept erasure \citep{belrose2023leace}, and, for the path, a rotation turned it to point elsewhere, changing the content rather than removing it \citep{ravfogel2021counterfactual}. A change in behaviour alone could come from the disturbance of any write, which earlier work controls with random edits of matched size \citep{elazar2021amnesic, bush2025interpreting}. Our third edit, a \emph{blind} write of the same size, also left the decoded offset unchanged. The content counts as used where editing it changes the behaviour more than the blind write does, and in the way the content predicts.

A linear probe also shows how to change what it decodes: its weights determine how a change of the activations shifts its output, so a suitable change makes it decode a chosen value \citep{nanda2023emergent, taufeeque2024planning}. The probes used for editing were fitted on $c$ alone and on the sampled records, which pool all ages, with the penalty chosen from seven powers of ten, $10^{-4}$ to 100, and otherwise like the probes above. We call them \emph{read-outs}, to keep them apart from the conditional probes, which measure what $c$ adds to the observations. To make a read-out decode a chosen value $v$, we used the change $\delta$ of $c$ with the smallest Mahalanobis length \citep{belrose2023leace}, its length in standard deviations of the states, which favours directions in which the states vary most,
\begin{equation}
\label{eq:edit}
\delta = \Sigma W (W^\top \Sigma W)^{-1}(v - \hat y),
\end{equation}
where $\hat y$ is the value decoded before the edit, $W$ the read-out's weights and $\Sigma$ the covariance of $c$ over the training records, with $10^{-3}$ of its mean eigenvalue added to the diagonal. Such a change leaves unchanged every linear read-out of $c$ whose output is uncorrelated with this one's over the training records, and moves read-outs of correlated contents along with it (Supplementary Table~\smTabCrosstalk{}). The edit was written into $c$ after each step's \gls{lstm} update and before the heads read it, so it acts on that step's action and is carried forward in the state (Fig.~\ref{fig:methods}d).

An \emph{event} is a step at which an agent meets the conditions given below for each offset; each agent was edited at most once per episode, and events were analysed per need class. Each edit was held for 16 steps. Alongside the agent ran a \emph{shadow}, an unedited copy of its state stepped on the same observations. At every step, Eq.~(\ref{eq:edit}) set the read-out to a target $v$ derived from the shadow's decoded value $\hat y_{\text{shadow}}$, so each edit is measured against what the unedited network holds and does not build up over the hold. Each event received one of the three edits, drawn at random. The \emph{fade} set
\begin{equation}
v = (1-\alpha)\,\hat{y}_{\text{shadow}} + \alpha\,\bar{y}, \qquad \alpha \in \{0, 0.25, 0.5, 0.75, 1\},
\end{equation}
where $\bar{y}$ is the read-out's mean over the network's recorded states, so it removes a share $\alpha$ of the content (Fig.~\ref{fig:methods}e). The \emph{rotation} set $v = R_\theta\,\hat y_{\text{shadow}}$, the shadow's decoded offset turned by a random angle $\theta$, fixed for the event. The blind write kept the read-out at $\hat y_{\text{shadow}}$ and added a change of the size of the $\alpha = 1$ write in a subspace of the same rank that the read-out cannot see. To keep edits within the range of states the network was trained on, no write could exceed a Mahalanobis length of 10. Events where any edit could have needed a larger write were skipped before the edit was drawn (0--2.7\,\% of events per network), and an edit that would have exceeded it later stopped at that step (at most 0.6\,\%), with the event kept. At $\alpha = 0$ the fade writes nothing, so the edited state should stay equal to its shadow; this tests that the shadow runs the network's own computation. The largest difference of any unit over the hold, $|c - c_{\text{shadow}}| / \max(1, |c_{\text{shadow}}|)$, exceeded $10^{-3}$ in at most 0.07\,\% of the $\alpha = 0$ events in any network, through rounding.

The path edits were made on walking agents at least 4 tiles (Manhattan) from their position 8 steps earlier. The target was the offset to that position, and the agent's \emph{heading} is the direction away from it. Each path edit was scored by forward progress, the agent's net displacement along its heading over the next 8 steps, per move made. For the rotation, the angle by which the course turned from the heading over those 8 steps was compared with the angle between the true and the edited offset, averaged per 45$^\circ$ bin of the latter as circular means.

The main-water edits were made on agents on a trip (\hyperref[sec:m-needs]{Needs, Main Water and Trips}) that were approaching their main water out of view: at least 4 tiles (Chebyshev) and at most 8 tiles (Manhattan) from it, with no water in view, and more than half a tile (Euclidean) nearer to it than 8 steps earlier. The target was the offset to the main water. Each main-water edit was scored by whether the agent's first drink within 16 steps was taken at the main water. How much this share falls with the fade is the least-squares slope of the share on $\alpha$ over the five fade levels ($\alpha = 0$ to 1), given in points from intact to fully removed; other effects of removal compare $\alpha = 1$ with the intact agent.

\subsection*{Perceived Body}\phantomsection\label{sec:m-body}

The agent's observation holds its own water and food levels. We set these perceived levels to chosen values in two ways: while the agent acted, to test how they steer its behaviour, and while its recorded observations were replayed, to measure how they change what the state keeps. While the agent acted, a \emph{patch} set its water or food level to 10, for perceived thirst or hunger, or to 95, for satiety (Fig.~\ref{fig:methods}f). At each event the water level, the food level or neither was patched, assigned in turn to whichever had the fewest events so far, and patched events were compared with unpatched ones. Events were of two kinds.

The first kind was any step at which the agent had no water in view and the nearest water it had seen lay at least 3 tiles (Manhattan) away; sated agents were shown need and thirsty agents satiety for 8 steps; as a control, thirsty agents were shown a food level of 95, which leaves their need unchanged, since their food is already at least 70. Each patch was scored by drinking and eating within those steps. The second kind was the step 12 steps before the turn home of a trip that returned to its main water in the unpatched run (\hyperref[sec:m-needs]{Needs, Main Water and Trips}), one such trip drawn at random per agent and episode. Only trips that go out for more than 12 steps qualify, so this samples the longer trips (9--18\,\% of returned trips on structured 64). Agents of every need class were shown need for 16 steps and analysed together. To find the turn, each episode was first run without patches and then again from the same seeds with them. Another agent's earlier patch can change the second run before an agent's own; up to the patch, the second run repeated the first in 85--99.2\,\% of events per network, and only those events were analysed. These patches were scored 4 steps after the turn of the unpatched run: whether the agent had by then reached the main water of that trip, standing next to it, and whether it had drunk from any water.

The replay measures how much of a memory the state keeps over the next steps, its \emph{retention} (Fig.~\ref{fig:methods}g). Each record at age 16 was replayed from spawn, where the state is zero, on its recorded observations, reproducing the recorded state to within $10^{-3}$. At age 8 the replay was split into two copies, which the minimal edit of Eq.~(\ref{eq:edit}) changed so that a read-out's output moved by $+0.5$ and $-0.5$, respectively, leaving them 1 apart. Both copies were then run on the agent's next 8 recorded observations. The retention is how far apart they still decode at age 16, averaged over the read-out's outputs: 1 where the edit is kept in full, 0 where it is lost. Each pair was run with the water or food value in each of these 8 observations set to the 10th percentile of the records (needy) and again to the 90th (sated), so that the two runs differ only in the perceived level, and the two retentions were compared within each record. Percentiles were used because the levels agents have differ between checkpoints and maps.

\subsection*{Statistics}\phantomsection\label{sec:m-stats}

The unit of replication is the training run: five runs per map type, trained from different seeds, each analysed on its own, and three of them (seeds 1--3) through training. Unless stated otherwise, numbers in the text are ranges over the runs analysed, from the run with the lowest value of a measure to the run with the highest. Figures show the mean $\pm$ s.d.\ over runs. Within a run, 95\,\% intervals are from a bootstrap over whole episodes, because the records and events of one episode share a map and its agents and therefore are not independent. No hypothesis tests were run; an effect is said to hold in every run when its value has the same sign in each. The events per arm and the episodes run for every reported intervention are given in Supplementary Table~\smTabSamples, and the events per run for each need in Supplementary Table~\smTabNeedSamples.

\clearpage

\section*{Data Availability}
The source data behind every figure, table and reported number in the main text and Supplementary Information are deposited at Zenodo (\url{https://doi.org/10.5281/zenodo.25533829}), with a manifest that records the analysis and code version behind each result. The trained networks are deposited with them: every checkpoint that a reported result reads, both as the saved PyTorch module that the code loads and as a plain state dictionary. The recorded episodes are too large to deposit. Each episode's map and seeds follow from its collection seed, so the released code, configurations and networks regenerate them, up to numerical differences between machines.

\section*{Code Availability}
The modified environment and map generators, the training configurations with their random seeds, the code for recording, probes, state edits and patches, and the scripts that produce every figure and table and check every number in the text against the results are available at \url{https://github.com/MathisImm/world-models-in-rl-agents} and archived at Zenodo (version 1.0: \url{https://doi.org/10.5281/zenodo.25537873}).

\section*{Acknowledgements}
The authors gratefully acknowledge the scientific support and HPC resources provided by the Erlangen National High Performance Computing Center (NHR@FAU) of the Friedrich-Alexander-Universit\"at Erlangen-N\"urnberg (FAU). The hardware is partially funded by the German Research Foundation (DFG).

\section*{Funding}
This work was funded by the Deutsche Forschungsgemeinschaft (DFG, German Research Foundation) through grants KR\,5148/3-1 (510395418), KR\,5148/5-1 (542747151), KR\,5148/10-1 (563909707) and GRK\,2839 (468527017) to P.K., and SCHI\,1482/3-1 (451810794) and SCHI\,1482/6-1 (563909707) to A.S.

\section*{Author Contributions}
M.I.: conceptualization, data curation, formal analysis, investigation, methodology, software, validation, visualization, writing---original draft, writing---review and editing. A.S. and P.K.: conceptualization, funding acquisition, project administration, supervision, writing---review and editing. T.K.: resources, writing---review and editing. All authors read and approved the final manuscript.

\section*{Competing Interests}
The authors declare no competing interests.

\section*{Use of Artificial Intelligence}
Large language model assistants, Anthropic's Claude models (mostly Opus 5.0 to 5.5) in Claude Code, assisted with programming and literature search, helped brainstorm and evaluate analyses and controls, and supported the writing. Google's Gemini was used occasionally for information gathering. The authors designed the study, decided on every analysis, control and claim, inspected all assisted code and results, revised all text and checked every cited source. All figures are generated by code from the source data. The authors take full responsibility for the content.

\bibliographystyle{unsrtnat}
\bibliography{references}

\ifcombined
  \clearpage
  \section*{Supplementary Information}
  \setcounter{section}{0}\setcounter{figure}{0}\setcounter{table}{0}
  \renewcommand{\thesection}{S\arabic{section}}
  \renewcommand{\thefigure}{S\arabic{figure}}
  \renewcommand{\thetable}{S\arabic{table}}
  \renewcommand{\theHsection}{S\arabic{section}}
  \renewcommand{\theHfigure}{S\arabic{figure}}
  \renewcommand{\theHtable}{S\arabic{table}}
  \section*{How this Supplement is Organized}

Section~\ref{supp:results} extends each part of the main text, in its order, with the probes' controls, further analyses, the other map types, training stages and seeds, and ends with the sample sizes. Section~\ref{supp:methods} adds to the Methods: the study design, the recorded episodes, probe details, the methods of results reported only in this supplement, and the parameters of the observation, environment and training. The source data for every figure and table, including the errors behind the probe gains, are deposited at Zenodo (\url{https://doi.org/10.5281/zenodo.25533829}).

\section{Supplementary Results}
\label{supp:results}

Unless stated, numbers refer to the five structured-64 seeds at update 2{,}000: a range gives the lowest and the highest seed, a single value the mean over seeds. ``With longer training'' marks seed 1 at 5{,}000 updates; pilots are marked as such. Every number is produced by a committed analysis script from the files collected for the paper (Section~\ref{supp:samples}).

\subsection{Probe trust}
\label{supp:probe_trust}

\paragraph{Positive control.} The position follows exactly from the spawn cell and the displacements since spawn. Up to age 32 the last 32 displacements cover the whole life, and there the ridge probe recovers the position from them and the spawn cell without error (largest error 0.00 tiles, every map type and seed, ages 8--32). A probe that failed this could not be trusted to find position in the state.

\paragraph{The probe floor.} The memoryless control is trained like the agents, but its state is reset before every step, so its $c$ holds nothing beyond the current observation. Any gain it shows is what the probes wrongly credit to memory, such as non-linear features of the current view that the linear control misses. Its gains beyond the current view are given with the main results (Fig.~\mainFigActOne{}a--c); beyond the last 32 views they stay at 0.00--0.09 on every target and age (seed means). The largest gain of any single seed, on any target, age and baseline, the current view included, is 0.20: the most the probes credit to memory where there is none.

\paragraph{A non-linear probe.} A two-layer perceptron, regressing the same targets on the same inputs, reads every code with lower error than the linear probe (Table~\ref{tab:supp_mlp}). Its gains beyond the observation window are similar or larger, except on the 8-step path at age 16, and fall with age in the same way, so the linear gains are mostly conservative.

\begin{table}[ht]
\centering
\caption{\textbf{Linear and perceptron probes on structured 64.} Error of $c{+}X$ and of the shuffled control in tiles, and the relative gain, mean over five seeds at update 2{,}000. $X$: the current observation (position family) or the last 8 observations (path and resources).}
\label{tab:supp_mlp}
\small
\begin{tabular}{llcccccc}
\toprule
& & \multicolumn{3}{c}{Ridge} & \multicolumn{3}{c}{Perceptron} \\
\cmidrule(lr){3-5}\cmidrule(lr){6-8}
Target & Age & $c{+}X$ & shuffled & gain & $c{+}X$ & shuffled & gain \\
\midrule
Position & 8 & 8.51 & 13.81 & 0.38 & 7.63 & 13.72 & 0.44 \\
Position & 32 & 10.27 & 11.51 & 0.11 & 9.65 & 11.43 & 0.16 \\
Spawn offset & 8 & 2.27 & 5.43 & 0.58 & 1.22 & 5.25 & 0.77 \\
Spawn offset & 32 & 8.41 & 11.10 & 0.24 & 7.21 & 11.09 & 0.35 \\
8-step path & 16 & 2.32 & 3.82 & 0.39 & 1.39 & 2.12 & 0.34 \\
16-step path & 32 & 3.84 & 4.81 & 0.20 & 3.16 & 4.27 & 0.26 \\
Nearest water & 16 & 2.80 & 3.58 & 0.22 & 1.87 & 2.76 & 0.32 \\
Nearest foliage & 32 & 2.53 & 3.09 & 0.18 & 1.98 & 2.94 & 0.32 \\
\bottomrule
\end{tabular}
\end{table}

\paragraph{Withheld cells.} A seed's gain is reported only where its test maps hold at least 100 records. No value in the main figures is withheld. The memoryless control at age 256, whose agents rarely live that long, reaches the minimum because it was recorded in a larger collection of its own (Table~\ref{tab:supp_collections}), used there and in the probe tables. In the probe tables 16 of 2{,}254 seed values are withheld, all at age 64 on Original Hard. The matched-distance refits apply the same minimum to every bin of true distance in every network compared. A gain is also withheld where its shuffled control errs more than 1.5 times the constant predictor (5\,\% above it for the perceptron), because a control that bad inflates the gain. This withholds no reported value: the controls in the probe tables err at most 0.6\,\% above the constant and the median 12\,\% below it.

\paragraph{Full tables.} Tables~\ref{tab:supp_probe_gain_frame}--\ref{tab:supp_probe_gain_buffer32} give every probe gain at update 2{,}000 with its seed range on the four map types and the memoryless control: beyond the current view the position family and, on structured 64 and the memoryless control, the memory targets; beyond the last 8, 16 and 32 views the memory targets. The Original Easy and Hard maps appear where the text uses them, beyond the current view and the last 8 views. Their structured-64 and memoryless columns hold every value of Fig.~\mainFigActOne{}a--c (268 map $\times$ target $\times$ age means, identical). Table~\ref{tab:supp_probe_longer} sets seed 1 at update 5{,}000 beside 2{,}000, beyond the last 32 views on the maps probed at both updates. The two errors behind every gain, and the values of every other main-figure panel, are in the source data.

{\scriptsize\setlength{\tabcolsep}{1.5pt}
\begin{longtable}{llccccccc}
\caption{\textbf{Probe gains beyond the current view: where the agent is, update 2{,}000.} The share of the error of the probe on the current view with a shuffled state that the state removes, mean (min--max) over seeds; columns are maps (number of seeds). The gains are not matched for trip length, which differs between maps: they show what the state holds on each map, while the map types are compared at equal true distance (Fig.~\mainFigActOne{}e). The position and spawn offset rows of s64 and the memoryless control are Fig.~\mainFigActOne{}a. $<$100: every seed withheld, fewer than 100 test records; --: not probed at this age; withheld values: Section~\ref{supp:probe_trust}.}\label{tab:supp_probe_gain_frame}\\
\toprule
Target & Age & s64 (5) & s45 (5) & u64 (5) & u45 (5) & memoryless (5) & Easy (2) & Hard (2) \\
\midrule
\endfirsthead
\toprule
Target & Age & s64 (5) & s45 (5) & u64 (5) & u45 (5) & memoryless (5) & Easy (2) & Hard (2) \\
\midrule
\endhead
\bottomrule
\endlastfoot
position & 8 & 0.38 (.37--.41) & 0.38 (.37--.41) & 0.33 (.31--.36) & 0.35 (.33--.36) & 0.05 (.04--.06) & 0.35 (.35--.35) & 0.32 (.31--.33) \\
position & 16 & 0.22 (.19--.28) & 0.19 (.18--.21) & 0.11 (.08--.13) & 0.14 (.10--.16) & 0.04 (.03--.04) & 0.31 (.31--.31) & 0.14 (.14--.15) \\
position & 32 & 0.11 (.05--.17) & 0.07 (.05--.09) & 0.03 (.02--.04) & 0.04 (.02--.05) & 0.02 (.01--.02) & 0.23 (.22--.23) & 0.04 (.04--.05) \\
position & 64 & 0.08 (.04--.11) & 0.04 (.03--.05) & 0.01 (.00--.02) & 0.01 (.00--.02) & 0.01 (.00--.01) & 0.16 (.14--.17) & $<$100 \\
position & 128 & 0.08 (.04--.11) & -- & -- & -- & 0.01 (.00--.02) & -- & -- \\
position & 256 & 0.06 (.03--.08) & -- & -- & -- & 0.00 ($-$.01--.01) & -- & -- \\
spawn offset & 8 & 0.58 (.56--.60) & 0.61 (.57--.64) & 0.57 (.51--.60) & 0.59 (.56--.64) & 0.08 (.05--.12) & 0.18 (.15--.21) & 0.39 (.38--.40) \\
spawn offset & 16 & 0.46 (.42--.51) & 0.48 (.44--.50) & 0.40 (.34--.43) & 0.48 (.44--.55) & 0.07 (.07--.08) & 0.18 (.16--.19) & 0.16 (.14--.18) \\
spawn offset & 32 & 0.24 (.18--.32) & 0.20 (.15--.24) & 0.14 (.10--.20) & 0.21 (.16--.25) & 0.02 (.02--.03) & 0.12 (.11--.12) & 0.04 (.04--.05) \\
spawn offset & 64 & 0.11 (.02--.21) & 0.04 (.02--.05) & 0.01 (.00--.01) & 0.01 (.00--.04) & 0.00 (.00--.00) & 0.05 (.04--.07) & $<$100 \\
spawn offset & 128 & 0.09 (.01--.19) & -- & -- & -- & 0.01 (.00--.01) & -- & -- \\
spawn offset & 256 & 0.10 (.03--.20) & -- & -- & -- & 0.00 (.00--.01) & -- & -- \\
spawn cell & 8 & 0.51 (.50--.53) & 0.52 (.51--.55) & 0.47 (.44--.50) & 0.50 (.48--.52) & 0.05 (.05--.07) & 0.39 (.38--.39) & 0.41 (.41--.42) \\
spawn cell & 16 & 0.42 (.38--.49) & 0.41 (.37--.43) & 0.32 (.28--.37) & 0.42 (.35--.45) & 0.05 (.04--.05) & 0.36 (.36--.36) & 0.19 (.18--.21) \\
spawn cell & 32 & 0.26 (.17--.37) & 0.19 (.13--.23) & 0.12 (.09--.16) & 0.21 (.14--.28) & 0.02 (.01--.02) & 0.27 (.26--.28) & 0.05 (.05--.05) \\
spawn cell & 64 & 0.15 (.04--.25) & 0.05 (.03--.06) & 0.01 (.00--.02) & 0.02 (.00--.05) & 0.00 (.00--.01) & 0.17 (.14--.20) & $<$100 \\
spawn cell & 128 & 0.13 (.03--.23) & -- & -- & -- & 0.00 (.00--.02) & -- & -- \\
spawn cell & 256 & 0.12 (.02--.22) & -- & -- & -- & 0.00 (.00--.00) & -- & -- \\
\end{longtable}
}

{\scriptsize\setlength{\tabcolsep}{3pt}
\begin{longtable}{llcc}
\caption{\textbf{Probe gains beyond the current view: the offsets out of view, update 2{,}000.} The share of the error of the probe on the current view with a shuffled state that the state removes, mean (min--max) over seeds; columns are maps (number of seeds). The main water and nearest foliage rows of s64 and the memoryless control are Fig.~\mainFigActOne{}b.}\label{tab:supp_probe_gain_memory_frame}\\
\toprule
Target & Age & s64 (5) & memoryless (5) \\
\midrule
\endfirsthead
\toprule
Target & Age & s64 (5) & memoryless (5) \\
\midrule
\endhead
\bottomrule
\endlastfoot
8 steps back & 16 & 0.41 (.40--.43) & 0.10 (.08--.12) \\
8 steps back & 32 & 0.25 (.23--.27) & 0.11 (.10--.13) \\
8 steps back & 64 & 0.21 (.17--.23) & 0.08 (.05--.11) \\
8 steps back & 128 & 0.20 (.14--.25) & 0.07 (.05--.09) \\
8 steps back & 256 & 0.23 (.19--.28) & 0.12 (.05--.20) \\
16 steps back & 16 & 0.46 (.42--.51) & 0.07 (.07--.08) \\
16 steps back & 32 & 0.19 (.17--.21) & 0.06 (.05--.08) \\
16 steps back & 64 & 0.10 (.08--.14) & 0.04 (.03--.05) \\
16 steps back & 128 & 0.09 (.07--.12) & 0.03 (.00--.06) \\
16 steps back & 256 & 0.13 (.07--.23) & 0.06 (.02--.13) \\
32 steps back & 32 & 0.24 (.18--.32) & 0.02 (.02--.03) \\
32 steps back & 64 & 0.06 (.04--.09) & 0.02 (.01--.03) \\
32 steps back & 128 & 0.06 (.04--.10) & 0.02 (.00--.03) \\
32 steps back & 256 & 0.08 (.05--.10) & 0.04 (.02--.08) \\
nearest water & 16 & 0.30 (.28--.32) & 0.10 (.09--.13) \\
nearest water & 32 & 0.19 (.16--.23) & 0.04 (.03--.06) \\
nearest water & 64 & 0.20 (.14--.28) & 0.05 (.03--.07) \\
nearest water & 128 & 0.22 (.13--.31) & 0.02 (.01--.02) \\
nearest water & 256 & 0.21 (.08--.34) & 0.01 ($-$.01--.04) \\
nearest foliage & 16 & 0.35 (.32--.38) & 0.13 (.13--.14) \\
nearest foliage & 32 & 0.22 (.19--.26) & 0.09 (.08--.11) \\
nearest foliage & 64 & 0.28 (.20--.32) & 0.06 (.03--.09) \\
nearest foliage & 128 & 0.27 (.20--.35) & 0.04 ($-$.01--.11) \\
nearest foliage & 256 & 0.24 (.18--.32) & 0.06 (.04--.11) \\
main water & 16 & 0.32 (.29--.34) & 0.11 (.08--.15) \\
main water & 32 & 0.22 (.19--.27) & 0.05 (.03--.06) \\
main water & 64 & 0.26 (.18--.32) & 0.05 (.03--.07) \\
main water & 128 & 0.31 (.20--.46) & 0.02 ($-$.01--.03) \\
main water & 256 & 0.32 (.15--.51) & 0.05 (.02--.08) \\
\end{longtable}
}

{\scriptsize\setlength{\tabcolsep}{1.5pt}
\begin{longtable}{llccccccc}
\caption{\textbf{Probe gains beyond the last 8 views, update 2{,}000.} The share of the error of the probe on the last 8 views with a shuffled state that the state removes, mean (min--max) over seeds; columns are maps (number of seeds). The gains are not matched for trip length, which differs between maps: they show what the state holds on each map, while the map types are compared at equal true distance (Fig.~\mainFigActOne{}e). The 8 steps back rows of s64 and the memoryless control are Fig.~\mainFigActOne{}c. $<$100: every seed withheld, fewer than 100 test records; --: not probed at this age; withheld values: Section~\ref{supp:probe_trust}.}\label{tab:supp_probe_gain_buffer8}\\
\toprule
Target & Age & s64 (5) & s45 (5) & u64 (5) & u45 (5) & memoryless (5) & Easy (2) & Hard (2) \\
\midrule
\endfirsthead
\toprule
Target & Age & s64 (5) & s45 (5) & u64 (5) & u45 (5) & memoryless (5) & Easy (2) & Hard (2) \\
\midrule
\endhead
\bottomrule
\endlastfoot
8 steps back & 16 & 0.39 (.38--.40) & 0.45 (.42--.48) & 0.37 (.34--.41) & 0.43 (.40--.50) & 0.06 (.04--.08) & 0.10 (.09--.10) & 0.12 (.09--.14) \\
8 steps back & 32 & 0.23 (.22--.24) & 0.24 (.22--.27) & 0.15 (.13--.20) & 0.17 (.13--.24) & 0.09 (.07--.13) & 0.07 (.06--.08) & 0.03 (.02--.04) \\
8 steps back & 64 & 0.19 (.18--.20) & 0.15 (.13--.18) & 0.04 (.02--.07) & 0.04 (.03--.06) & 0.06 (.05--.08) & 0.04 (.03--.06) & $<$100 \\
8 steps back & 128 & 0.17 (.14--.20) & -- & -- & -- & 0.06 (.03--.08) & -- & -- \\
8 steps back & 256 & 0.20 (.17--.23) & -- & -- & -- & 0.07 (.04--.11) & -- & -- \\
16 steps back & 16 & 0.44 (.41--.48) & 0.48 (.44--.50) & 0.40 (.35--.44) & 0.48 (.44--.55) & 0.03 (.02--.04) & 0.15 (.13--.16) & 0.16 (.13--.18) \\
16 steps back & 32 & 0.20 (.18--.23) & 0.21 (.20--.24) & 0.14 (.11--.20) & 0.18 (.14--.25) & 0.05 (.04--.06) & 0.08 (.06--.09) & 0.04 (.03--.05) \\
16 steps back & 64 & 0.11 (.09--.13) & 0.09 (.06--.11) & 0.04 (.03--.06) & 0.04 (.03--.06) & 0.03 (.02--.03) & 0.04 (.03--.05) & $<$100 \\
16 steps back & 128 & 0.09 (.07--.12) & -- & -- & -- & 0.02 (.01--.05) & -- & -- \\
16 steps back & 256 & 0.11 (.08--.14) & -- & -- & -- & 0.02 (.01--.05) & -- & -- \\
32 steps back & 32 & 0.23 (.16--.30) & 0.19 (.15--.23) & 0.14 (.10--.20) & 0.21 (.16--.25) & 0.02 (.01--.02) & 0.11 (.10--.11) & 0.03 (.02--.04) \\
32 steps back & 64 & 0.05 (.04--.07) & 0.04 (.03--.05) & 0.03 (.03--.04) & 0.03 (.02--.04) & 0.01 (.00--.02) & 0.03 (.03--.04) & $<$100 \\
32 steps back & 128 & 0.05 (.04--.06) & -- & -- & -- & 0.01 (.01--.01) & -- & -- \\
32 steps back & 256 & 0.05 (.03--.08) & -- & -- & -- & 0.01 (.00--.03) & -- & -- \\
nearest water & 16 & 0.22 (.20--.23) & 0.25 (.23--.28) & 0.27 (.26--.29) & 0.31 (.28--.35) & 0.07 (.06--.09) & 0.09 (.08--.09) & 0.13 (.12--.14) \\
nearest water & 32 & 0.12 (.08--.15) & 0.11 (.09--.14) & 0.09 (.08--.13) & 0.11 (.09--.14) & 0.04 (.02--.06) & 0.09 (.08--.09) & 0.07 (.06--.08) \\
nearest water & 64 & 0.11 (.05--.18) & 0.10 (.04--.23) & 0.06 (.04--.10) & 0.08 (.06--.11) & 0.03 (.02--.04) & 0.08 (.07--.09) & $<$100 \\
nearest water & 128 & 0.13 (.07--.21) & -- & -- & -- & 0.01 (.00--.02) & -- & -- \\
nearest water & 256 & 0.13 (.06--.24) & -- & -- & -- & 0.01 (.00--.02) & -- & -- \\
nearest foliage & 16 & 0.30 (.28--.34) & 0.40 (.37--.42) & 0.42 (.40--.46) & 0.42 (.39--.46) & 0.09 (.08--.10) & 0.07 (.06--.09) & 0.12 (.10--.14) \\
nearest foliage & 32 & 0.18 (.15--.21) & 0.20 (.19--.20) & 0.23 (.18--.28) & 0.23 (.20--.26) & 0.06 (.04--.09) & 0.05 (.04--.06) & 0.04 (.03--.04) \\
nearest foliage & 64 & 0.18 (.13--.22) & 0.14 (.11--.17) & 0.12 (.08--.18) & 0.08 (.04--.11) & 0.04 (.02--.05) & 0.03 (.02--.05) & $<$100 \\
nearest foliage & 128 & 0.17 (.12--.22) & -- & -- & -- & 0.03 (.00--.05) & -- & -- \\
nearest foliage & 256 & 0.17 (.14--.22) & -- & -- & -- & 0.02 (.00--.03) & -- & -- \\
main water & 16 & 0.23 (.21--.25) & -- & -- & -- & 0.08 (.06--.12) & -- & -- \\
main water & 32 & 0.14 (.11--.18) & -- & -- & -- & 0.04 (.02--.05) & -- & -- \\
main water & 64 & 0.17 (.11--.23) & -- & -- & -- & 0.02 (.02--.03) & -- & -- \\
main water & 128 & 0.24 (.11--.39) & -- & -- & -- & 0.01 (.01--.02) & -- & -- \\
main water & 256 & 0.26 (.10--.46) & -- & -- & -- & 0.01 (.00--.02) & -- & -- \\
\end{longtable}
}

{\scriptsize\setlength{\tabcolsep}{3pt}
\begin{longtable}{llccccc}
\caption{\textbf{Probe gains beyond the last 16 views, update 2{,}000.} The share of the error of the probe on the last 16 views with a shuffled state that the state removes, mean (min--max) over seeds; columns are maps (number of seeds). The gains are not matched for trip length, which differs between maps: they show what the state holds on each map, while the map types are compared at equal true distance (Fig.~\mainFigActOne{}e). --: not probed at this age.}\label{tab:supp_probe_gain_buffer16}\\
\toprule
Target & Age & s64 (5) & s45 (5) & u64 (5) & u45 (5) & memoryless (5) \\
\midrule
\endfirsthead
\toprule
Target & Age & s64 (5) & s45 (5) & u64 (5) & u45 (5) & memoryless (5) \\
\midrule
\endhead
\bottomrule
\endlastfoot
8 steps back & 16 & 0.35 (.33--.37) & 0.41 (.38--.44) & 0.33 (.28--.38) & 0.37 (.32--.46) & 0.06 (.04--.08) \\
8 steps back & 32 & 0.23 (.21--.25) & 0.23 (.21--.25) & 0.16 (.13--.20) & 0.17 (.12--.24) & 0.08 (.07--.10) \\
8 steps back & 64 & 0.19 (.16--.21) & 0.15 (.12--.18) & 0.04 (.03--.08) & 0.05 (.03--.07) & 0.06 (.05--.08) \\
8 steps back & 128 & 0.16 (.14--.18) & -- & -- & -- & 0.05 (.03--.07) \\
8 steps back & 256 & 0.17 (.13--.20) & -- & -- & -- & 0.06 (.04--.07) \\
16 steps back & 16 & 0.36 (.31--.39) & 0.42 (.36--.45) & 0.33 (.23--.37) & 0.40 (.35--.50) & 0.04 (.02--.05) \\
16 steps back & 32 & 0.20 (.18--.23) & 0.20 (.19--.23) & 0.14 (.11--.20) & 0.18 (.15--.25) & 0.05 (.03--.06) \\
16 steps back & 64 & 0.10 (.09--.13) & 0.08 (.06--.10) & 0.04 (.03--.07) & 0.05 (.04--.06) & 0.03 (.03--.03) \\
16 steps back & 128 & 0.08 (.07--.10) & -- & -- & -- & 0.02 (.01--.03) \\
16 steps back & 256 & 0.08 (.06--.10) & -- & -- & -- & 0.03 (.02--.04) \\
32 steps back & 32 & 0.22 (.15--.28) & 0.18 (.15--.22) & 0.14 (.10--.20) & 0.20 (.16--.24) & 0.02 (.01--.02) \\
32 steps back & 64 & 0.04 (.03--.06) & 0.04 (.03--.05) & 0.03 (.03--.04) & 0.03 (.02--.04) & 0.01 (.00--.01) \\
32 steps back & 128 & 0.03 (.03--.04) & -- & -- & -- & 0.01 (.01--.02) \\
32 steps back & 256 & 0.04 (.03--.05) & -- & -- & -- & 0.01 (.00--.03) \\
nearest water & 16 & 0.21 (.20--.22) & 0.23 (.21--.28) & 0.24 (.21--.28) & 0.28 (.20--.34) & 0.06 (.05--.07) \\
nearest water & 32 & 0.09 (.06--.12) & 0.08 (.08--.09) & 0.08 (.06--.12) & 0.10 (.08--.13) & 0.04 (.02--.05) \\
nearest water & 64 & 0.05 (.03--.09) & 0.06 (.03--.13) & 0.05 (.03--.08) & 0.06 (.04--.08) & 0.02 (.01--.03) \\
nearest water & 128 & 0.07 (.03--.13) & -- & -- & -- & 0.01 (.00--.02) \\
nearest water & 256 & 0.08 (.03--.15) & -- & -- & -- & 0.01 (.00--.01) \\
nearest foliage & 16 & 0.27 (.24--.30) & 0.35 (.32--.38) & 0.33 (.29--.36) & 0.31 (.27--.38) & 0.09 (.08--.09) \\
nearest foliage & 32 & 0.18 (.16--.21) & 0.19 (.18--.20) & 0.22 (.15--.26) & 0.22 (.19--.25) & 0.05 (.03--.07) \\
nearest foliage & 64 & 0.17 (.12--.21) & 0.12 (.09--.14) & 0.09 (.02--.16) & 0.06 (.01--.10) & 0.03 (.01--.04) \\
nearest foliage & 128 & 0.16 (.12--.21) & -- & -- & -- & 0.02 ($-$.01--.04) \\
nearest foliage & 256 & 0.14 (.13--.15) & -- & -- & -- & 0.02 (.00--.04) \\
main water & 16 & 0.22 (.21--.23) & -- & -- & -- & 0.07 (.06--.10) \\
main water & 32 & 0.10 (.08--.12) & -- & -- & -- & 0.04 (.02--.05) \\
main water & 64 & 0.08 (.06--.10) & -- & -- & -- & 0.02 (.01--.03) \\
main water & 128 & 0.13 (.05--.23) & -- & -- & -- & 0.01 (.01--.02) \\
main water & 256 & 0.17 (.06--.28) & -- & -- & -- & 0.01 (.00--.01) \\
\end{longtable}
}

{\scriptsize\setlength{\tabcolsep}{3pt}
\begin{longtable}{llccccc}
\caption{\textbf{Probe gains beyond the last 32 views, update 2{,}000.} The share of the error of the probe on the last 32 views with a shuffled state that the state removes, mean (min--max) over seeds; columns are maps (number of seeds). The gains are not matched for trip length, which differs between maps: they show what the state holds on each map, while the map types are compared at equal true distance (Fig.~\mainFigActOne{}e). The 32 steps back rows of s64 and the memoryless control are Fig.~\mainFigActOne{}c. --: not probed at this age.}\label{tab:supp_probe_gain_buffer32}\\
\toprule
Target & Age & s64 (5) & s45 (5) & u64 (5) & u45 (5) & memoryless (5) \\
\midrule
\endfirsthead
\toprule
Target & Age & s64 (5) & s45 (5) & u64 (5) & u45 (5) & memoryless (5) \\
\midrule
\endhead
\bottomrule
\endlastfoot
8 steps back & 16 & 0.26 (.22--.29) & 0.28 (.27--.31) & 0.23 (.22--.27) & 0.20 (.16--.25) & 0.06 (.04--.08) \\
8 steps back & 32 & 0.22 (.20--.24) & 0.23 (.21--.24) & 0.15 (.13--.20) & 0.16 (.11--.22) & 0.08 (.07--.10) \\
8 steps back & 64 & 0.18 (.16--.20) & 0.15 (.12--.18) & 0.04 (.03--.08) & 0.05 (.03--.07) & 0.06 (.04--.08) \\
8 steps back & 128 & 0.16 (.14--.19) & -- & -- & -- & 0.04 (.00--.08) \\
8 steps back & 256 & 0.16 (.12--.20) & -- & -- & -- & 0.05 (.04--.07) \\
16 steps back & 16 & 0.20 (.17--.22) & 0.23 (.22--.25) & 0.19 (.17--.22) & 0.17 (.14--.21) & 0.04 (.03--.06) \\
16 steps back & 32 & 0.20 (.20--.23) & 0.20 (.18--.21) & 0.14 (.10--.19) & 0.16 (.11--.23) & 0.05 (.03--.06) \\
16 steps back & 64 & 0.12 (.11--.13) & 0.09 (.07--.11) & 0.05 (.04--.07) & 0.05 (.03--.06) & 0.02 (.01--.03) \\
16 steps back & 128 & 0.10 (.06--.11) & -- & -- & -- & 0.01 (.00--.03) \\
16 steps back & 256 & 0.08 (.07--.10) & -- & -- & -- & 0.03 (.03--.03) \\
32 steps back & 32 & 0.17 (.12--.22) & 0.14 (.12--.16) & 0.12 (.08--.18) & 0.14 (.12--.20) & 0.03 (.02--.04) \\
32 steps back & 64 & 0.05 (.04--.06) & 0.04 (.04--.06) & 0.04 (.03--.04) & 0.03 (.01--.04) & 0.01 (.00--.02) \\
32 steps back & 128 & 0.05 (.03--.06) & -- & -- & -- & 0.01 (.01--.02) \\
32 steps back & 256 & 0.05 (.04--.06) & -- & -- & -- & 0.02 (.00--.03) \\
nearest water & 16 & 0.15 (.13--.15) & 0.14 (.12--.17) & 0.12 (.09--.14) & 0.10 (.07--.13) & 0.06 (.05--.07) \\
nearest water & 32 & 0.09 (.06--.12) & 0.08 (.07--.09) & 0.08 (.07--.12) & 0.08 (.05--.12) & 0.04 (.02--.05) \\
nearest water & 64 & 0.02 (.02--.03) & 0.02 ($-$.01--.04) & 0.04 (.03--.07) & 0.04 (.03--.06) & 0.02 (.01--.03) \\
nearest water & 128 & 0.03 (.02--.04) & -- & -- & -- & 0.01 (.00--.02) \\
nearest water & 256 & 0.03 (.02--.04) & -- & -- & -- & 0.01 (.00--.01) \\
nearest foliage & 16 & 0.23 (.20--.26) & 0.30 (.28--.32) & 0.21 (.19--.23) & 0.19 (.12--.25) & 0.09 (.08--.09) \\
nearest foliage & 32 & 0.15 (.12--.18) & 0.15 (.14--.16) & 0.17 (.11--.21) & 0.16 (.14--.21) & 0.04 (.02--.07) \\
nearest foliage & 64 & 0.15 (.13--.18) & 0.10 (.08--.12) & 0.05 (.01--.14) & 0.02 ($-$.05--.07) & 0.03 (.01--.04) \\
nearest foliage & 128 & 0.15 (.10--.19) & -- & -- & -- & 0.03 (.00--.04) \\
nearest foliage & 256 & 0.13 (.10--.21) & -- & -- & -- & 0.03 (.02--.03) \\
main water & 16 & 0.16 (.14--.17) & -- & -- & -- & 0.07 (.06--.10) \\
main water & 32 & 0.11 (.08--.14) & -- & -- & -- & 0.04 (.02--.05) \\
main water & 64 & 0.04 (.02--.06) & -- & -- & -- & 0.02 (.01--.02) \\
main water & 128 & 0.07 (.04--.10) & -- & -- & -- & 0.00 ($-$.06--.03) \\
main water & 256 & 0.07 (.04--.12) & -- & -- & -- & 0.01 (.00--.02) \\
\end{longtable}
}

{\scriptsize\setlength{\tabcolsep}{3pt}
\begin{longtable}{llcccccccc}
\caption{\textbf{Longer training: probe gains beyond the last 32 views, seed 1 at updates 2{,}000 and 5{,}000.} The share of the error of the probe on the last 32 views with a shuffled state that the state removes, on the maps probed at both updates. Not matched for trip length, which changes with training: each column shows what the state holds at its update.}\label{tab:supp_probe_longer}\\
\toprule
Target & Age & \multicolumn{2}{c}{s64} & \multicolumn{2}{c}{s45} & \multicolumn{2}{c}{u64} & \multicolumn{2}{c}{u45} \\
 & & 2{,}000 & 5{,}000 & 2{,}000 & 5{,}000 & 2{,}000 & 5{,}000 & 2{,}000 & 5{,}000 \\
\midrule
\endfirsthead
\toprule
Target & Age & \multicolumn{2}{c}{s64} & \multicolumn{2}{c}{s45} & \multicolumn{2}{c}{u64} & \multicolumn{2}{c}{u45} \\
 & & 2{,}000 & 5{,}000 & 2{,}000 & 5{,}000 & 2{,}000 & 5{,}000 & 2{,}000 & 5{,}000 \\
\midrule
\endhead
\bottomrule
\endlastfoot
8 steps back & 16 & 0.22 & 0.24 & 0.27 & 0.31 & 0.22 & 0.23 & 0.23 & 0.21 \\
8 steps back & 32 & 0.21 & 0.21 & 0.21 & 0.28 & 0.13 & 0.11 & 0.16 & 0.13 \\
8 steps back & 64 & 0.20 & 0.18 & 0.15 & 0.18 & 0.03 & 0.04 & 0.07 & 0.06 \\
16 steps back & 16 & 0.17 & 0.17 & 0.22 & 0.25 & 0.17 & 0.19 & 0.19 & 0.18 \\
16 steps back & 32 & 0.20 & 0.20 & 0.20 & 0.26 & 0.11 & 0.10 & 0.16 & 0.11 \\
16 steps back & 64 & 0.12 & 0.14 & 0.07 & 0.12 & 0.04 & 0.04 & 0.05 & 0.05 \\
32 steps back & 32 & 0.17 & 0.16 & 0.15 & 0.17 & 0.08 & 0.11 & 0.13 & 0.09 \\
32 steps back & 64 & 0.05 & 0.06 & 0.04 & 0.06 & 0.03 & 0.02 & 0.03 & 0.04 \\
nearest water & 16 & 0.14 & 0.12 & 0.14 & 0.16 & 0.12 & 0.13 & 0.11 & 0.16 \\
nearest water & 32 & 0.12 & 0.14 & 0.09 & 0.16 & 0.07 & 0.07 & 0.08 & 0.09 \\
nearest water & 64 & 0.03 & 0.03 & 0.02 & 0.04 & 0.04 & 0.05 & 0.06 & 0.07 \\
nearest foliage & 16 & 0.20 & 0.22 & 0.28 & 0.26 & 0.23 & 0.19 & 0.25 & 0.23 \\
nearest foliage & 32 & 0.13 & 0.14 & 0.14 & 0.15 & 0.11 & 0.14 & 0.15 & 0.17 \\
nearest foliage & 64 & 0.13 & 0.16 & 0.09 & 0.11 & 0.02 & 0.03 & 0.02 & 0.04 \\
\end{longtable}
}

\subsection{The bound and remembered resources}
\label{supp:bound}

\begin{figure}[tbp]
    \centering
    \includegraphics[width=\linewidth]{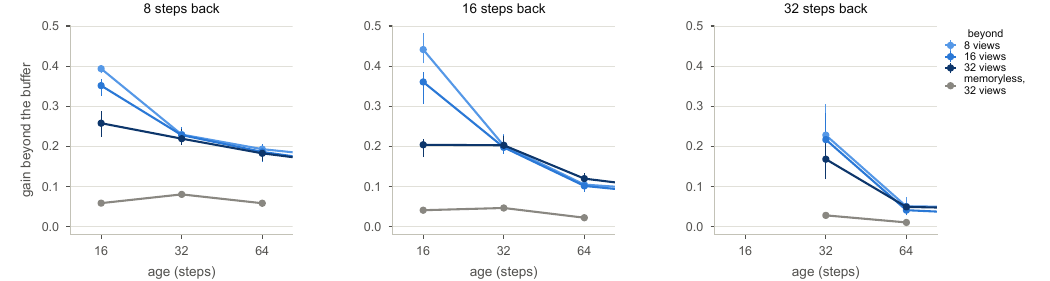}
    \caption{\textbf{The bound on memory.} The gain beyond buffers of the last 8, 16 and 32 views by age, for the offsets 8, 16 and 32 steps back, structured 64 at update 2{,}000, five seeds (lines: means; bars: seed range); grey, the memoryless control beyond the last 32 views.}
    \label{fig:supp_bound}
\end{figure}

\paragraph{Beyond the recent views.} Against the last 8, 16 and 32 views (Fig.~\ref{fig:supp_bound}), the state keeps the recent path: the 8-step offset beyond the last 32 views falls only from 0.26 to 0.18 between ages 16 and 64. What lies further back fades: the 32-step offset, the nearest water and the main water fall to 0.07 or less from age 64 on, the main water close to the memoryless control. The nearest foliage stays at 0.13--0.23 (seed means; seed ranges in Table~\ref{tab:supp_probe_gain_buffer32}). With longer training (seed 1 at update 5{,}000; Table~\ref{tab:supp_probe_longer}) the far path is also faint by age 64 on all four map types (32-step offset: 0.02--0.06). These gains are not matched for trip length, which changes with training, so they describe the state at 5{,}000 but do not measure the change since 2{,}000 precisely.

\subsection{Returns}
\label{supp:returns}

\begin{figure}[tbp]
    \centering
    \includegraphics[width=\linewidth]{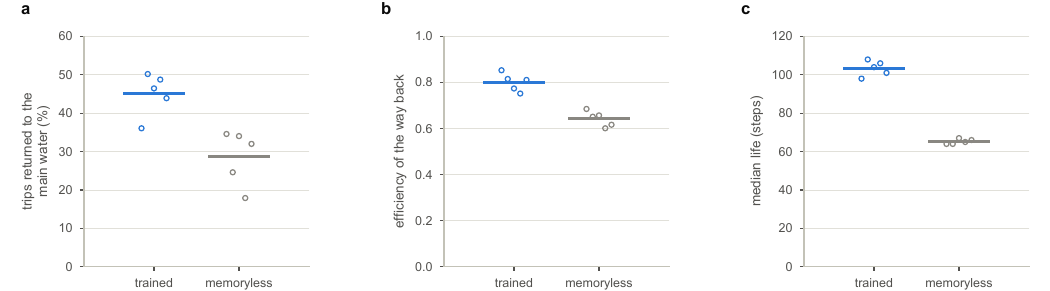}
    \caption{\textbf{Trained agents against the memoryless control.} \textbf{a},~The share of trips that return to the main water, \textbf{b},~the efficiency of the way back (Section~\ref{supp:analysis_methods}) and \textbf{c},~the median life. Structured 64 at update 2{,}000, five seeds each; seeds as open dots, means as bars.}
    \label{fig:supp_returns}
\end{figure}

Trained agents return to their main water on 36--50\,\% of trips, against 18--35\,\% for the memoryless control, find the way back more directly (efficiency 0.75--0.85 against 0.60--0.69) and live longer (median 98--108 steps against 64--67; Fig.~\ref{fig:supp_returns}).

\subsection{Training length}
\label{supp:training}

\begin{figure}[tbp]
    \centering
    \includegraphics[width=\linewidth]{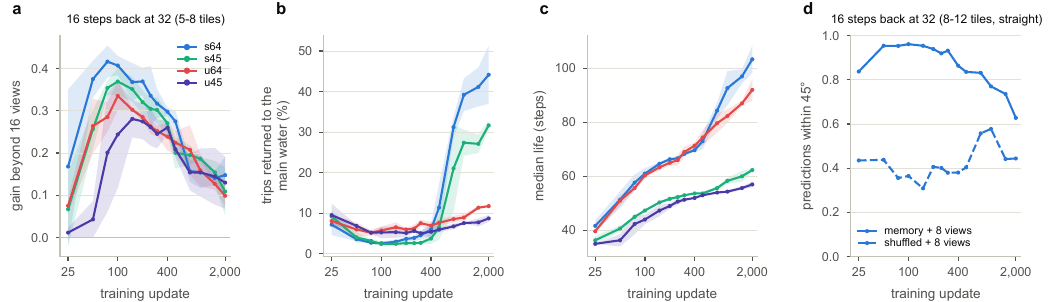}
    \caption{\textbf{Memory and behaviour over training.} \textbf{a},~16 steps back at age 32 beyond 16 views, at equal true distance, on the four maps (s64, s45, u64, u45). \textbf{b},~The share of trips that return to the main water and \textbf{c},~the median life, maps coloured as in \textbf{a}; seeds 1--3, mean $\pm$ s.d.\ (bands). \textbf{d},~The share of predictions within $45^\circ$ of the true direction, 16 steps back at age 32 on straight paths with an 8--12-tile true offset, the state with the last 8 views (solid) against its shuffled control (dashed); structured 64, seed 1.}
    \label{fig:supp_training}
\end{figure}

\paragraph{Rise and fall at equal distance.} Fig.~\mainFigActOne{}d shows the path code rising, peaking and falling for 8 steps back at age 16, read in the 2--5-tile bin (Methods). Two further results show this holds beyond that reading. First, 16 steps back at age 32 rises and falls in the same way, read in the 5--8-tile bin, the one with at least 100 test records at every checkpoint of every network (Fig.~\ref{fig:supp_training}a). Second, the fall from the peak shows in a measure that shrinkage toward shorter offsets cannot produce: on straight 16-step offsets 8--12 tiles long, the share of predictions within $45^\circ$ of the true direction falls from 0.96 at its peak (update 100) to 0.63 at 2{,}000, while its shuffled control's rises from 0.36 to 0.44 (structured 64, seed 1; Fig.~\ref{fig:supp_training}d).

\paragraph{Behaviour along training.} Trips ending in death fall from 56\,\% to 17\,\% by update 150. From update 150 to 400 agents return to one water on 2--7\,\% of trips; by 750--1{,}000 they return on 30--44\,\% (Fig.~\ref{fig:supp_training}b) and make about twice as many trips per life (Table~\ref{tab:supp_behaviour_training}). Lives lengthen throughout (Fig.~\ref{fig:supp_training}c): the median life on structured 64 reaches 70 steps at update 400 and 93 at 1{,}000 (seeds 1--3).

{\scriptsize\setlength{\tabcolsep}{3pt}
\begin{longtable}{rcccccc}
\caption{\textbf{Behaviour along training.} Trips from the main water at each checkpoint: the share that return to it, that end at another water, that end in death, the efficiency of the way back and the share of return steps onto tiles of the way out (Section~\ref{supp:analysis_methods}), and trips per life; mean over seeds (min--max), structured 64, seeds 1, 2, 3; $^\ast$: not every seed has this checkpoint.}\label{tab:supp_behaviour_training}\\
\toprule
Update & returned & drank elsewhere & ended in death & efficiency & retraced & trips per life \\
\midrule
\endfirsthead
\toprule
Update & returned & drank elsewhere & ended in death & efficiency & retraced & trips per life \\
\midrule
\endhead
\bottomrule
\endlastfoot
0 & 0.07 (0.07--0.08) & 0.36 (0.35--0.38) & 0.56 (0.55--0.58) & 0.55 (0.53--0.58) & 0.51 (0.50--0.52) & 1.1 (1.1--1.1) \\
25 & 0.07 (0.04--0.09) & 0.47 (0.41--0.55) & 0.46 (0.40--0.50) & 0.56 (0.55--0.57) & 0.45 (0.42--0.48) & 1.2 (1.1--1.2) \\
50 & 0.04 (0.03--0.04) & 0.68 (0.64--0.72) & 0.29 (0.25--0.32) & 0.57 (0.55--0.60) & 0.46 (0.44--0.47) & 1.6 (1.4--1.7) \\
75 & 0.03 (0.03--0.03) & 0.75 (0.72--0.77) & 0.22 (0.20--0.24) & 0.62 (0.61--0.63) & 0.46 (0.43--0.49) & 1.9 (1.8--2.0) \\
100 & 0.03 (0.02--0.03) & 0.78 (0.76--0.80) & 0.20 (0.18--0.21) & 0.63 (0.62--0.65) & 0.45 (0.43--0.46) & 2.1 (2.0--2.1) \\
150 & 0.03 (0.02--0.03) & 0.80 (0.79--0.81) & 0.17 (0.17--0.18) & 0.68 (0.67--0.69) & 0.47 (0.45--0.49) & 2.3 (2.2--2.3) \\
200 & 0.04 (0.03--0.04) & 0.80 (0.79--0.81) & 0.16 (0.16--0.17) & 0.72 (0.70--0.76) & 0.50 (0.47--0.51) & 2.4 (2.3--2.5) \\
250 & 0.04 (0.03--0.05) & 0.79 (0.78--0.80) & 0.17 (0.17--0.17) & 0.74 (0.73--0.76) & 0.51 (0.48--0.56) & 2.4 (2.3--2.5) \\
300 & 0.05 (0.03--0.06) & 0.79 (0.78--0.81) & 0.16 (0.16--0.16) & 0.76 (0.74--0.77) & 0.53 (0.47--0.57) & 2.5 (2.4--2.6) \\
400 & 0.06 (0.04--0.07) & 0.78 (0.76--0.81) & 0.16 (0.15--0.17) & 0.75 (0.72--0.78) & 0.56 (0.54--0.59) & 2.6 (2.5--2.6) \\
500 & 0.11 (0.05--0.16) & 0.72 (0.67--0.79) & 0.17 (0.16--0.17) & 0.77 (0.76--0.79) & 0.61 (0.55--0.64) & 2.8 (2.7--3.1) \\
750 & 0.31 (0.30--0.34) & 0.51 (0.49--0.52) & 0.18 (0.17--0.19) & 0.80 (0.77--0.83) & 0.69 (0.68--0.72) & 4.4 (4.0--4.7) \\
1,000 & 0.39 (0.37--0.44) & 0.44 (0.41--0.46) & 0.17 (0.16--0.18) & 0.80 (0.79--0.80) & 0.73 (0.71--0.75) & 5.4 (5.2--5.6) \\
1,500 & 0.41 (0.36--0.45) & 0.43 (0.39--0.47) & 0.16 (0.15--0.17) & 0.79 (0.76--0.81) & 0.75 (0.75--0.75) & 6.0 (5.4--6.5) \\
2,000 & 0.44 (0.36--0.50) & 0.41 (0.36--0.49) & 0.15 (0.14--0.15) & 0.81 (0.78--0.85) & 0.74 (0.73--0.75) & 7.4 (6.9--8.2) \\
3,000$^\ast$ & 0.41 & 0.44 & 0.15 & 0.79 & 0.73 & 8.2 \\
5,000$^\ast$ & 0.44 & 0.40 & 0.16 & 0.75 & 0.70 & 7.7 \\
\end{longtable}
}

\subsection{Further factors}
\label{supp:width}

\paragraph{Width and training horizon.} The training horizon, the number of steps backpropagation through time spans (8 in every study run; Methods), hardly changes what a 64-unit network holds. Trained on the pilot map with horizons of 8 and 16 steps, the two networks' probe gains at update 2{,}700 differ by at most 0.06 on every code and age. Three sweep maps (structured 16 and 64, unstructured 256) were trained with 256 units next to their 64-unit runs, with equally many test records for both (one seed per pair, update 5{,}000). Read with the perceptron, so that a gap is not one of linear read-out, the wider networks hold more at age 32 on all three: the 32-step offset beyond the last 8 views at 0.36--0.49 against 0.12--0.30, and the spawn offset beyond the view at 0.41--0.52 against 0.19--0.37. The gap does not come from fitting more inputs. With the ridge read-out, a twin's shuffled state errs no less than a shuffled 64-dimensional PCA projection of it (within 0.01 tiles), so more inputs alone do not lower the error. Yet the full state beats its own projection (spawn offset at age 32: 0.23--0.41 against 0.11--0.32): what the wider networks hold extends beyond their 64 leading dimensions. A 512-unit pilot, whose training horizon of 32 steps also differs, still holds the spawn offset at age 64 (0.50, against 0.07 for the 64-unit pilot on the same map).

\paragraph{Original maps.} Memory also forms on the original \gls{nmmo} generator (Fig.~\ref{fig:supp_maps}): the 8-step offset beyond the last 8 views at age 32 reads 0.07 on Original Easy and 0.03 on Original Hard (raw gains, not matched for trip length; Table~\ref{tab:supp_probe_gain_buffer8}). The position edit, run on Original Hard, is the only intervention on the original generator (Section~\ref{supp:act2}).

\subsection{Use of the memory: details}
\label{supp:act2}

\begin{figure}[tbp]
    \centering
    \includegraphics[width=\linewidth]{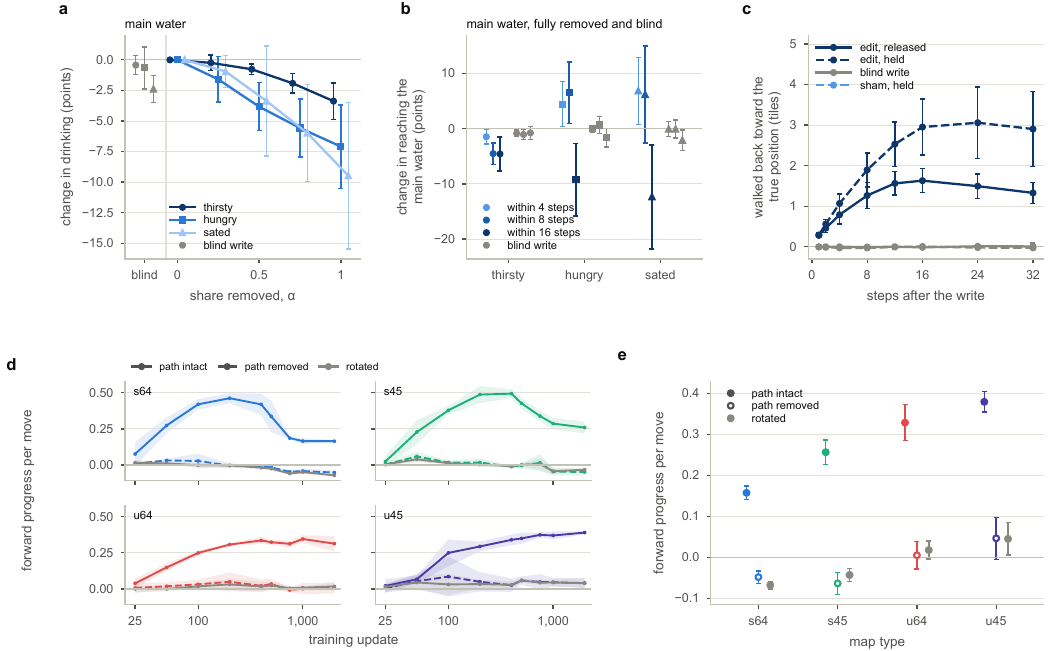}
    \caption{\textbf{Further outcomes of the memory edits.} \textbf{a},~The main-water fade of Fig.~\mainFigActTwo c, on the same events: change in how often agents drink from any water within 16 steps, relative to the unedited agent, against the share $\alpha$ of the remembered offset removed. Needs: thirsty (dark, circles), hungry (light, squares) and sated (lightest, triangles); grey: the blind write. \textbf{b},~The same events: change in how often agents reach the main water within 4, 8 and 16 steps (light to dark) with the offset fully removed, and with the blind write (grey), relative to the unedited agent, per need (markers as in \textbf{a}). \textbf{c},~The position edit: how far agents walk back toward their true position after the decoded position is set 12 cells away, once (released, solid) or at every step for 16 steps (held, dashed); grey: the blind write; light: the sham, which holds the agent's true position. \textbf{d},~The path fade over training on the four map types (s: structured, u: unstructured; 64 or 45 resource tiles): forward progress per move with the path intact (solid), removed ($\alpha = 1$, dashed) and rotated (grey), thirsty and hungry agents averaged per seed; Fig.~\mainFigActTwo d shows intact minus removed. \textbf{e},~The same at update 2{,}000: intact (filled), removed (open) and rotated (grey). Mean $\pm$ s.d.\ over seeds: five seeds of structured 64 at update 2{,}000 (\textbf{a}--\textbf{c}), seeds 1--3 per map type and checkpoint (\textbf{d}, as bands), five seeds per map type (\textbf{e}).}
    \label{fig:supp_act2}
\end{figure}

\paragraph{Main-water fade, further outcomes.} On the events of Fig.~\mainFigActTwo{}c, removing the remembered offset also makes agents of every need drink from any water less often within 16 steps, on every seed (by 1.6--15.7 points; Fig.~\ref{fig:supp_act2}a). Thirsty agents reach the main water less often within 8 and 16 steps, on every seed. Hungry and sated agents reach it sooner, more often within 4 and 8 steps on average, but less often within 16 steps, on every seed (Fig.~\ref{fig:supp_act2}b).

\paragraph{Position edit.} Writing a false position 12 cells away makes agents walk back against it: at update 2{,}000 by 1.4--2.1 tiles over 16 steps after a single write and by 2.2--3.9 when it is held, while the sham and the blind write stay at zero (Fig.~\ref{fig:supp_act2}c). The walk-back holds with longer training, on seed 1 at update 5{,}000 (1.5 tiles after a single write, 1.9 held, sham and blind write again at zero), and on Original Hard, where a single write gives 1.3 [0.7, 1.9] tiles (95\,\% interval in brackets; 100 events).

\paragraph{Path fade, arm by arm.} Fig.~\mainFigActTwo{}d shows the forward progress lost when the path is removed; Fig.~\ref{fig:supp_act2}d,~e show the arms behind it. With the path removed or rotated, agents make almost no forward progress on any map type (at update 2{,}000, $-$0.09 to 0.12 per move, seed by seed), so the loss follows the forward progress with the path intact: at update 2{,}000, 0.13--0.17 per move on structured 64 and 0.27--0.40 on the unstructured types.

\paragraph{Edit cross-talk.} An edit moves $c$ the way states vary, so it moves read-outs of correlated contents along with it (Table~\ref{tab:supp_crosstalk}). A one-tile edit of the main-water offset moves the decoded path by 0.62--1.03 tiles on $x$ and 0.43--0.85 on $y$; a one-tile edit of the path moves the decoded main water by 0.81--0.96 and 0.75--0.90. Both edits also move the decoded spawn offset, the path edit by more than a tile (1.29--2.49). All offset read-outs share one direction largely (largest principal cosine 0.74--0.96 for every pair), the main water and the path 0.88--0.94; position shares less (0.43--0.87).

\begin{table}[htbp]
\centering
\footnotesize
\caption{\textbf{Edit cross-talk.} \textbf{a},~How far the decoded offsets of the path, the main water, the nearest foliage and the spawn move, in tiles, when the main-water or path offset is edited by one tile along its read-out (the edit of the Methods, State Edits): on the same axis ($x\to x$, $y\to y$) and across axes ($x\to y$: an edit of the $x$ offset moves the read-out's $y$). 0: the read-out does not move; 1: it moves tile for tile with the edit. \textbf{b},~Cosines of the principal angles between the edit directions of two read-outs, in the state's own metric (1: the same direction; 0: independent). The position is in cells and appears in \textbf{b} only. Read-outs on $c$ of the five seeds at update 2{,}000 behind Fig.~\mainFigActTwo{}, structured 64; range over seeds.}
\label{tab:supp_crosstalk}
\begin{tabular}{@{}lllll@{}}
\toprule
\multicolumn{5}{@{}l}{\textbf{a}\enspace Read-out moved per one-tile edit} \\
Edited $\to$ read & $x\to x$ & $y\to y$ & $x\to y$ & $y\to x$ \\
\midrule
main water $\to$ path & 0.62--1.03 & 0.43--0.85 & $-$0.38 to 0.26 & $-$0.33 to 0.04 \\
main water $\to$ nearest foliage & 0.33--0.93 & 0.23--0.78 & $-$0.33 to 0.23 & $-$0.25 to 0.02 \\
main water $\to$ spawn & 0.55--2.12 & $-$0.08 to 2.42 & $-$0.82 to 0.48 & $-$0.91 to 0.09 \\
path $\to$ main water & 0.81--0.96 & 0.75--0.90 & $-$0.21 to 0.27 & $-$0.01 to 0.28 \\
path $\to$ nearest foliage & 0.62--0.91 & 0.65--1.02 & $-$0.06 to 0.10 & $-$0.03 to 0.14 \\
path $\to$ spawn & 1.36--2.18 & 1.29--2.49 & $-$0.34 to $-$0.12 & $-$0.34 to 0.06 \\
\midrule
\multicolumn{5}{@{}l}{\textbf{b}\enspace Principal cosines between edit directions} \\
Read-outs & first & second & & \\
\midrule
main water, path & 0.88--0.94 & 0.55--0.73 & & \\
main water, position & 0.61--0.78 & 0.41--0.57 & & \\
main water, nearest foliage & 0.74--0.86 & 0.32--0.48 & & \\
main water, spawn & 0.82--0.94 & 0.01--0.36 & & \\
path, position & 0.66--0.87 & 0.02--0.10 & & \\
path, nearest foliage & 0.84--0.93 & 0.80--0.87 & & \\
path, spawn & 0.87--0.96 & 0.56--0.87 & & \\
position, nearest foliage & 0.43--0.77 & 0.01--0.12 & & \\
position, spawn & 0.74--0.83 & 0.19--0.40 & & \\
nearest foliage, spawn & 0.80--0.90 & 0.72--0.84 & & \\
\bottomrule
\end{tabular}
\end{table}

\subsection{The body: details}
\label{supp:act3}

\begin{figure}[tbp]
    \centering
    \includegraphics[width=\linewidth]{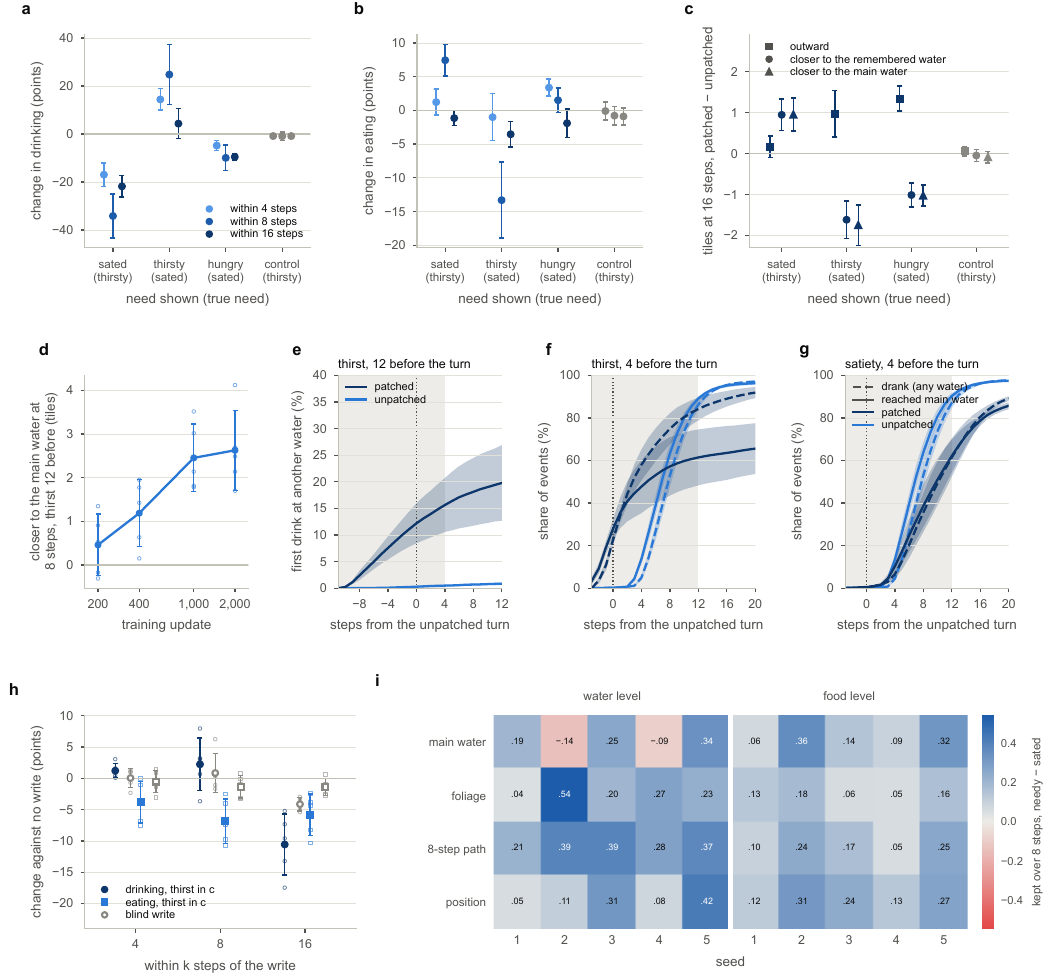}
    \caption{\textbf{Further patches and the stored body.} \textbf{a},~\textbf{b},~The observation patch of Fig.~\mainFigActThree a: change in drinking (\textbf{a}) and eating (\textbf{b}) within 4, 8 and 16 steps of the patch start, relative to the unpatched run, per arm, labelled by the need shown and, in brackets, the true need; grey: the control, thirsty agents shown a food value of 95. \textbf{c},~Where the same patches send the agent 16 steps after they start (8 after release): outward, closer to the remembered water out of view that made the event eligible, and closer to the main water. \textbf{d},~Thirst patched 12 steps before the turn back toward the main water, over training: how much closer to the main water the agent is than in its unpatched run, 8 steps after the patch starts; small symbols: seeds. \textbf{e},~The events of Fig.~\mainFigActThree b: the share whose first drink was taken at another water than the main water of the trip, patched (dark) and unpatched (light), the 16 patched steps shaded. \textbf{f},~\textbf{g},~As Fig.~\mainFigActThree b with thirst (\textbf{f}) and satiety (\textbf{g}) patched 4 steps before the turn: the share of events that have reached the main water (solid) or drunk from any water (dashed), patched (dark) and unpatched (light), the 16 patched steps shaded. \textbf{h},~Thirst written into the cell state $c$ of sated agents (the largest step of the held ladder, filled) and a write of the same size that the read-out cannot see (blind, grey, open): change in drinking (circles) and eating (squares) within 4, 8 and 16 steps, against no write; small symbols: seeds. \textbf{i},~Retention per seed: the share of a perturbation kept over 8 steps with the body level set low minus set high, for each memory of Fig.~\mainFigActThree d and both body variables (blue: the needy body keeps more; Fig.~\mainFigActThree d shows the mean over seeds). All changes are patched minus unpatched replays of the same events. Structured 64, five seeds at update 2{,}000 and, in \textbf{d}, per checkpoint; mean $\pm$ s.d.\ over seeds (bands in \textbf{e}--\textbf{g}).}
    \label{fig:supp_act3}
\end{figure}

\begin{figure}[tbp]
    \centering
    \includegraphics[width=\linewidth]{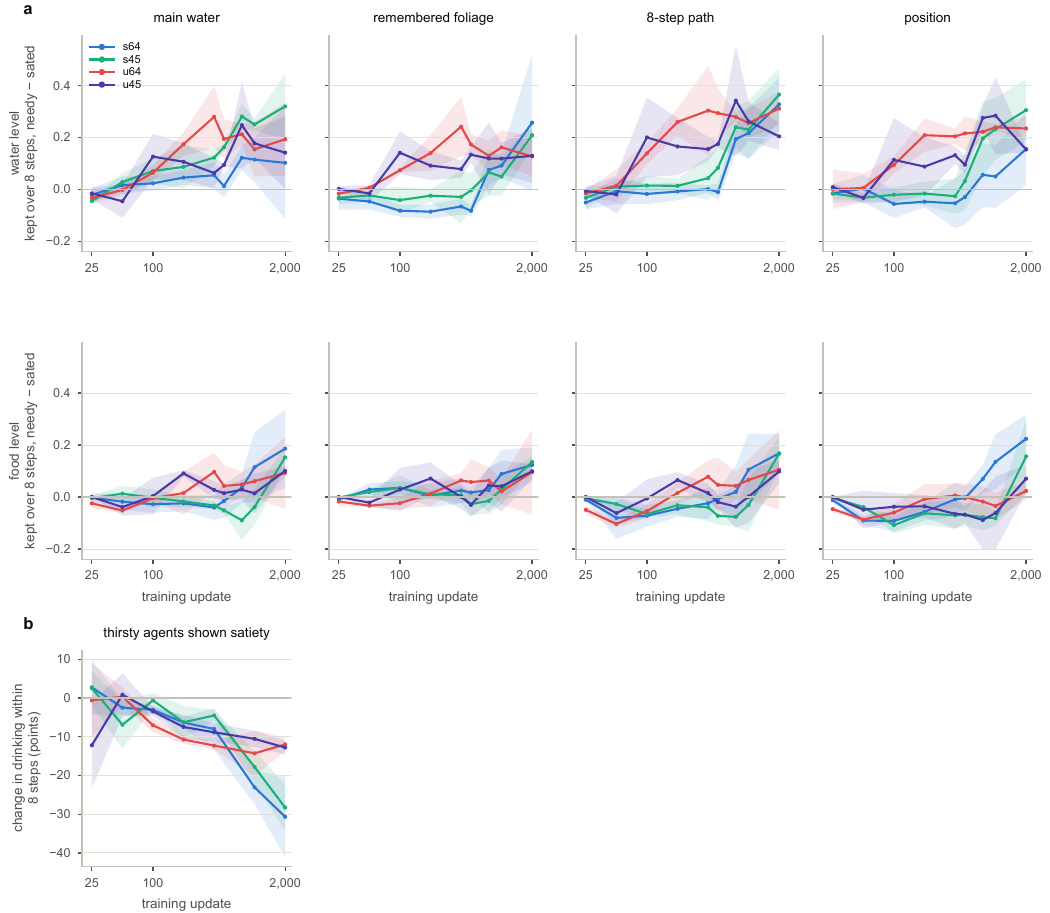}
    \caption{\textbf{Retention and the observation patch over training.} \textbf{a},~The share of a perturbation kept over 8 steps with the water (top) or the food level (bottom) set low minus set high, for each memory; Fig.~\mainFigActThree e shows the 8-step path for the water level. \textbf{b},~The observation patch of Fig.~\mainFigActThree a, thirsty agents shown satiety: change in drinking within the 8 patched steps, against the unpatched run. The four maps from update 25 to 2{,}000; lines: mean over seeds 1--3; bands: s.d.}
    \label{fig:supp_act3_training}
\end{figure}

\paragraph{Observation patch.} Fig.~\ref{fig:supp_act3}a, b give the change in drinking and eating at 4, 8 and 16 steps after the patch starts. Sated agents shown hunger move outward, by +0.9 to +1.6 tiles at 16 steps on all five seeds (Fig.~\ref{fig:supp_act3}c). With longer training the patches act as at update 2{,}000: on seed 1 at 5{,}000, sated agents shown thirst drink within 16 steps in 67 to 84\,\% of events, unpatched to patched, and thirsty agents shown satiety in 88 to 66\,\%. Over training (Supplementary Fig.~\ref{fig:supp_act3_training}b), the drop in drinking of thirsty agents shown satiety grows, relative to their unpatched drinking, from 16--20\,\% at update 200 to 50--62\,\% at 2{,}000 on the structured maps and stays at 27--35\,\% on the unstructured ones; the control changes drinking by at most 2.5 points from update 100.

\paragraph{Pre-return patch.} By 12 steps after the turn, 10--28\,\% of patched agents have taken their first drink at another water, against at most 1.1\,\% unpatched (Fig.~\ref{fig:supp_act3}e). Thirst patched 4 steps before the turn gives the same picture (Fig.~\ref{fig:supp_act3}f), and satiety patched 4 steps before it delays the return (Fig.~\ref{fig:supp_act3}g).

\paragraph{Pre-return over training.} Thirst patched 12 steps before the turn brings agents closer to the main water 8 steps after the patch starts on every seed from update 400 on, by +0.15 to +1.95 tiles at 400 and +1.70 to +4.12 from 1{,}000 on. At update 200, two of five seeds are not closer ($-$0.31 to +1.35 tiles; Fig.~\ref{fig:supp_act3}d).

\paragraph{Body read-outs.} A linear read-out recovers the agent's health, food and water from $c$ and $h$ only in part, although every observation carries them (Table~\ref{tab:supp_body_readouts}); the body ladders below write along these read-outs.

{\footnotesize\setlength{\tabcolsep}{4pt}
\begin{longtable}{llccccc}
\caption{\textbf{Body read-outs} (update 2{,}000, five seeds per map). A ridge read-out of the stored state $c$ and of the output $h$ for the agent's health, food and water (levels 0--100), scored on the held-out test maps: $R^2$, the mean absolute error and, for comparison, the error of predicting the training mean (no state); the fewest and most over the five seeds. The body levels are part of every observation, so the table shows how well each level can be decoded from the state, not whether the state keeps it beyond what the agent sees. The water read-out of $c$ is the direction the body ladders write along (Section~\ref{supp:analysis_methods}).}\label{tab:supp_body_readouts}\\
\toprule
 & & \multicolumn{2}{c}{stored state $c$} & \multicolumn{2}{c}{output $h$} & no state \\
\cmidrule(lr){3-4}\cmidrule(lr){5-6}
Body & Map & $R^2$ & error & $R^2$ & error & error \\
\midrule
\endfirsthead
\toprule
Body & Map & $R^2$ & error & $R^2$ & error & error \\
\midrule
\endhead
\bottomrule
\endlastfoot
health & structured 64 & 0.60--0.71 & 11.1--13.5 & 0.56--0.89 & 7.2--14.4 & 23.6--24.0 \\
 & structured 45 & 0.55--0.77 & 10.7--15.4 & 0.70--0.74 & 11.3--12.3 & 24.2--24.8 \\
 & unstructured 64 & 0.61--0.72 & 9.9--11.7 & 0.55--0.75 & 10.1--13.9 & 21.8--22.2 \\
 & unstructured 45 & 0.64--0.74 & 10.3--12.2 & 0.75--0.82 & 8.8--10.9 & 23.2--23.6 \\
\addlinespace
food & structured 64 & 0.71--0.82 & 10.3--13.5 & 0.72--0.84 & 10.0--12.8 & 27.3--27.8 \\
 & structured 45 & 0.68--0.81 & 10.6--14.2 & 0.72--0.80 & 11.1--13.2 & 27.7--27.9 \\
 & unstructured 64 & 0.62--0.74 & 13.1--16.2 & 0.76--0.82 & 10.7--12.2 & 28.0--28.4 \\
 & unstructured 45 & 0.62--0.72 & 13.1--15.5 & 0.71--0.80 & 10.6--13.7 & 28.1--28.5 \\
\addlinespace
water & structured 64 & 0.62--0.77 & 10.3--13.4 & 0.73--0.81 & 9.4--11.1 & 22.7--23.2 \\
 & structured 45 & 0.70--0.81 & 10.5--13.0 & 0.73--0.82 & 10.3--12.4 & 26.0--27.1 \\
 & unstructured 64 & 0.76--0.82 & 9.6--10.9 & 0.72--0.81 & 10.1--12.3 & 23.8--25.2 \\
 & unstructured 45 & 0.75--0.85 & 9.5--12.7 & 0.82--0.86 & 9.2--10.7 & 27.5--28.7 \\
\end{longtable}
}

\paragraph{Gate attribution.} Each of the four \gls{lstm} gates (input, forget, candidate and output) first forms a weighted sum of the encoded observation and the previous $h$, its pre-activation, which the gate then squashes. On 3{,}000 states recorded from each seed's episodes, raising one body value in the agent's own observation from its 10th to its 90th percentile (water 20--23 to 96, food 0 to 88, health 30 to 100) changes each gate's pre-activation by 0.84--1.20 standard deviations per unit for water, 0.68--1.09 for food and 0.38--0.58 for health, each unit measured against its own variation over the recorded states. The change this makes in $h$ does not lean toward the movement head: the share of its length in the directions the head reads is 0.19--0.32 per gate and 0.25--0.34 for all four gates together, within the range of random directions (0.24 [0.09, 0.41]).

\paragraph{Body ladders.} Held for 16 steps against an unedited copy of the state, a thirst level written into $c$ of sated agents (2.4 standard deviations) changes drinking by $-$17.5 to $-$5.2 points and eating by $-$10.3 to $-$2.4 on all five seeds, more than a blind write of the same size ($-$5.4 to $-$3.0; Fig.~\ref{fig:supp_act3}h), and leaves the heading toward water near zero ($-$0.09 to +0.05). With longer training, thirst written into $c$ of seed 1 acts like perceived thirst: agents head toward water (+0.22), drink more and eat less (+5.0 and $-$5.1 points). Written into $h$ on seed 1, at update 2{,}000 and 5{,}000, it changes nothing (within $\pm$1.6 points).

\paragraph{Retention.} The needy body keeps more in 38 of 40 seed $\times$ body $\times$ memory cells (Fig.~\ref{fig:supp_act3}i); the two others are thirst on the main water on seeds 2 and 4, where the thirsty body keeps less (0.09 and 0.14). Two further measures of the body effect, replacing the value by the population mean and by another agent's value, agree in sign with the perturbation in 38 of 40 cells. With the agent's own level fed in instead, the share kept lies between the low and the high level in 37 of 40 cells.

\subsection{Sample sizes}
\label{supp:samples}

Table~\ref{tab:supp_samples} gives, for every reported intervention, the episodes run and the events in each arm the results use.

{\scriptsize\setlength{\tabcolsep}{2pt}
\begin{longtable}{@{}lrrrrrrrrr@{}}
\caption{\textbf{Sample sizes of every reported intervention.} Run: the result file without its shard number, with the maps as in the figures (s64, s45, u64, u45 for structds\_tiles0064, structds\_tiles0045, unstr\_tiles0064, unstr\_tiles0045) and without the prefix mt2\_s64\_ that the 64-unit runs share; $^\dagger$: a main-text result uses the run. Episodes: episodes run. Then the events in each arm the results use, by design: the share of the memory removed (0 to 1), the blind write and the rotation (fades); the edit, the blind write and, with the held edit, the sham (position edit); no write, the largest step of the ladder and the blind write (body written into the state); the water or food value patched, and no patch (patches). Skipped events: left out of every arm because one arm's write would exceed the write limit; $\geq$: a job that completed a shard stopped by the time limit did not record its share; n.r.: not recorded.}\label{tab:supp_samples}\\
\toprule
\endfirsthead
\toprule
\endhead
\bottomrule
\endlastfoot
\multicolumn{10}{l}{\textbf{Fades of a memory}} \\
 &  & \multicolumn{7}{c}{Events per arm} & Skipped \\
\cmidrule(lr){3-9}
Run & Episodes & 0 & 0.25 & 0.5 & 0.75 & 1 & blind & rot. & events \\
\midrule
\multicolumn{10}{l}{\textit{m2\_home\_fade\_trip}} \\
\hspace{0.5em}s64\_s1\_002000\_home\_fade\_hungry\_fed$^\dagger$ & 20,000 & 3,376 & 3,342 & 3,233 & 3,489 & 3,324 & 3,382 & 3,304 & 528 \\
\hspace{0.5em}s64\_s1\_002000\_home\_fade\_thirsty$^\dagger$ & 20,000 & 5,500 & 5,465 & 5,203 & 5,617 & 5,154 & 5,498 & 5,286 & 563 \\
\hspace{0.5em}s64\_s2\_002000\_home\_fade\_hungry\_fed$^\dagger$ & 20,000 & 3,647 & 3,632 & 3,376 & 3,762 & 3,508 & 3,616 & 3,583 & 327 \\
\hspace{0.5em}s64\_s2\_002000\_home\_fade\_thirsty$^\dagger$ & 20,000 & 6,890 & 6,944 & 6,537 & 7,179 & 6,485 & 6,969 & 6,670 & 192 \\
\hspace{0.5em}s64\_s3\_002000\_home\_fade\_hungry\_fed$^\dagger$ & 20,000 & 2,855 & 2,960 & 2,670 & 3,119 & 2,811 & 2,948 & 2,810 & 45 \\
\hspace{0.5em}s64\_s3\_002000\_home\_fade\_thirsty$^\dagger$ & 20,000 & 6,556 & 6,691 & 6,133 & 6,807 & 6,158 & 6,631 & 6,479 & 77 \\
\hspace{0.5em}s64\_s4\_002000\_home\_fade\_hungry\_fed$^\dagger$ & 20,000 & 3,907 & 3,796 & 3,643 & 3,939 & 3,853 & 3,842 & 3,838 & 527 \\
\hspace{0.5em}s64\_s4\_002000\_home\_fade\_thirsty$^\dagger$ & 20,000 & 7,380 & 7,392 & 7,030 & 7,479 & 6,911 & 7,300 & 7,237 & 191 \\
\hspace{0.5em}s64\_s5\_002000\_home\_fade\_hungry\_fed$^\dagger$ & 20,000 & 3,086 & 3,169 & 2,823 & 3,347 & 2,917 & 3,068 & 3,025 & 51 \\
\hspace{0.5em}s64\_s5\_002000\_home\_fade\_thirsty$^\dagger$ & 20,000 & 5,986 & 6,114 & 5,716 & 6,328 & 5,649 & 6,158 & 5,894 & 76 \\
\multicolumn{10}{l}{\textit{m2\_path\_fade}} \\
\hspace{0.5em}s64\_s1\_002000\_path\_fade$^\dagger$ & 10,000 & 13,598 & 13,631 & 13,357 & 13,493 & 13,570 & 13,509 & 13,510 & 1,077 \\
\hspace{0.5em}s64\_s2\_002000\_path\_fade$^\dagger$ & 10,000 & 13,592 & 13,505 & 13,460 & 13,531 & 13,850 & 13,611 & 13,569 & $\geq$671 \\
\hspace{0.5em}s64\_s3\_002000\_path\_fade$^\dagger$ & 10,000 & 13,469 & 13,424 & 13,272 & 13,319 & 13,255 & 13,188 & 13,441 & 1,187 \\
\hspace{0.5em}s64\_s4\_002000\_path\_fade$^\dagger$ & 10,000 & 13,238 & 13,429 & 13,358 & 13,178 & 13,440 & 13,496 & 13,508 & $\geq$165 \\
\hspace{0.5em}s64\_s5\_002000\_path\_fade$^\dagger$ & 10,000 & 13,502 & 13,458 & 13,226 & 13,492 & 13,469 & 13,577 & 13,552 & $\geq$735 \\
\multicolumn{10}{l}{\textit{m2\_path\_fade\_maps}} \\
\hspace{0.5em}s45\_s2\_002000\_path\_fade$^\dagger$ & 10,000 & 12,091 & 12,003 & 11,938 & 12,037 & 12,179 & 12,027 & 12,227 & 289 \\
\hspace{0.5em}s45\_s3\_002000\_path\_fade$^\dagger$ & 10,000 & 12,089 & 12,204 & 12,406 & 12,355 & 12,443 & 12,450 & 12,206 & 71 \\
\hspace{0.5em}s45\_s4\_002000\_path\_fade$^\dagger$ & 10,000 & 12,042 & 12,153 & 12,087 & 12,218 & 12,152 & 12,001 & 12,123 & 246 \\
\hspace{0.5em}s45\_s5\_002000\_path\_fade$^\dagger$ & 10,000 & 12,163 & 12,360 & 12,224 & 12,189 & 12,410 & 12,340 & 12,207 & 413 \\
\hspace{0.5em}u45\_s1\_002000\_path\_fade$^\dagger$ & 10,000 & 10,888 & 11,046 & 10,905 & 10,774 & 11,109 & 10,764 & 10,777 & 97 \\
\hspace{0.5em}u45\_s2\_002000\_path\_fade$^\dagger$ & 10,000 & 11,042 & 11,036 & 11,022 & 10,865 & 11,031 & 11,033 & 11,010 & 7 \\
\hspace{0.5em}u45\_s3\_002000\_path\_fade$^\dagger$ & 10,000 & 10,952 & 10,793 & 10,839 & 10,644 & 11,055 & 10,919 & 11,022 & 110 \\
\hspace{0.5em}u45\_s4\_002000\_path\_fade$^\dagger$ & 10,000 & 10,864 & 10,940 & 10,807 & 10,810 & 10,830 & 10,792 & 10,877 & 14 \\
\hspace{0.5em}u45\_s5\_002000\_path\_fade$^\dagger$ & 10,000 & 10,832 & 10,952 & 10,987 & 10,901 & 11,088 & 10,996 & 11,003 & 6 \\
\hspace{0.5em}u64\_s2\_002000\_path\_fade$^\dagger$ & 10,000 & 11,793 & 11,728 & 11,593 & 11,662 & 11,713 & 11,804 & 11,736 & 115 \\
\hspace{0.5em}u64\_s3\_002000\_path\_fade$^\dagger$ & 10,000 & 12,072 & 11,909 & 11,724 & 12,015 & 12,045 & 12,049 & 12,126 & 37 \\
\hspace{0.5em}u64\_s4\_002000\_path\_fade$^\dagger$ & 10,000 & 11,957 & 11,829 & 12,028 & 12,134 & 12,193 & 12,066 & 12,038 & 31 \\
\hspace{0.5em}u64\_s5\_002000\_path\_fade$^\dagger$ & 10,000 & 12,181 & 12,126 & 12,050 & 11,898 & 12,101 & 12,308 & 12,138 & 49 \\
\multicolumn{10}{l}{\textit{m2\_use\_1000}} \\
\hspace{0.5em}s64\_s1\_001000\_path\_fade$^\dagger$ & 10,000 & 13,414 & 13,136 & 13,243 & 13,053 & 13,254 & 13,372 & 13,242 & 108 \\
\hspace{0.5em}s64\_s2\_001000\_path\_fade$^\dagger$ & 10,000 & 13,382 & 13,340 & 13,382 & 13,055 & 13,249 & 13,343 & 13,320 & 359 \\
\hspace{0.5em}s64\_s3\_001000\_path\_fade$^\dagger$ & 10,000 & 13,449 & 13,535 & 13,414 & 13,477 & 13,444 & 13,462 & 13,250 & 356 \\
\multicolumn{10}{l}{\textit{m2\_use\_training}} \\
\hspace{0.5em}s64\_s1\_000200\_path\_fade$^\dagger$ & 10,000 & 13,744 & 13,870 & 13,917 & 13,750 & 13,736 & 13,702 & 13,769 & 0 \\
\hspace{0.5em}s64\_s1\_000400\_path\_fade$^\dagger$ & 10,000 & 13,713 & 13,892 & 13,670 & 13,998 & 13,737 & 13,696 & 13,794 & $\geq$0 \\
\hspace{0.5em}s64\_s2\_000200\_path\_fade$^\dagger$ & 10,000 & 13,769 & 13,707 & 13,699 & 13,532 & 13,899 & 13,565 & 13,807 & 9 \\
\hspace{0.5em}s64\_s2\_000400\_path\_fade$^\dagger$ & 10,000 & 14,054 & 13,598 & 13,855 & 13,924 & 13,619 & 13,899 & 14,101 & 6 \\
\hspace{0.5em}s64\_s3\_000200\_path\_fade$^\dagger$ & 10,000 & 13,857 & 13,733 & 13,575 & 13,687 & 13,815 & 13,685 & 13,750 & 0 \\
\hspace{0.5em}s64\_s3\_000400\_path\_fade$^\dagger$ & 10,000 & 13,600 & 13,747 & 13,741 & 13,550 & 13,602 & 13,705 & 13,956 & 17 \\
\multicolumn{10}{l}{\textit{m2\_use\_training\_maps}} \\
\hspace{0.5em}s45\_s1\_000025\_path\_fade$^\dagger$ & 10,000 & 2,739 & 2,727 & 2,807 & 2,735 & 2,819 & 2,786 & 2,745 & 12 \\
\hspace{0.5em}s45\_s1\_000050\_path\_fade$^\dagger$ & 10,000 & 4,538 & 4,456 & 4,717 & 4,732 & 4,560 & 4,612 & 4,541 & 0 \\
\hspace{0.5em}s45\_s1\_000100\_path\_fade$^\dagger$ & 10,000 & 10,936 & 11,077 & 11,075 & 10,907 & 11,267 & 11,017 & 11,029 & 4 \\
\hspace{0.5em}s45\_s1\_000200\_path\_fade$^\dagger$ & 10,000 & 12,155 & 12,181 & 12,080 & 12,094 & 11,968 & 11,918 & 11,947 & 0 \\
\hspace{0.5em}s45\_s1\_000400\_path\_fade$^\dagger$ & 10,000 & 12,442 & 12,485 & 12,636 & 12,650 & 12,558 & 12,419 & 12,497 & 3 \\
\hspace{0.5em}s45\_s1\_001000\_path\_fade$^\dagger$ & 10,000 & 11,936 & 11,764 & 11,747 & 11,714 & 11,900 & 11,821 & 11,827 & 79 \\
\hspace{0.5em}s45\_s2\_000025\_path\_fade$^\dagger$ & 10,000 & 3,524 & 3,430 & 3,492 & 3,468 & 3,457 & 3,490 & 3,373 & 0 \\
\hspace{0.5em}s45\_s2\_000050\_path\_fade$^\dagger$ & 10,000 & 6,698 & 6,475 & 6,655 & 6,715 & 6,642 & 6,757 & 6,695 & 0 \\
\hspace{0.5em}s45\_s2\_000100\_path\_fade$^\dagger$ & 10,000 & 10,235 & 10,442 & 10,519 & 10,349 & 10,435 & 10,386 & 10,447 & 13 \\
\hspace{0.5em}s45\_s2\_000200\_path\_fade$^\dagger$ & 10,000 & 11,961 & 11,926 & 12,238 & 12,014 & 11,938 & 11,964 & 11,961 & 105 \\
\hspace{0.5em}s45\_s2\_000400\_path\_fade$^\dagger$ & 10,000 & 12,061 & 12,054 & 12,229 & 12,197 & 12,177 & 12,229 & 12,334 & 40 \\
\hspace{0.5em}s45\_s2\_001000\_path\_fade$^\dagger$ & 10,000 & 12,463 & 12,547 & 12,153 & 12,398 & 12,435 & 12,278 & 12,244 & 130 \\
\hspace{0.5em}s45\_s3\_000025\_path\_fade$^\dagger$ & 10,000 & 2,532 & 2,463 & 2,553 & 2,487 & 2,581 & 2,575 & 2,514 & 6 \\
\hspace{0.5em}s45\_s3\_000050\_path\_fade$^\dagger$ & 10,000 & 4,915 & 4,872 & 5,169 & 4,952 & 5,179 & 5,012 & 5,004 & 0 \\
\hspace{0.5em}s45\_s3\_000100\_path\_fade$^\dagger$ & 10,000 & 10,604 & 10,603 & 10,544 & 10,429 & 10,583 & 10,562 & 10,518 & 1 \\
\hspace{0.5em}s45\_s3\_000200\_path\_fade$^\dagger$ & 10,000 & 11,951 & 11,700 & 11,789 & 11,937 & 12,003 & 11,584 & 11,867 & 0 \\
\hspace{0.5em}s45\_s3\_000400\_path\_fade$^\dagger$ & 10,000 & 11,983 & 12,005 & 12,242 & 12,151 & 12,302 & 12,124 & 12,161 & 1 \\
\hspace{0.5em}s45\_s3\_001000\_path\_fade$^\dagger$ & 10,000 & 12,470 & 12,444 & 12,423 & 12,410 & 12,740 & 12,525 & 12,351 & 66 \\
\hspace{0.5em}s64\_s1\_000025\_path\_fade$^\dagger$ & 10,000 & 7,443 & 7,522 & 7,466 & 7,484 & 7,379 & 7,572 & 7,565 & 9 \\
\hspace{0.5em}s64\_s1\_000050\_path\_fade$^\dagger$ & 10,000 & 12,047 & 12,222 & 12,268 & 12,063 & 12,230 & 12,197 & 12,139 & 35 \\
\hspace{0.5em}s64\_s1\_000100\_path\_fade$^\dagger$ & 10,000 & 13,532 & 13,479 & 13,496 & 13,426 & 13,697 & 13,374 & 13,685 & 0 \\
\hspace{0.5em}s64\_s2\_000025\_path\_fade$^\dagger$ & 10,000 & 5,183 & 5,128 & 5,046 & 5,189 & 5,138 & 5,060 & 5,217 & 0 \\
\hspace{0.5em}s64\_s2\_000050\_path\_fade$^\dagger$ & 10,000 & 10,323 & 10,071 & 10,073 & 10,299 & 10,268 & 10,132 & 10,369 & 388 \\
\hspace{0.5em}s64\_s2\_000100\_path\_fade$^\dagger$ & 10,000 & 13,015 & 12,870 & 13,215 & 13,229 & 13,431 & 12,817 & 13,144 & 0 \\
\hspace{0.5em}s64\_s3\_000025\_path\_fade$^\dagger$ & 10,000 & 4,239 & 4,150 & 4,264 & 4,194 & 4,213 & 4,224 & 4,135 & 0 \\
\hspace{0.5em}s64\_s3\_000050\_path\_fade$^\dagger$ & 10,000 & 11,218 & 11,342 & 11,037 & 11,336 & 11,363 & 11,212 & 11,111 & 4 \\
\hspace{0.5em}s64\_s3\_000100\_path\_fade$^\dagger$ & 10,000 & 13,118 & 13,366 & 13,160 & 13,370 & 13,534 & 13,422 & 13,356 & 0 \\
\hspace{0.5em}u45\_s1\_000025\_path\_fade$^\dagger$ & 10,000 & 2,198 & 2,196 & 2,232 & 2,212 & 2,234 & 2,274 & 2,214 & 25 \\
\hspace{0.5em}u45\_s1\_000050\_path\_fade$^\dagger$ & 10,000 & 4,747 & 4,559 & 4,744 & 4,807 & 4,720 & 4,644 & 4,642 & 27 \\
\hspace{0.5em}u45\_s1\_000100\_path\_fade$^\dagger$ & 10,000 & 9,949 & 9,608 & 9,857 & 9,659 & 9,872 & 9,838 & 9,998 & 71 \\
\hspace{0.5em}u45\_s1\_000200\_path\_fade$^\dagger$ & 10,000 & 10,703 & 10,459 & 10,734 & 10,669 & 10,804 & 10,772 & 10,596 & 58 \\
\hspace{0.5em}u45\_s1\_000400\_path\_fade$^\dagger$ & 10,000 & 11,013 & 11,007 & 11,035 & 11,066 & 11,104 & 10,930 & 11,101 & 76 \\
\hspace{0.5em}u45\_s1\_001000\_path\_fade$^\dagger$ & 10,000 & 10,594 & 10,493 & 10,534 & 10,594 & 10,640 & 10,401 & 10,490 & 58 \\
\hspace{0.5em}u45\_s2\_000025\_path\_fade$^\dagger$ & 10,000 & 2,137 & 2,122 & 2,200 & 2,087 & 2,241 & 2,075 & 2,105 & 13 \\
\hspace{0.5em}u45\_s2\_000050\_path\_fade$^\dagger$ & 10,000 & 2,802 & 2,707 & 2,819 & 2,883 & 2,866 & 2,807 & 2,747 & 98 \\
\hspace{0.5em}u45\_s2\_000100\_path\_fade$^\dagger$ & 10,000 & 7,024 & 6,815 & 6,970 & 7,054 & 7,013 & 6,936 & 6,819 & 74 \\
\hspace{0.5em}u45\_s2\_000200\_path\_fade$^\dagger$ & 10,000 & 10,014 & 10,139 & 10,014 & 10,070 & 10,147 & 10,007 & 10,256 & 125 \\
\hspace{0.5em}u45\_s2\_000400\_path\_fade$^\dagger$ & 10,000 & 10,817 & 10,706 & 10,853 & 10,491 & 10,658 & 10,571 & 10,427 & 75 \\
\hspace{0.5em}u45\_s2\_001000\_path\_fade$^\dagger$ & 10,000 & 11,009 & 10,919 & 11,072 & 10,786 & 11,035 & 11,018 & 11,011 & 1 \\
\hspace{0.5em}u45\_s3\_000025\_path\_fade$^\dagger$ & 10,000 & 2,012 & 2,053 & 2,095 & 2,006 & 2,126 & 2,044 & 1,977 & 7 \\
\hspace{0.5em}u45\_s3\_000050\_path\_fade$^\dagger$ & 10,000 & 3,010 & 2,869 & 3,024 & 2,918 & 2,929 & 2,860 & 2,853 & 20 \\
\hspace{0.5em}u45\_s3\_000100\_path\_fade$^\dagger$ & 10,000 & 9,297 & 9,330 & 9,267 & 9,348 & 9,443 & 9,232 & 9,280 & 8 \\
\hspace{0.5em}u45\_s3\_000200\_path\_fade$^\dagger$ & 10,000 & 10,440 & 10,376 & 10,344 & 10,124 & 10,477 & 10,429 & 10,277 & 19 \\
\hspace{0.5em}u45\_s3\_000400\_path\_fade$^\dagger$ & 10,000 & 10,415 & 10,571 & 10,519 & 10,480 & 10,701 & 10,694 & 10,682 & 86 \\
\hspace{0.5em}u45\_s3\_001000\_path\_fade$^\dagger$ & 10,000 & 10,794 & 10,548 & 10,613 & 10,576 & 10,838 & 10,684 & 10,600 & 80 \\
\hspace{0.5em}u64\_s1\_000025\_path\_fade$^\dagger$ & 10,000 & 4,613 & 4,657 & 4,822 & 4,888 & 4,716 & 4,621 & 4,628 & 0 \\
\hspace{0.5em}u64\_s1\_000050\_path\_fade$^\dagger$ & 10,000 & 10,374 & 10,167 & 10,264 & 10,314 & 10,282 & 10,306 & 10,236 & 62 \\
\hspace{0.5em}u64\_s1\_000100\_path\_fade$^\dagger$ & 10,000 & 12,024 & 12,213 & 12,075 & 12,067 & 12,408 & 11,903 & 12,147 & 53 \\
\hspace{0.5em}u64\_s1\_000200\_path\_fade$^\dagger$ & 10,000 & 11,915 & 12,044 & 12,105 & 11,798 & 12,234 & 11,950 & 12,131 & 45 \\
\hspace{0.5em}u64\_s1\_000400\_path\_fade$^\dagger$ & 10,000 & 11,941 & 11,923 & 11,588 & 12,046 & 11,981 & 11,807 & 11,968 & 110 \\
\hspace{0.5em}u64\_s1\_001000\_path\_fade$^\dagger$ & 10,000 & 11,882 & 11,871 & 11,734 & 11,836 & 12,111 & 11,711 & 11,974 & 110 \\
\hspace{0.5em}u64\_s2\_000025\_path\_fade$^\dagger$ & 10,000 & 4,820 & 4,617 & 4,923 & 4,813 & 4,780 & 4,782 & 4,751 & 0 \\
\hspace{0.5em}u64\_s2\_000050\_path\_fade$^\dagger$ & 10,000 & 11,110 & 11,070 & 11,082 & 11,082 & 11,018 & 10,965 & 11,010 & 11 \\
\hspace{0.5em}u64\_s2\_000100\_path\_fade$^\dagger$ & 10,000 & 12,099 & 11,915 & 12,085 & 11,967 & 12,166 & 12,045 & 12,124 & 56 \\
\hspace{0.5em}u64\_s2\_000200\_path\_fade$^\dagger$ & 10,000 & 11,844 & 11,987 & 11,823 & 11,834 & 11,978 & 11,774 & 11,865 & 20 \\
\hspace{0.5em}u64\_s2\_000400\_path\_fade$^\dagger$ & 10,000 & 12,023 & 11,937 & 11,868 & 11,901 & 12,225 & 11,865 & 11,858 & 22 \\
\hspace{0.5em}u64\_s2\_001000\_path\_fade$^\dagger$ & 10,000 & 12,025 & 12,086 & 11,893 & 11,841 & 11,916 & 12,024 & 11,831 & 104 \\
\hspace{0.5em}u64\_s3\_000025\_path\_fade$^\dagger$ & 10,000 & 4,639 & 4,553 & 4,644 & 4,575 & 4,640 & 4,652 & 4,628 & 16 \\
\hspace{0.5em}u64\_s3\_000050\_path\_fade$^\dagger$ & 10,000 & 10,028 & 10,217 & 10,179 & 10,196 & 10,235 & 10,266 & 10,095 & 53 \\
\hspace{0.5em}u64\_s3\_000100\_path\_fade$^\dagger$ & 10,000 & 11,616 & 11,852 & 11,798 & 11,541 & 11,910 & 11,903 & 11,729 & 17 \\
\hspace{0.5em}u64\_s3\_000200\_path\_fade$^\dagger$ & 10,000 & 12,025 & 11,996 & 11,956 & 11,882 & 12,151 & 11,936 & 12,042 & 122 \\
\hspace{0.5em}u64\_s3\_000400\_path\_fade$^\dagger$ & 10,000 & 12,144 & 12,232 & 12,232 & 12,198 & 12,274 & 12,214 & 12,225 & 222 \\
\hspace{0.5em}u64\_s3\_001000\_path\_fade$^\dagger$ & 10,000 & 12,177 & 12,011 & 11,930 & 11,944 & 11,999 & 11,995 & 11,994 & 127 \\
\multicolumn{10}{l}{\textit{a\_act2\_checks}} \\
\hspace{0.5em}s45\_s1\_002000\_path\_fade$^\dagger$ & 10,000 & 12,027 & 12,092 & 11,750 & 12,060 & 11,854 & 12,276 & 12,092 & $\geq$213 \\
\hspace{0.5em}u64\_s1\_002000\_path\_fade$^\dagger$ & 10,000 & 11,965 & 11,711 & 11,720 & 11,728 & 11,842 & 12,130 & 11,688 & $\geq$48 \\
\addlinespace
\multicolumn{10}{l}{\textbf{Position edit}} \\
 &  & \multicolumn{3}{c}{Events per arm} &  &  &  &  &  \\
\cmidrule(lr){3-5}
Run & Episodes & edit & blind & sham &  &  &  &  &  \\
\midrule
\multicolumn{10}{l}{\textit{m2\_position\_edit}} \\
\hspace{0.5em}s64\_s1\_002000\_position\_hold0 & 1,500 & 4,308 & 4,135 & -- &  &  &  &  &  \\
\hspace{0.5em}s64\_s1\_002000\_position\_hold16 & 3,000 & 5,697 & 5,590 & 5,506 &  &  &  &  &  \\
\hspace{0.5em}s64\_s2\_002000\_position\_hold0 & 1,500 & 4,408 & 4,367 & -- &  &  &  &  &  \\
\hspace{0.5em}s64\_s2\_002000\_position\_hold16 & 3,000 & 5,948 & 5,983 & 5,669 &  &  &  &  &  \\
\hspace{0.5em}s64\_s3\_002000\_position\_hold0 & 1,500 & 4,151 & 4,024 & -- &  &  &  &  &  \\
\hspace{0.5em}s64\_s3\_002000\_position\_hold16 & 3,000 & 5,372 & 5,395 & 5,435 &  &  &  &  &  \\
\hspace{0.5em}s64\_s4\_002000\_position\_hold0 & 1,500 & 4,243 & 4,190 & -- &  &  &  &  &  \\
\hspace{0.5em}s64\_s4\_002000\_position\_hold16 & 3,000 & 5,727 & 5,659 & 5,642 &  &  &  &  &  \\
\hspace{0.5em}s64\_s5\_002000\_position\_hold0 & 1,500 & 4,166 & 4,180 & -- &  &  &  &  &  \\
\hspace{0.5em}s64\_s5\_002000\_position\_hold16 & 3,000 & 5,555 & 5,441 & 5,451 &  &  &  &  &  \\
\multicolumn{10}{l}{\textit{a\_act2\_checks}} \\
\hspace{0.5em}s64\_s1\_position\_hold0 & 1,500 & 4,326 & 4,321 & -- &  &  &  &  &  \\
\hspace{0.5em}s64\_s1\_position\_hold16 & 3,000 & 5,658 & 5,705 & 5,782 &  &  &  &  &  \\
\hspace{0.5em}mt2\_t1\_orig\_hard\_h64\_s1\_002000\_position\_hold0 & 1,500 & 540 & 563 & -- &  &  &  &  &  \\
\addlinespace
\multicolumn{10}{l}{\textbf{Body written into the state}} \\
 &  & \multicolumn{3}{c}{Events per arm} &  &  &  &  & Skipped \\
\cmidrule(lr){3-5}
Run & Episodes & none & 2.4 SD & blind &  &  &  &  & events \\
\midrule
\multicolumn{10}{l}{\textit{m3\_body\_c\_consumption}} \\
\hspace{0.5em}s64\_s1\_002000\_body\_c\_thirst & 4,000 & 3,444 & 3,421 & 3,397 &  &  &  &  & n.r. \\
\hspace{0.5em}s64\_s2\_002000\_body\_c\_thirst & 4,000 & 3,345 & 3,353 & 3,174 &  &  &  &  & n.r. \\
\hspace{0.5em}s64\_s3\_002000\_body\_c\_thirst & 4,000 & 3,240 & 3,306 & 3,259 &  &  &  &  & n.r. \\
\hspace{0.5em}s64\_s4\_002000\_body\_c\_thirst & 4,000 & 3,435 & 3,381 & 3,329 &  &  &  &  & n.r. \\
\hspace{0.5em}s64\_s5\_002000\_body\_c\_thirst & 4,000 & 3,322 & 3,296 & 3,255 &  &  &  &  & n.r. \\
\multicolumn{10}{l}{\textit{a\_act3\_body}} \\
\hspace{0.5em}s64\_s2\_002000\_body\_c\_thirst & 4,000 & 3,345 & 3,353 & 3,174 &  &  &  &  & 0 \\
\hspace{0.5em}s64\_s3\_002000\_body\_c\_thirst & 4,000 & 3,240 & 3,306 & 3,259 &  &  &  &  & 0 \\
\hspace{0.5em}s64\_s4\_002000\_body\_c\_thirst & 4,000 & 3,435 & 3,381 & 3,329 &  &  &  &  & 0 \\
\hspace{0.5em}s64\_s5\_002000\_body\_c\_thirst & 4,000 & 3,322 & 3,296 & 3,255 &  &  &  &  & 0 \\
\hspace{0.5em}s64\_s1\_002000\_body\_c\_thirst & 4,000 & 3,444 & 3,421 & 3,397 &  &  &  &  & 0 \\
\hspace{0.5em}s64\_s1\_002000\_body\_h\_thirst & 4,000 & 3,503 & 3,541 & 3,456 &  &  &  &  & 696 \\
\hspace{0.5em}s64\_s1\_005000\_body\_c\_thirst & 4,000 & 3,215 & 3,187 & 3,232 &  &  &  &  & 0 \\
\hspace{0.5em}s64\_s1\_005000\_body\_h\_thirst & 4,000 & 3,199 & 3,306 & 3,246 &  &  &  &  & 2 \\
\addlinespace
\multicolumn{10}{l}{\textbf{Patches of a need}} \\
 &  & \multicolumn{3}{c}{Events per arm} &  &  &  &  &  \\
\cmidrule(lr){3-5}
Run & Episodes & water & food & none &  &  &  &  &  \\
\midrule
\multicolumn{10}{l}{\textit{m3\_obs\_consumption\_2000}} \\
\hspace{0.5em}s45\_s1\_002000\_obs\_fed\_shown10 & 1,500 & 713 & 712 & 713 &  &  &  &  &  \\
\hspace{0.5em}s45\_s1\_002000\_obs\_thirsty\_shown95 & 2,000 & 882 & 881 & 882 &  &  &  &  &  \\
\hspace{0.5em}s45\_s2\_002000\_obs\_fed\_shown10 & 1,500 & 790 & 789 & 790 &  &  &  &  &  \\
\hspace{0.5em}s45\_s2\_002000\_obs\_thirsty\_shown95 & 2,000 & 1,294 & 1,294 & 1,294 &  &  &  &  &  \\
\hspace{0.5em}s45\_s3\_002000\_obs\_fed\_shown10 & 1,500 & 676 & 675 & 675 &  &  &  &  &  \\
\hspace{0.5em}s45\_s3\_002000\_obs\_thirsty\_shown95 & 2,000 & 855 & 854 & 855 &  &  &  &  &  \\
\hspace{0.5em}s64\_s1\_002000\_obs\_fed\_shown10$^\dagger$ & 1,500 & 1,765 & 1,765 & 1,765 &  &  &  &  &  \\
\hspace{0.5em}s64\_s1\_002000\_obs\_thirsty\_shown95$^\dagger$ & 2,000 & 2,240 & 2,240 & 2,240 &  &  &  &  &  \\
\hspace{0.5em}s64\_s2\_002000\_obs\_fed\_shown10$^\dagger$ & 1,500 & 1,726 & 1,725 & 1,725 &  &  &  &  &  \\
\hspace{0.5em}s64\_s2\_002000\_obs\_thirsty\_shown95$^\dagger$ & 2,000 & 2,308 & 2,307 & 2,308 &  &  &  &  &  \\
\hspace{0.5em}s64\_s3\_002000\_obs\_fed\_shown10$^\dagger$ & 1,500 & 1,795 & 1,794 & 1,794 &  &  &  &  &  \\
\hspace{0.5em}s64\_s3\_002000\_obs\_thirsty\_shown95$^\dagger$ & 2,000 & 2,367 & 2,366 & 2,366 &  &  &  &  &  \\
\hspace{0.5em}s64\_s4\_002000\_obs\_fed\_shown10$^\dagger$ & 1,500 & 1,833 & 1,832 & 1,832 &  &  &  &  &  \\
\hspace{0.5em}s64\_s4\_002000\_obs\_thirsty\_shown95$^\dagger$ & 2,000 & 2,490 & 2,489 & 2,490 &  &  &  &  &  \\
\hspace{0.5em}s64\_s5\_002000\_obs\_fed\_shown10$^\dagger$ & 1,500 & 1,697 & 1,696 & 1,697 &  &  &  &  &  \\
\hspace{0.5em}s64\_s5\_002000\_obs\_thirsty\_shown95$^\dagger$ & 2,000 & 2,346 & 2,346 & 2,346 &  &  &  &  &  \\
\hspace{0.5em}u45\_s1\_002000\_obs\_fed\_shown10 & 1,500 & 799 & 798 & 798 &  &  &  &  &  \\
\hspace{0.5em}u45\_s1\_002000\_obs\_thirsty\_shown95 & 2,000 & 956 & 956 & 956 &  &  &  &  &  \\
\hspace{0.5em}u45\_s2\_002000\_obs\_fed\_shown10 & 1,500 & 878 & 877 & 877 &  &  &  &  &  \\
\hspace{0.5em}u45\_s2\_002000\_obs\_thirsty\_shown95 & 2,000 & 938 & 938 & 938 &  &  &  &  &  \\
\hspace{0.5em}u45\_s3\_002000\_obs\_fed\_shown10 & 1,500 & 895 & 894 & 894 &  &  &  &  &  \\
\hspace{0.5em}u45\_s3\_002000\_obs\_thirsty\_shown95 & 2,000 & 997 & 996 & 997 &  &  &  &  &  \\
\hspace{0.5em}u64\_s1\_002000\_obs\_fed\_shown10 & 1,500 & 1,446 & 1,445 & 1,445 &  &  &  &  &  \\
\hspace{0.5em}u64\_s1\_002000\_obs\_thirsty\_shown95 & 2,000 & 1,406 & 1,406 & 1,406 &  &  &  &  &  \\
\hspace{0.5em}u64\_s2\_002000\_obs\_fed\_shown10 & 1,500 & 1,467 & 1,466 & 1,466 &  &  &  &  &  \\
\hspace{0.5em}u64\_s2\_002000\_obs\_thirsty\_shown95 & 2,000 & 1,623 & 1,622 & 1,622 &  &  &  &  &  \\
\hspace{0.5em}u64\_s3\_002000\_obs\_fed\_shown10 & 1,500 & 1,483 & 1,483 & 1,483 &  &  &  &  &  \\
\hspace{0.5em}u64\_s3\_002000\_obs\_thirsty\_shown95 & 2,000 & 1,573 & 1,573 & 1,573 &  &  &  &  &  \\
\multicolumn{10}{l}{\textit{m3\_obs\_training\_maps}} \\
\hspace{0.5em}s45\_s1\_000025\_obs\_fed\_shown10 & 1,500 & 7 & 6 & 7 &  &  &  &  &  \\
\hspace{0.5em}s45\_s1\_000025\_obs\_thirsty\_shown95 & 2,000 & 19 & 19 & 19 &  &  &  &  &  \\
\hspace{0.5em}s45\_s1\_000050\_obs\_fed\_shown10 & 1,500 & 15 & 14 & 15 &  &  &  &  &  \\
\hspace{0.5em}s45\_s1\_000050\_obs\_thirsty\_shown95 & 2,000 & 31 & 30 & 30 &  &  &  &  &  \\
\hspace{0.5em}s45\_s1\_000100\_obs\_fed\_shown10 & 1,500 & 154 & 154 & 154 &  &  &  &  &  \\
\hspace{0.5em}s45\_s1\_000100\_obs\_thirsty\_shown95 & 2,000 & 599 & 599 & 599 &  &  &  &  &  \\
\hspace{0.5em}s45\_s1\_000200\_obs\_fed\_shown10 & 1,500 & 251 & 250 & 250 &  &  &  &  &  \\
\hspace{0.5em}s45\_s1\_000200\_obs\_thirsty\_shown95 & 2,000 & 725 & 724 & 725 &  &  &  &  &  \\
\hspace{0.5em}s45\_s1\_000400\_obs\_fed\_shown10 & 1,500 & 295 & 295 & 295 &  &  &  &  &  \\
\hspace{0.5em}s45\_s1\_000400\_obs\_thirsty\_shown95 & 2,000 & 744 & 744 & 744 &  &  &  &  &  \\
\hspace{0.5em}s45\_s1\_001000\_obs\_fed\_shown10 & 1,500 & 699 & 698 & 698 &  &  &  &  &  \\
\hspace{0.5em}s45\_s1\_001000\_obs\_thirsty\_shown95 & 2,000 & 904 & 903 & 904 &  &  &  &  &  \\
\hspace{0.5em}s45\_s2\_000025\_obs\_fed\_shown10 & 1,500 & 9 & 9 & 9 &  &  &  &  &  \\
\hspace{0.5em}s45\_s2\_000025\_obs\_thirsty\_shown95 & 2,000 & 22 & 21 & 22 &  &  &  &  &  \\
\hspace{0.5em}s45\_s2\_000050\_obs\_fed\_shown10 & 1,500 & 37 & 36 & 37 &  &  &  &  &  \\
\hspace{0.5em}s45\_s2\_000050\_obs\_thirsty\_shown95 & 2,000 & 69 & 69 & 69 &  &  &  &  &  \\
\hspace{0.5em}s45\_s2\_000100\_obs\_fed\_shown10 & 1,500 & 186 & 186 & 186 &  &  &  &  &  \\
\hspace{0.5em}s45\_s2\_000100\_obs\_thirsty\_shown95 & 2,000 & 704 & 703 & 704 &  &  &  &  &  \\
\hspace{0.5em}s45\_s2\_000200\_obs\_fed\_shown10 & 1,500 & 269 & 268 & 269 &  &  &  &  &  \\
\hspace{0.5em}s45\_s2\_000200\_obs\_thirsty\_shown95 & 2,000 & 779 & 778 & 778 &  &  &  &  &  \\
\hspace{0.5em}s45\_s2\_000400\_obs\_fed\_shown10 & 1,500 & 314 & 313 & 314 &  &  &  &  &  \\
\hspace{0.5em}s45\_s2\_000400\_obs\_thirsty\_shown95 & 2,000 & 840 & 839 & 839 &  &  &  &  &  \\
\hspace{0.5em}s45\_s2\_001000\_obs\_fed\_shown10 & 1,500 & 676 & 675 & 676 &  &  &  &  &  \\
\hspace{0.5em}s45\_s2\_001000\_obs\_thirsty\_shown95 & 2,000 & 844 & 843 & 843 &  &  &  &  &  \\
\hspace{0.5em}s45\_s3\_000025\_obs\_fed\_shown10 & 1,500 & 7 & 6 & 6 &  &  &  &  &  \\
\hspace{0.5em}s45\_s3\_000025\_obs\_thirsty\_shown95 & 2,000 & 13 & 13 & 13 &  &  &  &  &  \\
\hspace{0.5em}s45\_s3\_000050\_obs\_fed\_shown10 & 1,500 & 20 & 20 & 20 &  &  &  &  &  \\
\hspace{0.5em}s45\_s3\_000050\_obs\_thirsty\_shown95 & 2,000 & 76 & 75 & 76 &  &  &  &  &  \\
\hspace{0.5em}s45\_s3\_000100\_obs\_fed\_shown10 & 1,500 & 147 & 146 & 147 &  &  &  &  &  \\
\hspace{0.5em}s45\_s3\_000100\_obs\_thirsty\_shown95 & 2,000 & 569 & 568 & 568 &  &  &  &  &  \\
\hspace{0.5em}s45\_s3\_000200\_obs\_fed\_shown10 & 1,500 & 248 & 247 & 247 &  &  &  &  &  \\
\hspace{0.5em}s45\_s3\_000200\_obs\_thirsty\_shown95 & 2,000 & 659 & 659 & 659 &  &  &  &  &  \\
\hspace{0.5em}s45\_s3\_000400\_obs\_fed\_shown10 & 1,500 & 308 & 308 & 308 &  &  &  &  &  \\
\hspace{0.5em}s45\_s3\_000400\_obs\_thirsty\_shown95 & 2,000 & 804 & 803 & 804 &  &  &  &  &  \\
\hspace{0.5em}s45\_s3\_001000\_obs\_fed\_shown10 & 1,500 & 539 & 539 & 539 &  &  &  &  &  \\
\hspace{0.5em}s45\_s3\_001000\_obs\_thirsty\_shown95 & 2,000 & 687 & 687 & 687 &  &  &  &  &  \\
\hspace{0.5em}s64\_s1\_000025\_obs\_fed\_shown10 & 1,500 & 41 & 40 & 41 &  &  &  &  &  \\
\hspace{0.5em}s64\_s1\_000025\_obs\_thirsty\_shown95 & 2,000 & 129 & 129 & 129 &  &  &  &  &  \\
\hspace{0.5em}s64\_s1\_000050\_obs\_fed\_shown10 & 1,500 & 308 & 307 & 308 &  &  &  &  &  \\
\hspace{0.5em}s64\_s1\_000050\_obs\_thirsty\_shown95 & 2,000 & 1,091 & 1,090 & 1,090 &  &  &  &  &  \\
\hspace{0.5em}s64\_s1\_000100\_obs\_fed\_shown10 & 1,500 & 554 & 554 & 554 &  &  &  &  &  \\
\hspace{0.5em}s64\_s1\_000100\_obs\_thirsty\_shown95 & 2,000 & 1,497 & 1,497 & 1,497 &  &  &  &  &  \\
\hspace{0.5em}s64\_s1\_000200\_obs\_fed\_shown10 & 1,500 & 723 & 723 & 723 &  &  &  &  &  \\
\hspace{0.5em}s64\_s1\_000200\_obs\_thirsty\_shown95 & 2,000 & 1,550 & 1,549 & 1,549 &  &  &  &  &  \\
\hspace{0.5em}s64\_s1\_000400\_obs\_fed\_shown10 & 1,500 & 936 & 935 & 935 &  &  &  &  &  \\
\hspace{0.5em}s64\_s1\_000400\_obs\_thirsty\_shown95 & 2,000 & 1,750 & 1,749 & 1,750 &  &  &  &  &  \\
\hspace{0.5em}s64\_s1\_001000\_obs\_fed\_shown10 & 1,500 & 1,517 & 1,516 & 1,516 &  &  &  &  &  \\
\hspace{0.5em}s64\_s1\_001000\_obs\_thirsty\_shown95 & 2,000 & 1,984 & 1,983 & 1,984 &  &  &  &  &  \\
\hspace{0.5em}s64\_s2\_000025\_obs\_fed\_shown10 & 1,500 & 19 & 18 & 18 &  &  &  &  &  \\
\hspace{0.5em}s64\_s2\_000025\_obs\_thirsty\_shown95 & 2,000 & 56 & 55 & 56 &  &  &  &  &  \\
\hspace{0.5em}s64\_s2\_000050\_obs\_fed\_shown10 & 1,500 & 185 & 184 & 184 &  &  &  &  &  \\
\hspace{0.5em}s64\_s2\_000050\_obs\_thirsty\_shown95 & 2,000 & 601 & 601 & 601 &  &  &  &  &  \\
\hspace{0.5em}s64\_s2\_000100\_obs\_fed\_shown10 & 1,500 & 488 & 488 & 488 &  &  &  &  &  \\
\hspace{0.5em}s64\_s2\_000100\_obs\_thirsty\_shown95 & 2,000 & 1,421 & 1,421 & 1,421 &  &  &  &  &  \\
\hspace{0.5em}s64\_s2\_000200\_obs\_fed\_shown10 & 1,500 & 670 & 669 & 670 &  &  &  &  &  \\
\hspace{0.5em}s64\_s2\_000200\_obs\_thirsty\_shown95 & 2,000 & 1,624 & 1,624 & 1,624 &  &  &  &  &  \\
\hspace{0.5em}s64\_s2\_000400\_obs\_fed\_shown10 & 1,500 & 860 & 859 & 860 &  &  &  &  &  \\
\hspace{0.5em}s64\_s2\_000400\_obs\_thirsty\_shown95 & 2,000 & 1,583 & 1,582 & 1,583 &  &  &  &  &  \\
\hspace{0.5em}s64\_s2\_001000\_obs\_fed\_shown10 & 1,500 & 1,513 & 1,512 & 1,512 &  &  &  &  &  \\
\hspace{0.5em}s64\_s2\_001000\_obs\_thirsty\_shown95 & 2,000 & 1,966 & 1,965 & 1,966 &  &  &  &  &  \\
\hspace{0.5em}s64\_s3\_000025\_obs\_fed\_shown10 & 1,500 & 17 & 16 & 17 &  &  &  &  &  \\
\hspace{0.5em}s64\_s3\_000025\_obs\_thirsty\_shown95 & 2,000 & 46 & 46 & 46 &  &  &  &  &  \\
\hspace{0.5em}s64\_s3\_000050\_obs\_fed\_shown10 & 1,500 & 203 & 202 & 203 &  &  &  &  &  \\
\hspace{0.5em}s64\_s3\_000050\_obs\_thirsty\_shown95 & 2,000 & 896 & 895 & 895 &  &  &  &  &  \\
\hspace{0.5em}s64\_s3\_000100\_obs\_fed\_shown10 & 1,500 & 537 & 536 & 536 &  &  &  &  &  \\
\hspace{0.5em}s64\_s3\_000100\_obs\_thirsty\_shown95 & 2,000 & 1,442 & 1,441 & 1,442 &  &  &  &  &  \\
\hspace{0.5em}s64\_s3\_000200\_obs\_fed\_shown10 & 1,500 & 732 & 731 & 732 &  &  &  &  &  \\
\hspace{0.5em}s64\_s3\_000200\_obs\_thirsty\_shown95 & 2,000 & 1,681 & 1,680 & 1,681 &  &  &  &  &  \\
\hspace{0.5em}s64\_s3\_000400\_obs\_fed\_shown10 & 1,500 & 965 & 964 & 964 &  &  &  &  &  \\
\hspace{0.5em}s64\_s3\_000400\_obs\_thirsty\_shown95 & 2,000 & 1,845 & 1,844 & 1,845 &  &  &  &  &  \\
\hspace{0.5em}s64\_s3\_001000\_obs\_fed\_shown10 & 1,500 & 1,724 & 1,724 & 1,724 &  &  &  &  &  \\
\hspace{0.5em}s64\_s3\_001000\_obs\_thirsty\_shown95 & 2,000 & 2,040 & 2,039 & 2,040 &  &  &  &  &  \\
\hspace{0.5em}u45\_s1\_000025\_obs\_fed\_shown10 & 1,500 & 21 & 20 & 21 &  &  &  &  &  \\
\hspace{0.5em}u45\_s1\_000025\_obs\_thirsty\_shown95 & 2,000 & 31 & 30 & 31 &  &  &  &  &  \\
\hspace{0.5em}u45\_s1\_000050\_obs\_fed\_shown10 & 1,500 & 89 & 88 & 88 &  &  &  &  &  \\
\hspace{0.5em}u45\_s1\_000050\_obs\_thirsty\_shown95 & 2,000 & 130 & 129 & 130 &  &  &  &  &  \\
\hspace{0.5em}u45\_s1\_000100\_obs\_fed\_shown10 & 1,500 & 370 & 369 & 369 &  &  &  &  &  \\
\hspace{0.5em}u45\_s1\_000100\_obs\_thirsty\_shown95 & 2,000 & 789 & 788 & 788 &  &  &  &  &  \\
\hspace{0.5em}u45\_s1\_000200\_obs\_fed\_shown10 & 1,500 & 497 & 496 & 497 &  &  &  &  &  \\
\hspace{0.5em}u45\_s1\_000200\_obs\_thirsty\_shown95 & 2,000 & 1,084 & 1,083 & 1,084 &  &  &  &  &  \\
\hspace{0.5em}u45\_s1\_000400\_obs\_fed\_shown10 & 1,500 & 528 & 527 & 527 &  &  &  &  &  \\
\hspace{0.5em}u45\_s1\_000400\_obs\_thirsty\_shown95 & 2,000 & 1,086 & 1,085 & 1,085 &  &  &  &  &  \\
\hspace{0.5em}u45\_s1\_001000\_obs\_fed\_shown10 & 1,500 & 716 & 716 & 716 &  &  &  &  &  \\
\hspace{0.5em}u45\_s1\_001000\_obs\_thirsty\_shown95 & 2,000 & 1,074 & 1,073 & 1,073 &  &  &  &  &  \\
\hspace{0.5em}u45\_s2\_000025\_obs\_fed\_shown10 & 1,500 & 18 & 17 & 18 &  &  &  &  &  \\
\hspace{0.5em}u45\_s2\_000025\_obs\_thirsty\_shown95 & 2,000 & 23 & 22 & 22 &  &  &  &  &  \\
\hspace{0.5em}u45\_s2\_000050\_obs\_fed\_shown10 & 1,500 & 39 & 38 & 39 &  &  &  &  &  \\
\hspace{0.5em}u45\_s2\_000050\_obs\_thirsty\_shown95 & 2,000 & 51 & 50 & 51 &  &  &  &  &  \\
\hspace{0.5em}u45\_s2\_000100\_obs\_fed\_shown10 & 1,500 & 186 & 185 & 186 &  &  &  &  &  \\
\hspace{0.5em}u45\_s2\_000100\_obs\_thirsty\_shown95 & 2,000 & 326 & 325 & 326 &  &  &  &  &  \\
\hspace{0.5em}u45\_s2\_000200\_obs\_fed\_shown10 & 1,500 & 414 & 413 & 414 &  &  &  &  &  \\
\hspace{0.5em}u45\_s2\_000200\_obs\_thirsty\_shown95 & 2,000 & 862 & 861 & 861 &  &  &  &  &  \\
\hspace{0.5em}u45\_s2\_000400\_obs\_fed\_shown10 & 1,500 & 506 & 505 & 506 &  &  &  &  &  \\
\hspace{0.5em}u45\_s2\_000400\_obs\_thirsty\_shown95 & 2,000 & 962 & 961 & 961 &  &  &  &  &  \\
\hspace{0.5em}u45\_s2\_001000\_obs\_fed\_shown10 & 1,500 & 745 & 744 & 744 &  &  &  &  &  \\
\hspace{0.5em}u45\_s2\_001000\_obs\_thirsty\_shown95 & 2,000 & 1,030 & 1,030 & 1,030 &  &  &  &  &  \\
\hspace{0.5em}u45\_s3\_000025\_obs\_fed\_shown10 & 1,500 & 17 & 16 & 17 &  &  &  &  &  \\
\hspace{0.5em}u45\_s3\_000025\_obs\_thirsty\_shown95 & 2,000 & 20 & 20 & 20 &  &  &  &  &  \\
\hspace{0.5em}u45\_s3\_000050\_obs\_fed\_shown10 & 1,500 & 29 & 28 & 29 &  &  &  &  &  \\
\hspace{0.5em}u45\_s3\_000050\_obs\_thirsty\_shown95 & 2,000 & 40 & 39 & 39 &  &  &  &  &  \\
\hspace{0.5em}u45\_s3\_000100\_obs\_fed\_shown10 & 1,500 & 410 & 410 & 410 &  &  &  &  &  \\
\hspace{0.5em}u45\_s3\_000100\_obs\_thirsty\_shown95 & 2,000 & 762 & 762 & 762 &  &  &  &  &  \\
\hspace{0.5em}u45\_s3\_000200\_obs\_fed\_shown10 & 1,500 & 541 & 541 & 541 &  &  &  &  &  \\
\hspace{0.5em}u45\_s3\_000200\_obs\_thirsty\_shown95 & 2,000 & 1,005 & 1,004 & 1,004 &  &  &  &  &  \\
\hspace{0.5em}u45\_s3\_000400\_obs\_fed\_shown10 & 1,500 & 570 & 570 & 570 &  &  &  &  &  \\
\hspace{0.5em}u45\_s3\_000400\_obs\_thirsty\_shown95 & 2,000 & 950 & 949 & 950 &  &  &  &  &  \\
\hspace{0.5em}u45\_s3\_001000\_obs\_fed\_shown10 & 1,500 & 776 & 775 & 775 &  &  &  &  &  \\
\hspace{0.5em}u45\_s3\_001000\_obs\_thirsty\_shown95 & 2,000 & 1,058 & 1,057 & 1,057 &  &  &  &  &  \\
\hspace{0.5em}u64\_s1\_000025\_obs\_fed\_shown10 & 1,500 & 82 & 81 & 81 &  &  &  &  &  \\
\hspace{0.5em}u64\_s1\_000025\_obs\_thirsty\_shown95 & 2,000 & 109 & 108 & 109 &  &  &  &  &  \\
\hspace{0.5em}u64\_s1\_000050\_obs\_fed\_shown10 & 1,500 & 546 & 546 & 546 &  &  &  &  &  \\
\hspace{0.5em}u64\_s1\_000050\_obs\_thirsty\_shown95 & 2,000 & 929 & 928 & 929 &  &  &  &  &  \\
\hspace{0.5em}u64\_s1\_000100\_obs\_fed\_shown10 & 1,500 & 844 & 843 & 843 &  &  &  &  &  \\
\hspace{0.5em}u64\_s1\_000100\_obs\_thirsty\_shown95 & 2,000 & 1,498 & 1,497 & 1,497 &  &  &  &  &  \\
\hspace{0.5em}u64\_s1\_000200\_obs\_fed\_shown10 & 1,500 & 934 & 934 & 934 &  &  &  &  &  \\
\hspace{0.5em}u64\_s1\_000200\_obs\_thirsty\_shown95 & 2,000 & 1,522 & 1,521 & 1,521 &  &  &  &  &  \\
\hspace{0.5em}u64\_s1\_000400\_obs\_fed\_shown10 & 1,500 & 983 & 983 & 983 &  &  &  &  &  \\
\hspace{0.5em}u64\_s1\_000400\_obs\_thirsty\_shown95 & 2,000 & 1,651 & 1,650 & 1,650 &  &  &  &  &  \\
\hspace{0.5em}u64\_s1\_001000\_obs\_fed\_shown10 & 1,500 & 1,269 & 1,269 & 1,269 &  &  &  &  &  \\
\hspace{0.5em}u64\_s1\_001000\_obs\_thirsty\_shown95 & 2,000 & 1,429 & 1,429 & 1,429 &  &  &  &  &  \\
\hspace{0.5em}u64\_s2\_000025\_obs\_fed\_shown10 & 1,500 & 74 & 73 & 73 &  &  &  &  &  \\
\hspace{0.5em}u64\_s2\_000025\_obs\_thirsty\_shown95 & 2,000 & 86 & 85 & 85 &  &  &  &  &  \\
\hspace{0.5em}u64\_s2\_000050\_obs\_fed\_shown10 & 1,500 & 651 & 650 & 650 &  &  &  &  &  \\
\hspace{0.5em}u64\_s2\_000050\_obs\_thirsty\_shown95 & 2,000 & 1,054 & 1,053 & 1,053 &  &  &  &  &  \\
\hspace{0.5em}u64\_s2\_000100\_obs\_fed\_shown10 & 1,500 & 943 & 942 & 943 &  &  &  &  &  \\
\hspace{0.5em}u64\_s2\_000100\_obs\_thirsty\_shown95 & 2,000 & 1,507 & 1,506 & 1,507 &  &  &  &  &  \\
\hspace{0.5em}u64\_s2\_000200\_obs\_fed\_shown10 & 1,500 & 985 & 984 & 985 &  &  &  &  &  \\
\hspace{0.5em}u64\_s2\_000200\_obs\_thirsty\_shown95 & 2,000 & 1,441 & 1,440 & 1,440 &  &  &  &  &  \\
\hspace{0.5em}u64\_s2\_000400\_obs\_fed\_shown10 & 1,500 & 1,126 & 1,125 & 1,125 &  &  &  &  &  \\
\hspace{0.5em}u64\_s2\_000400\_obs\_thirsty\_shown95 & 2,000 & 1,642 & 1,641 & 1,642 &  &  &  &  &  \\
\hspace{0.5em}u64\_s2\_001000\_obs\_fed\_shown10 & 1,500 & 1,345 & 1,344 & 1,345 &  &  &  &  &  \\
\hspace{0.5em}u64\_s2\_001000\_obs\_thirsty\_shown95 & 2,000 & 1,655 & 1,654 & 1,655 &  &  &  &  &  \\
\hspace{0.5em}u64\_s3\_000025\_obs\_fed\_shown10 & 1,500 & 85 & 85 & 85 &  &  &  &  &  \\
\hspace{0.5em}u64\_s3\_000025\_obs\_thirsty\_shown95 & 2,000 & 132 & 132 & 132 &  &  &  &  &  \\
\hspace{0.5em}u64\_s3\_000050\_obs\_fed\_shown10 & 1,500 & 574 & 573 & 573 &  &  &  &  &  \\
\hspace{0.5em}u64\_s3\_000050\_obs\_thirsty\_shown95 & 2,000 & 1,003 & 1,002 & 1,003 &  &  &  &  &  \\
\hspace{0.5em}u64\_s3\_000100\_obs\_fed\_shown10 & 1,500 & 880 & 879 & 880 &  &  &  &  &  \\
\hspace{0.5em}u64\_s3\_000100\_obs\_thirsty\_shown95 & 2,000 & 1,567 & 1,567 & 1,567 &  &  &  &  &  \\
\hspace{0.5em}u64\_s3\_000200\_obs\_fed\_shown10 & 1,500 & 937 & 936 & 937 &  &  &  &  &  \\
\hspace{0.5em}u64\_s3\_000200\_obs\_thirsty\_shown95 & 2,000 & 1,626 & 1,626 & 1,626 &  &  &  &  &  \\
\hspace{0.5em}u64\_s3\_000400\_obs\_fed\_shown10 & 1,500 & 996 & 995 & 996 &  &  &  &  &  \\
\hspace{0.5em}u64\_s3\_000400\_obs\_thirsty\_shown95 & 2,000 & 1,630 & 1,629 & 1,630 &  &  &  &  &  \\
\hspace{0.5em}u64\_s3\_001000\_obs\_fed\_shown10 & 1,500 & 1,291 & 1,291 & 1,291 &  &  &  &  &  \\
\hspace{0.5em}u64\_s3\_001000\_obs\_thirsty\_shown95 & 2,000 & 1,664 & 1,664 & 1,664 &  &  &  &  &  \\
\multicolumn{10}{l}{\textit{m3\_prereturn\_trip}} \\
\hspace{0.5em}s45\_s1\_002000\_water\_thirst\_lead12$^\dagger$ & 8,000 & 3,510 & 3,510 & 3,510 &  &  &  &  &  \\
\hspace{0.5em}s45\_s2\_002000\_water\_thirst\_lead12$^\dagger$ & 8,000 & 4,398 & 4,397 & 4,398 &  &  &  &  &  \\
\hspace{0.5em}s45\_s3\_002000\_water\_thirst\_lead12$^\dagger$ & 8,000 & 3,472 & 3,471 & 3,471 &  &  &  &  &  \\
\hspace{0.5em}s45\_s4\_002000\_water\_thirst\_lead12$^\dagger$ & 8,000 & 2,789 & 2,788 & 2,788 &  &  &  &  &  \\
\hspace{0.5em}s45\_s5\_002000\_water\_thirst\_lead12$^\dagger$ & 8,000 & 4,023 & 4,022 & 4,022 &  &  &  &  &  \\
\hspace{0.5em}s64\_s1\_002000\_water\_satiety\_lead4 & 8,000 & 7,551 & 7,551 & 7,551 &  &  &  &  &  \\
\hspace{0.5em}s64\_s1\_002000\_water\_thirst\_lead12$^\dagger$ & 8,000 & 3,669 & 3,668 & 3,668 &  &  &  &  &  \\
\hspace{0.5em}s64\_s1\_002000\_water\_thirst\_lead4 & 8,000 & 7,188 & 7,188 & 7,188 &  &  &  &  &  \\
\hspace{0.5em}s64\_s2\_002000\_water\_satiety\_lead4 & 8,000 & 9,273 & 9,273 & 9,273 &  &  &  &  &  \\
\hspace{0.5em}s64\_s2\_002000\_water\_thirst\_lead12$^\dagger$ & 8,000 & 5,895 & 5,894 & 5,895 &  &  &  &  &  \\
\hspace{0.5em}s64\_s2\_002000\_water\_thirst\_lead4 & 8,000 & 8,921 & 8,921 & 8,921 &  &  &  &  &  \\
\hspace{0.5em}s64\_s3\_002000\_water\_satiety\_lead4 & 8,000 & 8,219 & 8,218 & 8,219 &  &  &  &  &  \\
\hspace{0.5em}s64\_s3\_002000\_water\_thirst\_lead12$^\dagger$ & 8,000 & 5,554 & 5,553 & 5,554 &  &  &  &  &  \\
\hspace{0.5em}s64\_s3\_002000\_water\_thirst\_lead4 & 8,000 & 7,913 & 7,913 & 7,913 &  &  &  &  &  \\
\hspace{0.5em}s64\_s4\_002000\_water\_satiety\_lead4 & 8,000 & 7,965 & 7,964 & 7,964 &  &  &  &  &  \\
\hspace{0.5em}s64\_s4\_002000\_water\_thirst\_lead12$^\dagger$ & 8,000 & 6,185 & 6,184 & 6,185 &  &  &  &  &  \\
\hspace{0.5em}s64\_s4\_002000\_water\_thirst\_lead4 & 8,000 & 7,880 & 7,879 & 7,880 &  &  &  &  &  \\
\hspace{0.5em}s64\_s5\_002000\_water\_satiety\_lead4 & 8,000 & 8,207 & 8,207 & 8,207 &  &  &  &  &  \\
\hspace{0.5em}s64\_s5\_002000\_water\_thirst\_lead12$^\dagger$ & 8,000 & 4,864 & 4,863 & 4,863 &  &  &  &  &  \\
\hspace{0.5em}s64\_s5\_002000\_water\_thirst\_lead4 & 8,000 & 7,834 & 7,833 & 7,833 &  &  &  &  &  \\
\hspace{0.5em}u45\_s1\_002000\_water\_thirst\_lead12$^\dagger$ & 8,000 & 600 & 599 & 599 &  &  &  &  &  \\
\hspace{0.5em}u45\_s2\_002000\_water\_thirst\_lead12$^\dagger$ & 8,000 & 753 & 752 & 752 &  &  &  &  &  \\
\hspace{0.5em}u45\_s3\_002000\_water\_thirst\_lead12$^\dagger$ & 8,000 & 637 & 636 & 637 &  &  &  &  &  \\
\hspace{0.5em}u45\_s4\_002000\_water\_thirst\_lead12$^\dagger$ & 8,000 & 592 & 591 & 591 &  &  &  &  &  \\
\hspace{0.5em}u45\_s5\_002000\_water\_thirst\_lead12$^\dagger$ & 8,000 & 910 & 909 & 910 &  &  &  &  &  \\
\hspace{0.5em}u64\_s1\_002000\_water\_thirst\_lead12$^\dagger$ & 8,000 & 917 & 916 & 916 &  &  &  &  &  \\
\hspace{0.5em}u64\_s2\_002000\_water\_thirst\_lead12$^\dagger$ & 8,000 & 998 & 997 & 998 &  &  &  &  &  \\
\hspace{0.5em}u64\_s3\_002000\_water\_thirst\_lead12$^\dagger$ & 8,000 & 955 & 954 & 955 &  &  &  &  &  \\
\hspace{0.5em}u64\_s4\_002000\_water\_thirst\_lead12$^\dagger$ & 8,000 & 1,188 & 1,188 & 1,188 &  &  &  &  &  \\
\hspace{0.5em}u64\_s5\_002000\_water\_thirst\_lead12$^\dagger$ & 8,000 & 1,011 & 1,010 & 1,011 &  &  &  &  &  \\
\multicolumn{10}{l}{\textit{a\_act3\_checks}} \\
\hspace{0.5em}s64\_s1\_obs\_fed\_shown10 & 1,500 & 1,674 & 1,673 & 1,673 &  &  &  &  &  \\
\hspace{0.5em}s64\_s1\_obs\_thirsty\_shown95 & 2,000 & 2,524 & 2,523 & 2,524 &  &  &  &  &  \\
\hspace{0.5em}s64\_s1\_000200\_water\_thirst\_lead12 & 8,000 & 261 & 260 & 260 &  &  &  &  &  \\
\hspace{0.5em}s64\_s1\_000400\_water\_thirst\_lead12 & 8,000 & 432 & 431 & 432 &  &  &  &  &  \\
\hspace{0.5em}s64\_s1\_001000\_water\_thirst\_lead12 & 8,000 & 3,959 & 3,959 & 3,959 &  &  &  &  &  \\
\hspace{0.5em}s64\_s2\_000200\_water\_thirst\_lead12 & 8,000 & 214 & 213 & 213 &  &  &  &  &  \\
\hspace{0.5em}s64\_s2\_000400\_water\_thirst\_lead12 & 8,000 & 259 & 258 & 259 &  &  &  &  &  \\
\hspace{0.5em}s64\_s2\_001000\_water\_thirst\_lead12 & 8,000 & 3,668 & 3,667 & 3,668 &  &  &  &  &  \\
\hspace{0.5em}s64\_s3\_000200\_water\_thirst\_lead12 & 8,000 & 278 & 278 & 278 &  &  &  &  &  \\
\hspace{0.5em}s64\_s3\_000400\_water\_thirst\_lead12 & 8,000 & 463 & 462 & 463 &  &  &  &  &  \\
\hspace{0.5em}s64\_s3\_001000\_water\_thirst\_lead12 & 8,000 & 4,640 & 4,639 & 4,639 &  &  &  &  &  \\
\hspace{0.5em}s64\_s4\_000200\_water\_thirst\_lead12 & 8,000 & 245 & 244 & 245 &  &  &  &  &  \\
\hspace{0.5em}s64\_s4\_000400\_water\_thirst\_lead12 & 8,000 & 893 & 893 & 893 &  &  &  &  &  \\
\hspace{0.5em}s64\_s4\_001000\_water\_thirst\_lead12 & 8,000 & 4,679 & 4,679 & 4,679 &  &  &  &  &  \\
\hspace{0.5em}s64\_s5\_000200\_water\_thirst\_lead12 & 8,000 & 280 & 279 & 279 &  &  &  &  &  \\
\hspace{0.5em}s64\_s5\_000400\_water\_thirst\_lead12 & 8,000 & 334 & 333 & 333 &  &  &  &  &  \\
\hspace{0.5em}s64\_s5\_001000\_water\_thirst\_lead12 & 8,000 & 3,770 & 3,769 & 3,769 &  &  &  &  &  \\
\addlinespace
\end{longtable}
}

Several panels split agents by need, and the needs are not equally common in every design: sated agents on a trip toward their main water are far fewer than thirsty or hungry ones, so their seed means in Fig.~\mainFigActTwo c are noisier. Table~\ref{tab:supp_need_samples} gives the events per seed for every need in these panels.

{\footnotesize\setlength{\tabcolsep}{9pt}
\begin{longtable}{llrrrrr}
\caption{\textbf{Events by need in the panels that split agents by need} (update 2{,}000, five seeds per map): the events in each seed's run. Counted from the data each panel is drawn from: for the fades the intact arm, for the rotation all rotation bins, for the observation patch the patched events. Every event is one moment of one agent.}\label{tab:supp_need_samples}\\
\toprule
Map & Need & Seed 1 & Seed 2 & Seed 3 & Seed 4 & Seed 5 \\
\midrule
\endfirsthead
\toprule
Map & Need & Seed 1 & Seed 2 & Seed 3 & Seed 4 & Seed 5 \\
\midrule
\endhead
\bottomrule
\endlastfoot
\multicolumn{7}{l}{\rlap{\textbf{Fig.~\mainFigActTwo a, e}: rotated trace, walking agents, all rotation bins}} \\
\quad s64 & thirsty & 2,855 & 2,943 & 3,055 & 3,230 & 3,162 \\
\quad  & hungry & 5,313 & 5,375 & 5,064 & 5,205 & 5,205 \\
\quad  & sated & 4,432 & 4,180 & 4,414 & 4,134 & 4,304 \\
\quad s45 & thirsty & 2,821 & 2,945 & 2,611 & 2,801 & 2,781 \\
\quad  & hungry & 6,131 & 5,911 & 6,385 & 6,108 & 6,247 \\
\quad  & sated & 2,072 & 2,341 & 2,199 & 2,265 & 2,234 \\
\quad u64 & thirsty & 1,926 & 2,233 & 2,122 & 2,086 & 1,922 \\
\quad  & hungry & 4,399 & 4,179 & 4,608 & 4,265 & 4,417 \\
\quad  & sated & 4,015 & 3,937 & 4,168 & 4,360 & 4,603 \\
\quad u45 & thirsty & 2,066 & 2,016 & 2,140 & 2,146 & 2,239 \\
\quad  & hungry & 5,159 & 5,139 & 5,171 & 5,060 & 5,036 \\
\quad  & sated & 2,370 & 2,744 & 2,532 & 2,482 & 2,659 \\
\multicolumn{7}{l}{\rlap{\textbf{Fig.~\mainFigActTwo b; Fig.~\ref{fig:supp_act2}e (s64)}: path fade, walking agents, intact arm}} \\
\quad s64 & thirsty & 3,072 & 2,999 & 3,234 & 3,230 & 3,269 \\
\quad  & hungry & 5,494 & 5,699 & 5,261 & 5,429 & 5,429 \\
\quad  & sated & 4,824 & 4,699 & 4,745 & 4,352 & 4,575 \\
\multicolumn{7}{l}{\rlap{\textbf{Fig.~\mainFigActTwo c}: main-water fade with drinking logged at every step, agents on a trip, intact arm}} \\
\quad s64 & thirsty & 5,500 & 6,890 & 6,556 & 7,380 & 5,986 \\
\quad  & hungry & 2,716 & 3,024 & 2,282 & 2,926 & 2,455 \\
\quad  & sated & 660 & 623 & 573 & 981 & 631 \\
\multicolumn{7}{l}{\rlap{\textbf{Fig.~\ref{fig:supp_act2}a, b}: main-water fade, agents on a trip, intact arm}} \\
\quad s64 & thirsty & 5,500 & 6,890 & 6,556 & 7,380 & 5,986 \\
\quad  & hungry & 2,716 & 3,024 & 2,282 & 2,926 & 2,455 \\
\quad  & sated & 660 & 623 & 573 & 981 & 631 \\
\multicolumn{7}{l}{\rlap{\textbf{Fig.~\ref{fig:supp_act2}e (other maps)}: path fade, intact arm}} \\
\quad s45 & thirsty & 2,871 & 3,035 & 2,763 & 2,939 & 2,869 \\
\quad  & hungry & 6,458 & 6,194 & 6,650 & 6,333 & 6,575 \\
\quad  & sated & 2,322 & 2,552 & 2,336 & 2,471 & 2,401 \\
\quad u64 & thirsty & 2,186 & 2,253 & 2,187 & 2,063 & 2,042 \\
\quad  & hungry & 4,739 & 4,658 & 4,788 & 4,628 & 4,613 \\
\quad  & sated & 4,672 & 4,541 & 4,736 & 4,891 & 5,162 \\
\quad u45 & thirsty & 2,255 & 2,112 & 2,140 & 2,257 & 2,263 \\
\quad  & hungry & 5,381 & 5,348 & 5,368 & 5,195 & 5,120 \\
\quad  & sated & 2,759 & 3,113 & 2,975 & 2,900 & 2,948 \\
\multicolumn{7}{l}{\rlap{\textbf{Fig.~\mainFigActThree a; Fig.~\ref{fig:supp_act3}a, b}: observation patch, patched events}} \\
\quad s64 & thirsty & 2,240 & 2,308 & 2,367 & 2,490 & 2,346 \\
\quad  & sated & 1,765 & 1,726 & 1,795 & 1,833 & 1,697 \\
\end{longtable}
}

\clearpage
\section{Supplementary Methods}
\label{supp:methods}

\subsection{Study Design: Maps, Factors and Analyses}
\label{supp:design}

\paragraph{Choosing the map types.} Resource density decides whether memory is needed and whether the analyses can run. On the densest unstructured maps water is mostly in view and lives are long; on the sparsest maps of both generators the situations the analyses need are rare and lives are short. The four map types were chosen between these ends by counting, from the trajectories, vitals and maps of recorded episodes alone, how often the analyses find a usable situation (Table~\ref{tab:supp_map_choice}).

\begin{table}[ht]\centering
\caption{\textbf{Choosing the map types.} Counted from the trajectories, vitals and maps of recorded episodes (seed 1, update 5{,}000, 600 episodes per map): the share of steps with water in view, the median life, thirsty agents with water they had seen 4--8 moves away and none in view, and returns to the main water, per 1{,}000 episodes, and the share of lives reaching age 128. Bold: the study's map types.}\label{tab:supp_map_choice}
\small
\begin{tabular}{lrrrrr}
\toprule
Map type & \begin{tabular}[b]{@{}r@{}}Water\\in view (\%)\end{tabular} & \begin{tabular}[b]{@{}r@{}}Median\\life\end{tabular} & \begin{tabular}[b]{@{}r@{}}Thirsty, water\\out of view\end{tabular} & \begin{tabular}[b]{@{}r@{}}Returns\end{tabular} & \begin{tabular}[b]{@{}r@{}}Lives past\\128 (\%)\end{tabular} \\
\midrule
\textbf{structured 64} & 18 & 106 & 21{,}442 & 68{,}245 & 42 \\
\textbf{structured 45} & 16 & 64 & 3{,}095 & 24{,}980 & 17 \\
structured 32 & 15 & 48 & 818 & 9{,}583 & 6 \\
unstructured 256 & 73 & 1978 & 20{,}627 & 139{,}555 & 93 \\
unstructured 128 & 64 & 431 & 20{,}180 & 131{,}148 & 76 \\
\textbf{unstructured 64} & 60 & 100 & 5{,}960 & 90{,}802 & 43 \\
\textbf{unstructured 45} & 51 & 58 & 2{,}990 & 56{,}583 & 27 \\
unstructured 23 & 28 & 41 & 487 & 5{,}018 & 4 \\
\bottomrule
\end{tabular}
\end{table}

\paragraph{Further factors.} Beyond the four map types, further factors serve only as robustness checks: width, training horizon and the original \gls{nmmo} generator (Section~\ref{supp:width}). The four map types were chosen from a sweep of maps with a $33\times33$ playing area that varies placement and density (structured 16--64 and unstructured 16--256 resource tiles; Table~\ref{tab:supp_map_choice}), trained on seed 1 to update 5{,}000 and on seeds 2--5 to 2{,}000 (Table~\ref{tab:supp_runs}). For three of these maps (structured 16 and 64, unstructured 256), the sweep also has a 256-unit twin, one seed each. Three pilot runs on a separate map vary the training horizon: 64 units with horizons of 8 and 16 steps, and 512 units with 32 steps, so that width changes as well. The original maps (Fig.~\ref{fig:supp_maps}) differ from the study's in generator, playing area, regrowth and the body's rates (how fast food and water deplete, how much health is lost without them and how much a harvest restores; Table~\ref{tab:supp_env}), and Original Hard also in the number of agents. Original Easy and Hard differ from each other in agents, regrowth and these rates together. These are checks, not controlled comparisons.

\begin{figure}[tbp]
    \centering
    \includegraphics[width=\linewidth]{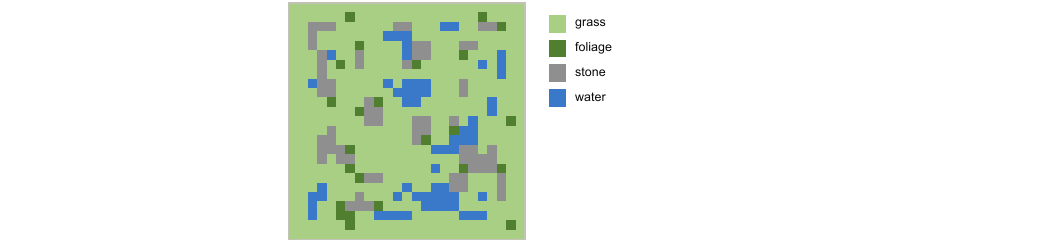}
    \caption{\textbf{The original map generator.} A recorded map of the original \gls{nmmo} generator (Original Hard, seed 1, update 2{,}000), with naturalistic terrain from multi-octave Perlin noise, on which the checks of Supplementary Section~\ref{supp:width} were run. Original Easy and Hard both use a $25\times25$ playing area; their agents, regrowth and body rates are in Tables~\ref{tab:supp_runs} and~\ref{tab:supp_env}. Fig.~\mainFigMethods{}a shows the four map types of the study.}
    \label{fig:supp_maps}
\end{figure}

\paragraph{Analyses by map type.} Table~\ref{tab:supp_design} lists which analysis was run where.

\begin{table}[!htbp]
\centering
\caption{\textbf{Analyses by map type:} the four map types of the study, and the original generator as a check (Further factors). Five seeds at update 2{,}000 unless stated; over training: from update 25 (behaviour: 0) to 2{,}000. Seed 1 of structured 64 at update 5{,}000 repeats the core experiments of each part (longer training). $^\dagger$: an analysis with results in the main figures.}
\label{tab:supp_design}
\small
\begin{tabularx}{\linewidth}{>{\raggedright\arraybackslash}p{3.6cm}>{\raggedright\arraybackslash}X>{\raggedright\arraybackslash}X>{\raggedright\arraybackslash}p{2.4cm}}
\toprule
Analysis & Structured 64 & Structured 45, unstructured 64 and 45 & Original (check) \\
\midrule
Memory probes$^\dagger$ & five seeds; seeds 1--3 over training; memoryless control & five seeds; seeds 1--3 over training & Easy and Hard \\
Returns & five seeds; memoryless control; seeds 1--3 over training & seeds 1--3 over training & -- \\
Path fade$^\dagger$ & five seeds; seeds 1--3 over training & five seeds; seeds 1--3 over training & -- \\
Main-water fade$^\dagger$ & five seeds & -- & -- \\
Position edit & five seeds & -- & Hard \\
Observation patch$^\dagger$ & five seeds; seeds 1--3 over training & seeds 1--3, also over training & -- \\
Pre-return patch$^\dagger$ & five seeds, also at updates 200, 400 and 1{,}000 & five seeds & -- \\
Retention$^\dagger$ & five seeds; seeds 1--3 over training & seeds 1--3 over training & -- \\
Body read-outs & five seeds & five seeds & -- \\
Gate attribution, body ladders & five seeds & -- & -- \\
Perceptron, edit cross-talk & five seeds & -- & -- \\
\bottomrule
\end{tabularx}
\end{table}

\subsection{Recorded Episodes}
\label{supp:recording}

\paragraph{Maps and seeds.} The recording maps are a fixed set of map files, generated in advance from seeds offset by 500{,}000 from those of the training maps, so no recorded episode runs on a training map. Episode $i$ of a collection runs with the environment seed $\text{collection seed}\times10^{6}+i$, and this seed also selects the episode's map from the set. An episode's seed therefore fixes its map and its random draws, so every episode can be rerun. Table~\ref{tab:supp_collections} lists the collections behind the reported results.

\paragraph{Ages.} The eight sampled ages of a life are drawn by reservoir sampling, which spreads them uniformly over the life without knowing in advance how long it will last.

\paragraph{Splits.} Each map is assigned to the training, validation or test split by a hash of the split seed, the map seed and the map index.

{\small\setlength{\tabcolsep}{4pt}
\begin{longtable}{p{2.3cm}p{3.5cm}p{1.8cm}rrp{1.9cm}}
\caption{\textbf{Recorded collections}, by what they serve; each row lists networks recorded alike. Networks: map types (s: structured, u: unstructured, by resource tiles) with their seeds, every run in Table~\ref{tab:supp_runs}. Episodes are per network and update; an episode holds one life per agent (ten; twenty on Original Hard). Each life gives a record at eight sampled ages and at every listed fixed age it reaches; a range of fixed ages means its powers of two. Obs.: observations stored per record. The collections at 200, 400 and 1{,}000 serve the read-outs of the interventions; their fixed-age records are not analysed.}\label{tab:supp_collections}\\
\toprule
Collection & Networks & Updates & Episodes & Obs. & Fixed ages \\
\midrule
\endfirsthead
\toprule
Collection & Networks & Updates & Episodes & Obs. & Fixed ages \\
\midrule
\endhead
Main results & s64, s45, u64, u45; seeds 1--5 & 2{,}000 & 2{,}400 & 32 & 8--256 \\
Original maps (check) & Original Easy, Original Hard; seeds 1--2 & 2{,}000 & 2{,}400 & 32 & 8--256 \\
Memoryless control & s64 memoryless; seeds 1--5 & 2{,}000 & 2{,}400 & 32 & 8--256 \\
Memoryless control, age 256 only & s64 memoryless; seeds 1--5 & 2{,}000 & 9{,}600 & 32 & 256 \\
Over training & s45, u64, u45; seeds 2--3 & 25--2{,}000 (14 checkpoints) & 800 & 32 & 8--64 \\
 & s45, u64, u45; seed 1 & 25--5{,}000 (16 checkpoints) & 800 & 32 & 8--64 \\
 & s64; seeds 2--3 & 0--2{,}000 (15 checkpoints) & 800 & 32 & 8--64 \\
 & s64; seed 1 & 0--5{,}000 (17 checkpoints) & 800 & 32 & 8--64 \\
Interventions at 200, 400, 1{,}000 & s64; seeds 1--5 & 200, 400, 1{,}000 & 2{,}400 & 32 & 8--256 \\
Density sweep & structured 23--45, u256, u128, u64, u23; seed 1 & 5{,}000 & 2{,}400 & 8 & 8--256 \\
 & s64, s45, s16, unstructured 32--64; seed 1 & 5{,}000 & 2{,}400 & 32 & 8--256 \\
Width (256 units) & 256-unit twins of 3 sweep maps; seed 1 & 5{,}000 & 2{,}400 & 32 & 8--256 \\
Pilots (width and training horizon) & pilot (structured, map 96, 150 tiles): BPTT 8; seed 1 & 2{,}700 & 2{,}400 & 32 & 8--256 \\
 & pilot (structured, map 96, 150 tiles): BPTT 16; seed 1 & 2{,}700, 5{,}000 & 2{,}400 & 32 & 8--256 \\
 & pilot (structured, map 96, 150 tiles): 512 units, BPTT 32; seed 1 & 5{,}000 & 2{,}400 & 32 & 8--256 \\
\bottomrule
\end{longtable}
}

\paragraph{Read-outs over training.} The edits write along read-outs fitted on the recorded states of the network edited. Over training, those of the path fade and of the retention replay were fitted on the 800-episode recordings, except at update 2{,}000 and, for the path fade on structured 64, at updates 200, 400 and 1{,}000, where the read-outs fitted on the 2{,}400-episode recordings were reused. Where a network has both (structured 64, seeds 1--3, updates 200, 400 and 1{,}000), the two read-outs of the path offset span the same plane (both principal cosines 0.996--1.000), and an edit made with one is decoded by the other at 95--104\,\% of its size.

\subsection{Probe Details}
\label{supp:probes}

\paragraph{Perceptron.} Fitted alongside the ridge as a non-linear comparison, on the five structured-64 seeds at update 2{,}000 and on the width twins. Two hidden layers of 256 units with ReLU; AdamW on shuffled mini-batches of 1{,}024, at most 20{,}000 steps, evaluated every 50 steps and stopped after 10 evaluations without improvement; learning rate $10^{-3}$ and weight decay $\{0, 10^{-3}, 10^{-2}\}$ chosen on validation. Like the ridge probes it is a regression: on the offsets with a Huber loss in tiles, and on the position family (position, spawn cell, spawn offset) with a Huber loss on standardised coordinates, rounded and clipped to the grid as the ridge's position predictions are.

\paragraph{Inputs.} The observation (180 values), stacks of the last 8, 16 or 32 observations, and, for the positive control (Section~\ref{supp:probe_trust}), the displacements to the last 32 positions together with the spawn cell, from which the position follows exactly.

\subsection{Methods of Supplementary Analyses}
\label{supp:analysis_methods}

These methods serve results reported only in this supplement.

\paragraph{Direction share.} Shrinkage toward shorter offsets changes a prediction's length, not its direction. To check that the fall of the path code over training is not shrinkage, the share of predicted directions within $45^\circ$ of the true one is reported on each checkpoint's own probe, with the test records binned by the true offset's length and by the straightness of the path behind them (Fig.~\ref{fig:supp_training}d).

\paragraph{Further read-outs.} Read-outs of the body levels (health, food and water) are fitted as in the Methods. On the same records, the read-outs and the memory probes point the same way (whitened cosine 0.84--1.00).

\paragraph{Main-water outcomes.} The main-water fade is also scored by whether the agent drinks from any water within 16 steps and whether it reaches the main water, standing next to it (Manhattan distance 1), within 4, 8 and 16 steps.

\paragraph{Position edit.} Position cannot be faded, since every position is a real place, so it is shifted instead: the position edit sets the decoded position 12 cells away in a random direction, once (\emph{released}) or at every step for 16 steps (\emph{held}), against a blind write of the same size. It fires with no water in view and the nearest water seen earlier at least 4 tiles (Manhattan) away, and is scored by the walk-back, the agent's displacement over the 16 steps after the write in the direction that undoes the false shift. The held position edit also runs a \emph{sham}, the held writing of the agent's own true position.

\paragraph{Pre-return patch, 4 steps before the turn.} As the pre-return patch of the Methods, but starting 4 steps before the turn home, so that shorter trips qualify too, with thirst (Fig.~\ref{fig:supp_act3}f) or, as the reverse, satiety (Fig.~\ref{fig:supp_act3}g) shown for 16 steps and scored the same way.

\paragraph{Body ladder.} The decoded water level is moved along its read-out by 0 to 2.4 standard deviations in steps of 0.6, held for 16 steps against an unedited shadow, with a blind arm at the largest dose: thirst written into $c$ of sated agents on the five structured-64 seeds; on seed 1 also into $h$, at updates 2{,}000 and 5{,}000, and into $c$ at update 5{,}000. It is scored by drinking, eating and the heading toward water over the 16 steps.

\paragraph{Retention measures.} Besides the nudge of the retention replay, the perturbation is measured by replacing the value by the population mean and by another agent's value.

\paragraph{Gate attribution.} One \gls{lstm} step is run twice from recorded states, with the body value in the observation at its 10th and 90th percentile, and the difference is attributed to the gates by swapping one gate's pre-activation at a time; a gate's change is the root mean square over its units of each unit's change in that unit's standard deviation over the recorded states.

\paragraph{Trips.} The way back of a trip that returns to the main water (Methods) is the part after the turn home. Its efficiency is the Manhattan distance from the main water at the turn home divided by the number of steps the agent then takes to get back; 1 is the most direct return. Its retraced share is the share of these steps that land on tiles the agent crossed on the way out.

\subsection{Observation, Environment and Training Parameters}
\label{supp:params}

\begin{figure}[tbp]
    \centering
    \includegraphics[width=\linewidth]{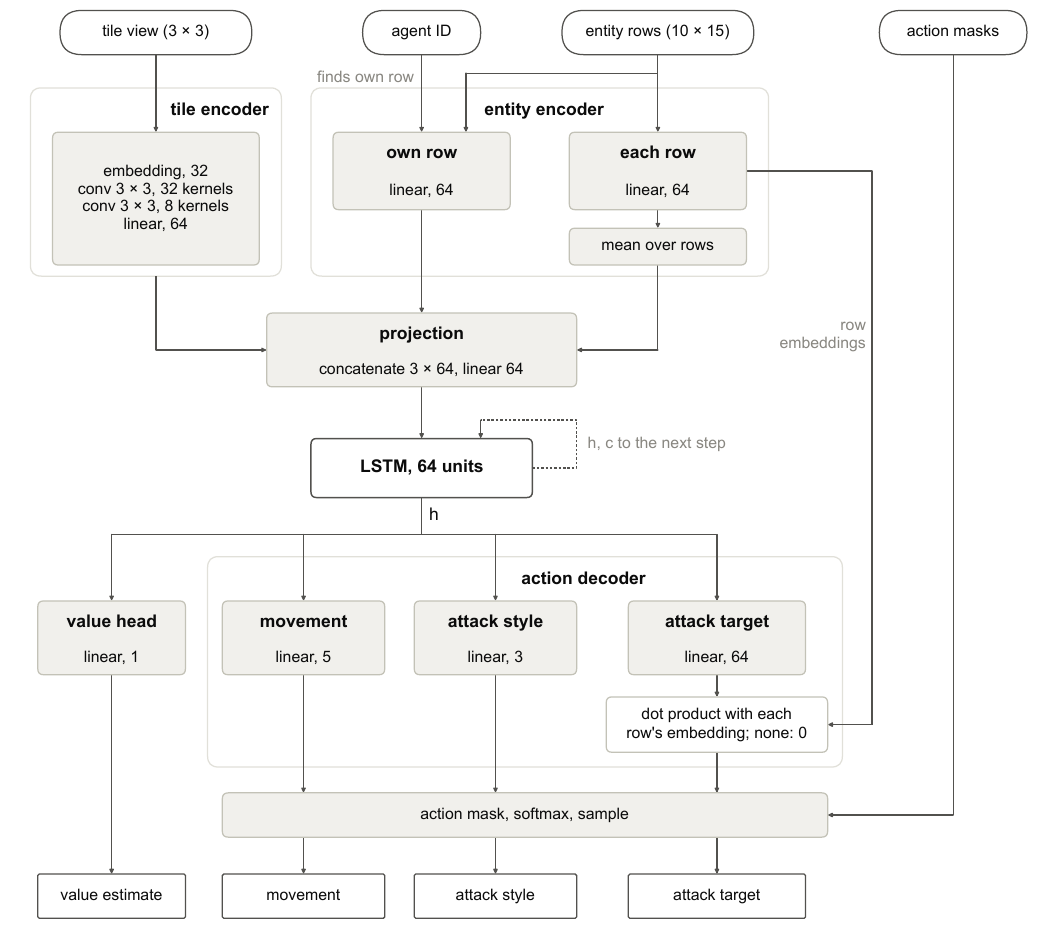}
    \caption{\textbf{The network}, for one agent and step, as described in the Methods: the \gls{nmmo} baseline without its inventory, market and task encoders. Sizes are output dimensions. The entity encoder passes the own row and each row through two separate linear layers, the own row thus through both. The \gls{lstm}'s output $h$ and cell state $c$ carry over to the next step and are reset at the start of every life.}
    \label{fig:supp_network}
\end{figure}

\begin{table}[ht]
\centering
\caption{\textbf{The observation.} 180 values per agent and step, in this order; items, market and task observations are removed.}
\label{tab:supp_obs}
\small
\begin{tabularx}{\linewidth}{l r >{\raggedright\arraybackslash}X}
\toprule
Part & Values & Content \\
\midrule
Action masks & 19 & legal moves (four directions and stay, 5), attack styles (melee, range, magic, 3), attack targets (ten entity slots and no target, 11) \\
Agent ID & 1 & \\
Episode step & 1 & equal to the agent's time alive, since all agents spawn at the start and none respawns; not read by the network \\
Entity rows & $10 \times 15$ & the agent itself and the agents in view, by entity ID: ID; damage, time alive, freeze, attacker ID, tick of the latest combat; health, food, water; level and experience of melee, range and magic \\
Tile view & $3 \times 3$ & material of each tile around the agent (water, grass, foliage, stone, void); no coordinates \\
\bottomrule
\end{tabularx}
\end{table}

\begin{table}[ht]\centering
\caption{\textbf{Environment parameters} by map family. The playing area is the central $(\text{map}/2+1)^2$ tiles of the map ($33\times33$ at 64), enclosed by a void border.}\label{tab:supp_env}
\small
\resizebox{\linewidth}{!}{\begin{tabular}{lrrrr}
\toprule
Parameter & Study maps and sweep & Original Hard & Original Easy & Pilots (map 96) \\
\midrule
Map size & 64 & 48 & 48 & 96 \\
Agents & 10 & 20 & 10 & 10 \\
Episode length (steps) & 2{,}048 & 2{,}048 & 2{,}048 & 2{,}048 \\
Food and water depletion per step & 4 & 10 & 5 & 4 \\
HP loss per step at zero food & 5 & 10 & 5 & 5 \\
HP loss per step at zero water & 5 & 10 & 5 & 5 \\
Restored per harvest (fraction of 100) & 0.33 & 0.5 & 1 & 0.33 \\
HP recovery per step (fraction of 100) & 0.1 & 0.1 & 0.1 & 0.1 \\
Recovery while food and water exceed (fraction) & 0.5 & 0.5 & 0.5 & 0.5 \\
Foliage regrowth probability per step & 0.1 & 0.025 & 0.05 & 0.1 \\
Vision radius (tiles) & 1 & 1 & 1 & 1 \\
Combat reach (tiles) & 1 & 1 & 1 & 1 \\
Spawn immunity (steps) & 20 & 20 & 20 & 20 \\
Reward weight on HP change & 0.01 & 0.01 & 0.01 & 0.01 \\
Reward on death & $-1$ & $-1$ & $-1$ & $-1$ \\
\bottomrule
\end{tabular}}
\end{table}

\begin{table}[ht]\centering
\caption{\textbf{Training hyperparameters} (PPO, all runs unless Table~\ref{tab:supp_runs} states otherwise).}\label{tab:supp_hp}
\small
\begin{tabular}{lr}
\toprule
Learning rate (Adam, $\epsilon = 10^{-5}$), decaying linearly & 1.5 $\to$ 1.43 (2{,}000) / 1.34 (5{,}000) $\times10^{-4}$ \\
Discount $\gamma$ & 0.99 \\
GAE $\lambda$ & 0.95 \\
Clipping $\epsilon$ & 0.1 \\
Value clipping & 0.1 \\
Entropy coefficient & 0.02 \\
Value-loss coefficient & 0.5 \\
Gradient-norm clip & 0.5 \\
Epochs per update & 2 \\
Agent steps per update & 65{,}536 \\
Minibatch (sequences of one BPTT horizon) & 128 \\
BPTT horizon (steps) & 8 \\
Parallel environments & 15 \\
Checkpoint every (updates) & 25 \\
\bottomrule
\end{tabular}
\end{table}

{\footnotesize\begin{table}[ht]\centering
\caption{\textbf{Training runs}, by family; generator, map size and agents as in Table~\ref{tab:supp_env}, other settings as in Table~\ref{tab:supp_hp}. Maps are named by their resource tiles (water and foliage, half each); seeds give the update each reached. Only the runs behind a reported result are listed. Run IDs, as in the configurations and source data: \texttt{mt2\_s64\_}$\langle$\texttt{structds}$|$\texttt{unstr}$\rangle$\texttt{\_tiles}$\langle$tiles$\rangle$ for the density sweep (four digits), with \texttt{\_h256} for the twins and \texttt{\_nomem} for the memoryless control; \texttt{mt2\_t1\_orig\_}$\langle$\texttt{easy}$|$\texttt{hard}$\rangle$\texttt{\_h64} for the original maps and \texttt{pilot\_m96\_struct\_}$\langle$\texttt{tiles0150}$|$\texttt{bptt16}$|$\texttt{h512bptt32}$\rangle$ for the pilots; each followed by \texttt{\_s}$\langle$seed$\rangle$.}\label{tab:supp_runs}
\begin{tabular}{p{2.4cm}p{5.4cm}llp{2.4cm}}
\toprule
Family & Maps & Units & BPTT & Seeds: update \\
\midrule
Study maps & structured 45, 64; unstructured 45, 64 & 64 & 8 & 1: 5{,}000; 2--5: 2{,}000 \\
Density sweep & structured 16, 23, 32; unstructured 23, 32, 128, 256 & 64 & 8 & 1: 5{,}000 \\
Width (256 units) & 256-unit twins of s16, s64 and u256 & 256 & 8 & 1: 5{,}000 \\
Memoryless control & s64 & 64 & 8 & 1: 5{,}000; 2--5: 2{,}000 \\
Original maps & Original Easy, Original Hard & 64 & 8 & 1--2: 5{,}000 \\
Pilots (width and training horizon) & map 96, structured 150 tiles: BPTT 8 / BPTT 16 / 512 units, BPTT 32 & 64 / 64 / 512 & 8 / 16 / 32 & 1: 2{,}725 / 5{,}000 / 5{,}000 \\
\bottomrule
\end{tabular}
\end{table}
}

\fi
\end{document}